\RequirePackage{fix-cm}
\DeclareFontFamily{U}{rsfs}{\skewchar\font127 }
\DeclareFontShape{U}{rsfs}{m}{n}{<-6.5>rsfs5<6.5-8>rsfs7<8->rsfs10}{}
\documentclass[pdflatex,sn-mathphys]{sn-jnl}
\jyear{2026}
\providecommand{\normalbaroutside}{}
\normalbaroutside %

\usepackage{booktabs}
\usepackage{array}
\usepackage{bm}
\usepackage[nopatch=footnote]{microtype}
\usepackage{bookmark}
\makeatletter
\let\ps@titlepage\ps@plain
\renewcommand{\ps@headings}{%
  \let\@oddfoot\@empty\let\@evenfoot\@empty
  \def\@evenhead{\headerfont\thepage\qquad\rightmark\hfil}%
  \def\@oddhead{\headerfont\hfil\leftmark\qquad\thepage}%
  \let\@mkboth\markboth}
\makeatother
\hypersetup{
  pdftitle={A foundation model of visual brain activity across modalities and species},
  pdfauthor={Dongyang Li, Fan Ye, Liyuan Wang, Xiaoxuan Jia},
  bookmarksdepth=2
}

\begin{document}

\title[NeuroPlato]{
A foundation model of visual brain activity across modalities and species
}

\author[1,3,4]{\fnm{Dongyang} \sur{Li}}
\author[1,3,4]{\fnm{Fan} \sur{Ye}}
\author*[2,3]{\fnm{Liyuan} \sur{Wang}}\email{liyuanwang@tsinghua.edu.cn}
\author*[1,3,4]{\fnm{Xiaoxuan} \sur{Jia}}\email{jiaxx@mail.tsinghua.edu.cn}

\affil[1]{\orgdiv{Center for Life Sciences and Artificial Intelligence, School of Life Sciences}, \mbox{\orgname{Tsinghua University}, \orgaddress{\city{Beijing}, \country{China}}}}
\affil[2]{\orgdiv{Department of Psychological and Cognitive Sciences}, \mbox{\orgname{Tsinghua University}, \orgaddress{\city{Beijing}, \country{China}}}}
\affil[3]{\orgdiv{IDG/McGovern Institute for Brain Research}, \mbox{\orgname{Tsinghua University}, \orgaddress{\city{Beijing}, \country{China}}}}
\affil[4]{\orgdiv{Tsinghua-Peking Center for Life Sciences},  \orgaddress{\city{Beijing}, \country{China}}}

\abstract{
Brains differ markedly in their organization across individuals and species, yet they may share a similar latent space to represent the same world. Visual stimuli provide a common reference for integrating recordings across brains and modalities, from single-neuron responses to distributed cortical activity. Here we introduce NeuroPlato\footnotetext[0]{Project website: \url{https://neuroplato.github.io}}, a unified foundation model that learns a shared representation space for any-to-any mapping between visual stimuli and neural recordings. We jointly pretrain a single neural backbone across seven modalities in humans, macaques and mice, drawing on 16 datasets comprising 6.5 million trials. NeuroPlato substantially outperforms leading methods in visual decoding and neural encoding, with both improving as the training corpus grows. It also supports neural signal conversion across individuals, modalities and species, including the prediction of macaque neuronal responses from non-invasive human recordings. Our chronic Neuropixels recordings in mice enhance image identification from human brain activity, revealing complementary visual information across species. Human and macaque neural embeddings encode object properties along shared directions, and the temporal ordering of these properties in humans parallels their organization along the macaque visual hierarchy. These findings point to a Platonic representation shared across species and lay the groundwork for generalizable neural interfaces.
}

\makeatletter\patchcmd{\@maketitle}{\vskip21pt}{\vskip-36pt}{}{}\makeatother
\let\NPauthors\artauthors
\renewcommand{\artauthors}{\centerline{\NPauthors}}
\maketitle

\section{Introduction}

Understanding how the brain represents the visual world is a central challenge in neuroscience. A comprehensive account of visual processing requires linking local neuronal responses to distributed cortical activity across spatial and temporal scales~\cite{logothetis2001neurophysiological,cichy2014resolving}. Comparing responses to the same images across species can reveal which aspects of visual coding are conserved and which vary~\cite{kriegeskorte2008matching}. Such comparisons are complicated by differences in how neural activity is measured. In humans, electroencephalography (EEG) and magnetoencephalography (MEG) resolve rapid neural dynamics, while functional magnetic resonance imaging (fMRI) maps haemodynamic responses across the brain. In macaques and mice, intracortical electrodes record neuronal spikes, multi-unit activity (MUA) and local field potentials (LFP). Two-photon calcium imaging in mice tracks population activity at cellular resolution. Growing datasets of responses to natural images in all three species now provide a basis for integrating these complementary measurements into a common predictive framework~\cite{gifford2022eeg2,hebart2023thingsdata,papale2025tvsd,siegle2021allen}.

Predictive models link visual stimuli and neural activity in two complementary directions. Decoding models recover perceptual information for brain-computer interfaces~\cite{scotti2024mindeye2,li2024atm,benchetrit2024meg}, while encoding models predict responses to new images~\cite{yamins2014performance,wang2025foundation} and guide experiments probing neural selectivity~\cite{bashivan2019control}. Large-scale pretraining has yielded brain foundation models for EEG~\cite{jiang2024labram,wang2025cbramod} and neuronal population activity~\cite{azabou2023poyo}, with recent efforts spanning multiple recording technologies~\cite{banville2026universal,guo2026brainof} and species~\cite{braintoken2026}. These models learn general-purpose features or tokens from individual recordings. A key question is whether activity recorded in one brain can predict how another responds to the same image, even across modalities and species. Such transfer also helps to scale brain foundation models. Acquisition costs and throughput vary markedly across modalities~\cite{li2024atm,scotti2024mindeye2}, and animal experiments permit dense, repeated sampling of neuronal populations~\cite{siegle2021allen,parvizi2018promises}. Learning from abundant recordings in one setting may therefore improve predictions in another where data are scarce.

A potential basis for both forms of transfer lies in the geometry of visual representations. Two images that evoke similar patterns of activity in one brain may also do so in another, even across species with different cortical organization. This intuition is consistent with the Platonic representation hypothesis~\cite{huh2024platonic,balestriero2026platonic}, which proposes that models learning from different observations of the world can converge on a shared representational geometry. Recent studies report geometric alignment between independently learned representations across modalities~\cite{schnaus2026rosetta} and individuals~\cite{marcos2026platonic}. A stronger form of alignment would preserve the directions along which object properties are encoded. A linear decoder fitted to neural embeddings from one recording should then recover the same properties from another without refitting. Even when two recordings share information about object properties, they may provide complementary evidence about individual images. If so, combining them should improve image identification over either recording alone.

\begin{figure}[p]
\centering
\includegraphics[width=\linewidth]{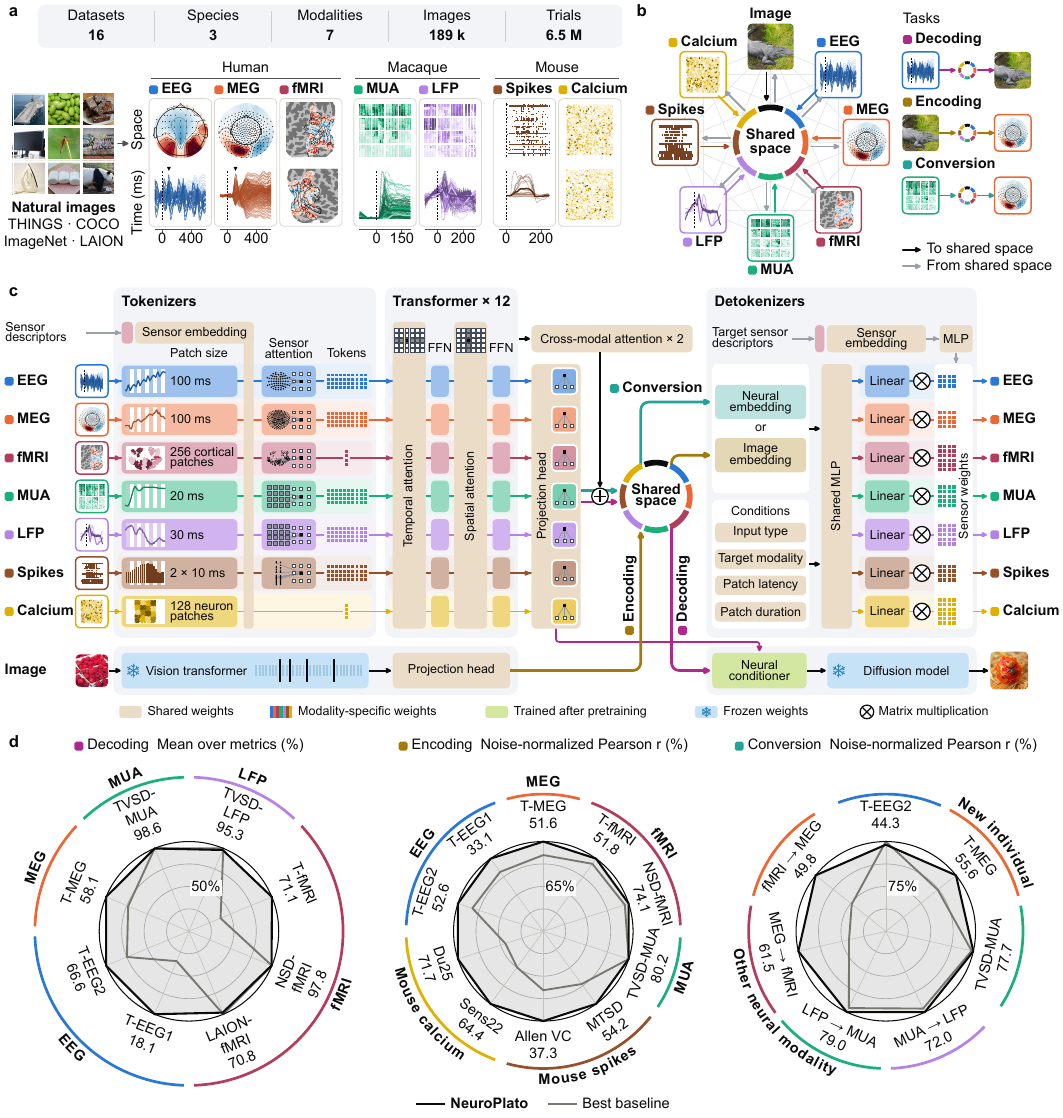}
\caption{\textbf{NeuroPlato, a unified foundation model for visual brain activity.}
\textbf{a}, Training and evaluation corpus. Totals include held-out individuals and test trials but exclude Allen VC, Sensorium 2023 (Sens23) and four participants in the Natural Scenes Dataset (NSD), used only for downstream evaluation. Dashed lines mark image onset and arrowheads the times of the maps.
\textbf{b}, A shared representation space links visual decoding, neural encoding and signal conversion.
\textbf{c}, Sensor descriptors guide tokenization and determine sensor weights in the detokenizer (Supplementary Fig.~\ref{fig:s_tok}). Two cross-modal attention layers read the transformer outputs of all recordings of an image, and their pooled output is added to that of the projection head. Image-assisted conversion combines neural and visual inputs. After joint pretraining, we train the spike output layer, its modality embedding and a neural conditioner that maps neural embeddings and transformer outputs to diffusion inputs. FFN, feed-forward network. MLP, multilayer perceptron.
\textbf{d}, NeuroPlato (values shown) versus the strongest baseline per axis. The outer ring marks the higher score, with centres at 0\%, 30\% and 50\% of that score from left to right. Decoding scores average retrieval metrics. Human and macaque encoding and all conversion scores use linear read-outs, and conversion uses NeuroPlato (full), which combines the source signal with the stimulus image. Separately adapted mouse encoders are compared with frozen image models. MTSD, Mouse THINGS Spiking Dataset. Allen VC, Allen Visual Coding. Sens22, Sensorium 2022. Du25, Du et al. T- denotes THINGS. Photographs, THINGSplus~\cite{stoinski2024thingsplus}.
}
\label{fig:overview}
\end{figure}

Here we introduce \textbf{NeuroPlato}, a unified foundation model for any-to-any mapping between visual stimuli and heterogeneous neural recordings (Fig.~\ref{fig:overview}). We jointly pretrain a single neural backbone from scratch across seven modalities spanning human \textbf{EEG, MEG and fMRI}, macaque \textbf{MUA and LFP} and mouse \textbf{spiking activity and calcium signals}. Modality-specific tokenizers accommodate differences in signal structure and sensor layout, while a shared transformer captures spatial and temporal relationships across modalities. Contrastive learning aligns neural and visual representations in a shared space from which NeuroPlato predicts responses to images or other recordings of the same stimulus. Our training and evaluation corpus comprises 6.5 million trials in response to 189,000 images across 16 datasets. To compare visual representations across species and examine their stability over time, we collected chronic Neuropixels recordings from mice viewing THINGS images~\cite{hebart2019things} also used in human and macaque experiments.

NeuroPlato substantially improves \textbf{visual decoding} and \textbf{neural encoding}, reaching 97.4\% top-1 retrieval accuracy among 200 images on THINGS-EEG2 and ranking first on all five human encoding benchmarks. Both tasks benefit from more training data, with additional gains on THINGS-fMRI from joint pretraining across modalities and species. Through \textbf{neural signal conversion}, NeuroPlato predicts image-specific MUA in held-out macaques from human EEG, MEG or fMRI without paired image--response data from the target animal. Recordings from different species also provide complementary information about individual images, with mouse spiking activity and human MEG together improving retrieval over either input alone. At the level of object properties, a linear decoder of 66 dimensions transfers between human and macaque neural embeddings without refitting. Decoding these dimensions directly from neural recordings reveals that their temporal ordering in human EEG and MEG parallels their organization along the macaque visual hierarchy, pointing to shared principles of visual coding across species.

\section{Results}\label{sec:results}

\subsection{A shared representation space for visual brain modelling}\label{sec:overview}

NeuroPlato integrates neural recordings from 16 datasets spanning seven modalities: EEG, MEG and fMRI in humans, MUA and LFP in macaques, and spiking activity and calcium signals in mice (Fig.~\ref{fig:overview}a and Supplementary Table~\ref{tab:s_datasets}). Drawing on the Platonic representation hypothesis~\cite{huh2024platonic,balestriero2026platonic}, we reason that different brains may preserve similar relationships among visual stimuli despite differences in cortical organization. Visual content therefore provides a common reference for aligning neural representations in different experiments. Natural images from the THINGS database~\cite{hebart2019things}, for example, link non-invasive measurements of human brain activity to neuronal population responses in macaques and mice. Aligning neural responses with visual features extends this approach to experiments with partially overlapping stimulus sets and no direct correspondence between recording sites. The resulting shared space unifies visual decoding, neural encoding and signal conversion (Fig.~\ref{fig:overview}b), supporting image retrieval and reconstruction, prediction of responses to new stimuli and conversion between neural recordings.

We jointly pretrain a single neural backbone from scratch on all seven modalities while keeping the pretrained vision backbone frozen (Fig.~\ref{fig:overview}c and Methods). Modality-specific tokenizers accommodate differences in signal structure and sensor layout by pooling activity across recording sites using sensor descriptors (Supplementary Fig.~\ref{fig:s_tok}). The multimodal transformer shares temporal and spatial attention across modalities while retaining modality-specific feed-forward layers. Cross-modal attention integrates information from multiple recordings of the same stimulus. Projection heads map neural and visual features into a shared 1,024-dimensional space, where a contrastive loss aligns each neural embedding with the corresponding image embedding. A detokenizer predicts responses from visual embeddings for encoding and from neural embeddings for conversion. In previously unseen humans and macaques, descriptors derived from unlabelled recordings support both decoding and response prediction without updating model weights.

Visual decoding~\cite{scotti2024mindeye2,li2024atm}, neural encoding~\cite{yamins2014performance,wang2025foundation} and signal conversion~\cite{haxby2011hyperalignment,chen2015srm,wang2024codeconversion} have traditionally relied on distinct models, often tailored to particular recording modalities. NeuroPlato achieves leading performance across all three tasks (Fig.~\ref{fig:overview}d), using the same pretrained backbone for human and macaque recordings without task-specific fine-tuning. Our comparisons span established and recently introduced methods, including modality-specific decoders and brain foundation models, large-scale image, video and vision--language models, and approaches to functional alignment and signal conversion. Relative to the strongest alternative on each benchmark, mean performance gains are 10.5 percentage points in retrieval accuracy, 9.1 in noise-normalized correlation for encoding and 5.9 for image-assisted conversion (Fig.~\ref{fig:overview}d). Our chronic Neuropixels recordings in mice and human MEG provide complementary information about individual images, while human and macaque neural embeddings encode object properties along shared directions (Fig.~\ref{fig:mechanism}).

\subsection{Scalable visual decoding across recording modalities}\label{sec:decoding}

\begin{figure}[p]
\centering
\includegraphics[width=\linewidth]{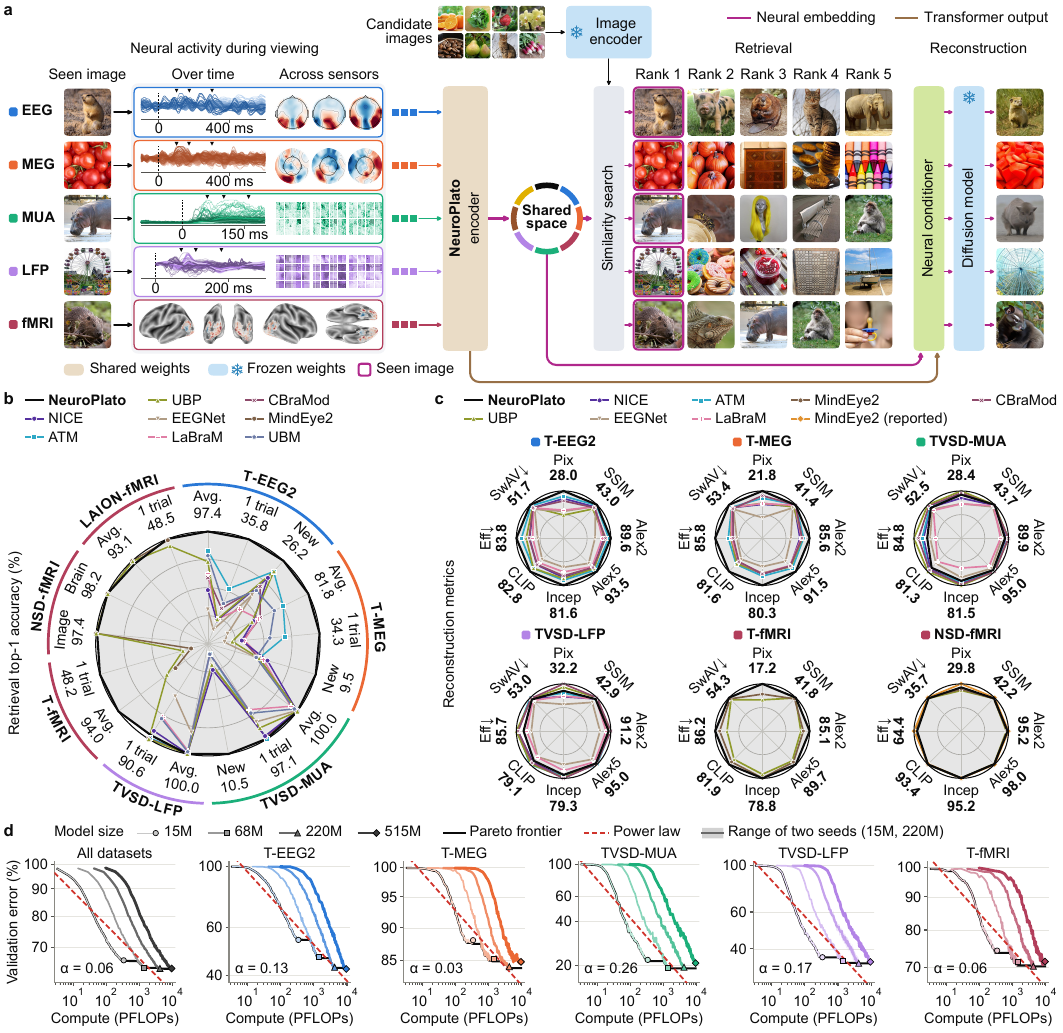}
\caption{\textbf{Image retrieval, reconstruction and scaling across recording modalities.}
\textbf{a}, Manually selected rank-1 retrievals (one individual per modality). Candidates are ranked by cosine similarity between neural and visual embeddings. Arrowheads mark map times. All images are original THINGS stimuli~\cite{hebart2019things}.
\textbf{b}, Avg.\ and New denote repetition-averaged retrieval in training and held-out individuals, respectively. NSD-fMRI uses 300 candidates for neural-to-image (Image) and image-to-neural (Brain) retrieval. UBM follows the shared protocol. Its original NeuralBench protocol~\cite{banville2026neuralbench} yields repetition-averaged accuracies of 53.8\% on T-EEG2 and 32.9\% on T-MEG (Supplementary Table~\ref{tab:s_ubm}). NeuroPlato outperforms the strongest baseline on T-EEG2, T-MEG and T-fMRI (Avg., $n=10$, 4 and 3, two-sided paired $t$-tests, $P=1.0\times10^{-4}$, 0.004 and $4.4\times10^{-4}$). In held-out participants, one-sample $t$-tests against chance give $P=6.1\times10^{-5}$ for T-EEG2 and 0.12 for T-MEG. $P$ values are Holm-adjusted.
\textbf{c}, NeuroPlato and retrained NSD-fMRI baselines use the same reconstruction head architecture. MindEye2, retrained brain module. MindEye2 (reported), published scores for the same participants and images~\cite{scotti2024mindeye2}. In \textbf{b,c}, numbers give NeuroPlato scores multiplied by 100. Outer rings mark the best score per axis. Centres denote zero retrieval accuracy, pixel correlation (Pix) or structural similarity (SSIM), chance two-way identification (Alex2, Alex5, Incep and CLIP) or unit correlation distance (Eff and SwAV, lower is better).
\textbf{d}, All datasets, mean across 19 dataset--modality combinations. Parameter counts and estimated training compute cover the neural tokenizers and transformer. Markers denote training endpoints. Curves show two-seed means (15M, 220M) or single runs (68M, 515M). The Pareto frontier gives the lowest top-1 validation error within each compute budget ($\alpha$, power-law exponent).}
\label{fig:decoding}
\end{figure}

We first ask how accurately NeuroPlato can identify the image that evoked a neural response (Fig.~\ref{fig:decoding}a). Across seven human and macaque benchmarks, we compare NeuroPlato with task-specific decoders and brain foundation models trained or fine-tuned on the same image splits (Fig.~\ref{fig:decoding}b and Supplementary Tables~\ref{tab:s_baselines}--\ref{tab:s_retr}). With repetition-averaged embeddings, top-1 accuracy among 200 candidates reaches 97.4\% on THINGS-EEG2 and 81.8\% on THINGS-MEG, exceeding the strongest baseline, ATM~\cite{li2024atm}, by 16.6 and 20.4 percentage points, respectively ($P=1.0\times10^{-4}$ and $P=0.004$, Fig.~\ref{fig:decoding}b). NeuroPlato also outperforms the Universal Brain Model (UBM)~\cite{banville2026universal}, which reaches 76.4\% and 54.1\% (Supplementary Table~\ref{tab:s_ubm}). Among 100 candidates, NeuroPlato achieves 100\% accuracy with either MUA or LFP from the THINGS Ventral-stream Spiking Dataset (TVSD, Fig.~\ref{fig:decoding}b). On THINGS-fMRI, accuracy reaches 94.0\%, compared with 43.0\% for the UBP projector~\cite{wu2025ubp} ($P=4.4\times10^{-4}$). Relative to the strongest baseline, single-trial accuracy rises from 18.9\% to 35.8\% on THINGS-EEG2, from 23.8\% to 34.3\% on THINGS-MEG and from 11.1\% to 48.2\% on THINGS-fMRI, with gains in every participant (Supplementary Table~\ref{tab:s_retr}).

Expanding the training corpus and extending training improve retrieval more consistently than increasing model size alone (Supplementary Fig.~\ref{fig:ed3}a). Across five benchmarks covering all human and macaque modalities, mean top-1 test error with repetition-averaged embeddings falls from 96\% with $1/64$ of the training images to 5.4\% with the full corpus. With all training images available, extending training from 625 to 10,000 steps reduces mean error from 56\% to 5.4\%. Across four model sizes (14.5--515.0 million parameters), the lowest validation error declines approximately as a power law of training compute (Fig.~\ref{fig:decoding}d), with exponents of 0.06 for the mean across 19 dataset--modality combinations, 0.26 for TVSD-MUA and 0.17 for TVSD-LFP (Supplementary Fig.~\ref{fig:s_scal_sizes}).

Neural--visual alignment also predicts generalization to new individuals (Supplementary Fig.~\ref{fig:ed3}b). Lower contrastive loss on test images is associated with higher single-trial accuracy in individuals included in training ($R^2=0.85$--$0.98$ across four benchmarks, all $P\leq4\times10^{-7}$). Models with lower mean loss also achieve higher repetition-averaged accuracy in 15 held-out individuals from seven datasets ($R^2=0.98$, $P=9.1\times10^{-13}$). For new individuals, NeuroPlato derives sensor descriptors from unlabelled recordings without updating model weights. Top-1 accuracy in these individuals reaches 26.2\% on THINGS-EEG2 ($P=6.1\times10^{-5}$), 39.7\% on THINGS-fMRI and 35.8\% on the Natural Scenes Dataset (NSD-fMRI)~\cite{allen2022nsd} (Supplementary Table~\ref{tab:s_newind}). For four additional NSD participants excluded from all pretraining runs, accuracy averages 40.4\% among 300 candidates, over 120 times chance (Supplementary Fig.~\ref{fig:ed_decoding}a--c). In one held-out LAION-fMRI participant, NeuroPlato achieves 45.5\% among 881 candidates, about 400 times chance (Supplementary Table~\ref{tab:s_newind}). In held-out macaques, MUA retrieval accuracy reaches 10.5\% among 100 candidates, over four times the 2.5\% achieved by the strongest baseline, NICE~\cite{song2024nice} (Fig.~\ref{fig:decoding}b).

To recover visual content without a predefined candidate set, we condition a frozen diffusion model on neural embeddings and transformer outputs. Reconstructions capture object structure, including the upright posture of a small mammal from human EEG and the outline and spokes of a Ferris wheel from macaque LFP (Fig.~\ref{fig:decoding}a, right). We evaluate reconstructions using eight metrics spanning low-level image structure and semantic content~\cite{ozcelik2023braindiffuser,scotti2023mindeye} (Fig.~\ref{fig:decoding}c, Supplementary Figs.~\ref{fig:s_recon_human} and~\ref{fig:s_recon_scenes}, and Supplementary Table~\ref{tab:s_recon}). NeuroPlato ranks first on all eight metrics for THINGS-EEG2 and THINGS-fMRI and on seven of eight for THINGS-MEG. Two-way identification accuracy using CLIP features reaches 82.8\% on THINGS-EEG2, 81.9\% on THINGS-fMRI and 81.3\% on TVSD-MUA (Supplementary Table~\ref{tab:s_recon}). Among the three human THINGS benchmarks, the largest gain in two-way CLIP identification occurs on THINGS-MEG, where accuracy rises by 6.9 percentage points, from 74.7\% for ATM to 81.6\% for NeuroPlato ($P=0.013$).

\subsection{Visual encoding and generalization to new individuals}\label{sec:encoding}

\begin{figure}[p]
\centering
\includegraphics[width=\linewidth]{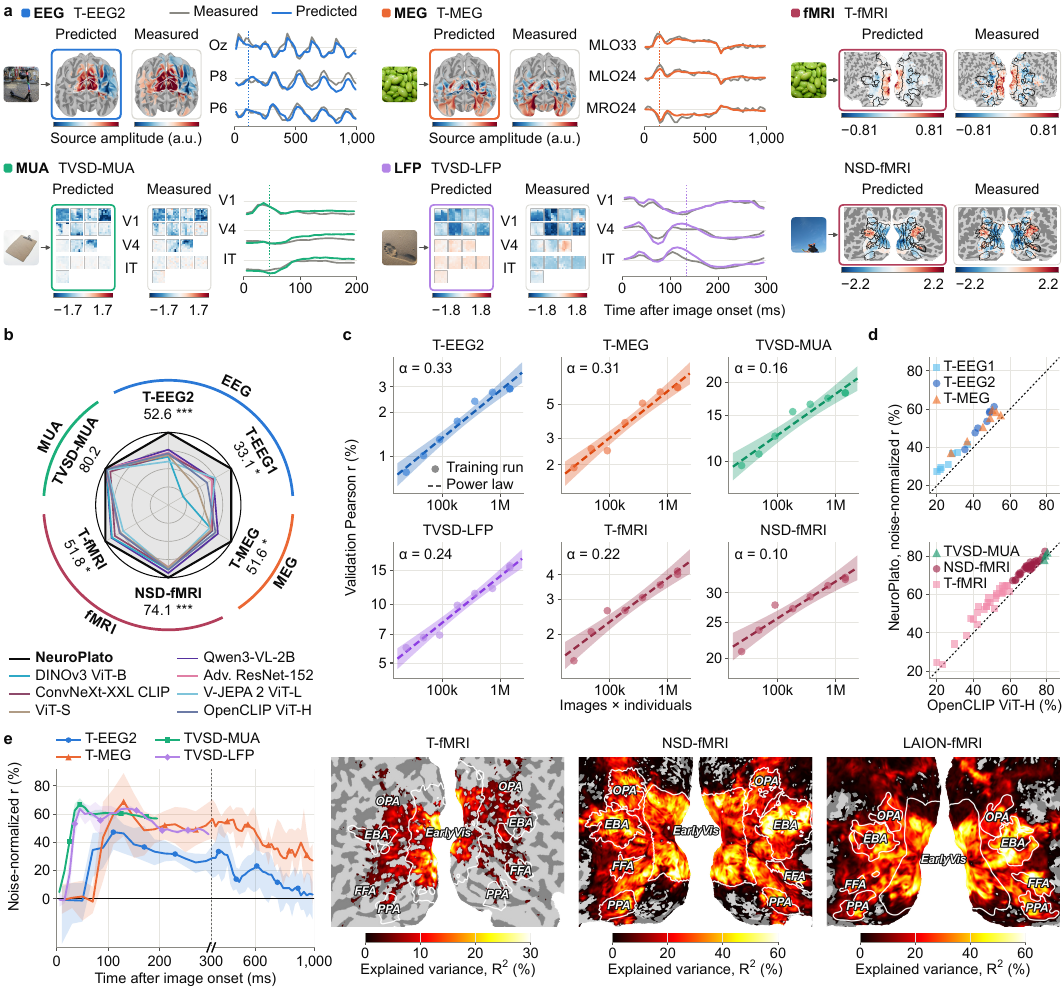}
\caption{\textbf{Visual encoding across individuals, cortical regions and time.}
\textbf{a}, Responses to the best-predicted test image for one individual per dataset. Maps are centred across images and measurements averaged across repetitions. EEG and MEG maps, signed minimum-norm source estimates on a template brain (white outline, V1). Dotted lines, map times. Photographs illustrate stimulus concepts (NSD, original image~\cite{allen2022nsd}).
\textbf{b}, Linear read-outs. Axes span 50--100\% of the best score per benchmark. Numbers, NeuroPlato scores. Asterisks, improvements over OpenCLIP ViT-H (two-sided paired $t$-tests, Holm-corrected across five human benchmarks, all adjusted $P\leq0.031$, $^{*}P<0.05$, $^{***}P<0.001$). Same tests versus the strongest baseline, $P=4.0\times10^{-4}$ (T-EEG2), 0.037 (T-MEG) and $3.0\times10^{-6}$ (NSD-fMRI).
\textbf{c}, Unnormalized Pearson correlations with single-trial validation responses, averaged across individuals. Power-law fits ($\alpha$, exponent) use eight runs at seven training set sizes (shading, 95\% confidence intervals).
\textbf{d}, Ridge read-outs by region, sensor group or individual. Whole-brain T-fMRI scores lie outside the axes (NeuroPlato, 12.3\%, OpenCLIP ViT-H, 10.4\%).
\textbf{e}, Left, direct predictions (mean and range across individuals). The time axis changes scale at 300~ms. Right, variance explained by linear read-outs in one participant per dataset. Grey, false discovery rate $q\geq0.05$ or no data. EarlyVis, early visual cortex. EBA, FFA, PPA and OPA, extrastriate body, fusiform face, parahippocampal place and occipital place areas.
Scores in \textbf{b,d} and \textbf{e} (left) are noise-normalized Pearson correlations (\%), averaged over two seeds for NeuroPlato. Examples and maps use the first seed. $n=10$ per EEG dataset, 4 for MEG, 3 for T-fMRI, 8 for NSD-fMRI (4 in \textbf{c}) and 2 macaques for TVSD.}
\label{fig:encoding}
\end{figure}

We next examine whether aligning visual representations with neural activity improves the prediction of responses to unseen images. NeuroPlato's multimodal detokenizer predicts spatial and temporal patterns of neural activity directly from images (Fig.~\ref{fig:encoding}a). In macaques, the predicted MUA captures the early transient response in V1 and the later, more sustained response in inferior temporal cortex (IT). To evaluate the learned visual features, we compare NeuroPlato with seven image, video and vision--language models under a common linear read-out protocol across six human and macaque benchmarks~\cite{gokce2026multimodal} (Fig.~\ref{fig:encoding}b and Supplementary Table~\ref{tab:s_enc_scores}). The baselines include DINOv3 ViT-B~\cite{simeoni2025dinov3}, V-JEPA~2 ViT-L~\cite{assran2025vjepa2} and Qwen3-VL-2B~\cite{bai2025qwen3vl}. NeuroPlato achieves the highest noise-normalized correlations on all five human benchmarks. On THINGS-EEG2, THINGS-MEG and NSD-fMRI, it outperforms the strongest baseline by 6.2, 5.4 and 2.4 percentage points, respectively ($P=4.0\times10^{-4}$, $0.037$ and $3.0\times10^{-6}$, Fig.~\ref{fig:encoding}b). It also matches the highest linear read-out score on TVSD-MUA (80.2\%).

The scaling behaviour observed for visual decoding extends to direct prediction of neural responses from images (Fig.~\ref{fig:encoding}c). We increase the number of image--individual pairs from approximately 24,000 to 1.5 million. Across six benchmarks spanning all five human and macaque modalities, prediction accuracy increases approximately as a power law of training set size. It improves most rapidly on THINGS-EEG2 and THINGS-MEG, with exponents of 0.33 and 0.31, respectively, compared with 0.10 on NSD-fMRI. These gains extend to repetition-averaged test responses (Supplementary Table~\ref{tab:s_enc_cond}). Increasing the fraction of training images from 1.6\% to 100\% raises noise-normalized correlations from 11.8\% to 63.5\% on THINGS-fMRI and from 15.7\% to 54.2\% on THINGS-MEG. On THINGS-EEG2, the correlation increases more than sixfold, from 5.0\% to 32.7\% (all $P\leq0.002$).

To assess the contribution of neural alignment, we compare linear read-outs from NeuroPlato's learned image projection with those from its frozen OpenCLIP ViT-H backbone~\cite{cherti2023openclip}. The projection improves scores on all six benchmarks, raising noise-normalized correlations from 45.0\% to 52.6\% on THINGS-EEG2, from 45.9\% to 51.8\% on THINGS-fMRI and from 70.1\% to 74.1\% on NSD-fMRI (all $P\leq0.031$, Fig.~\ref{fig:encoding}b). The gains extend across cortical regions, sensor groups and individuals (Fig.~\ref{fig:encoding}d). In THINGS-fMRI, NSD-fMRI and LAION-fMRI, linear read-outs explain response variance in early visual cortex and regions selective for faces, bodies and places (Fig.~\ref{fig:encoding}e and Supplementary Fig.~\ref{fig:s_flat_ev}). Direct predictions also capture the rapid evolution of visual responses (Fig.~\ref{fig:encoding}e, left). In macaques, noise-normalized correlations across test images peak at 45~ms after image onset for MUA (67.1\%) and at 135~ms for LFP (63.9\%). In humans, prediction accuracy peaks at 110~ms for EEG (47.3\%) and 130~ms for MEG (68.8\%).

Beyond stimulus coverage, we examine how combining recordings across individuals, modalities and species affects direct response prediction (Supplementary Table~\ref{tab:s_enc_cond}). On THINGS-fMRI, noise-normalized correlation rises from 32.4\% for individual-specific models to 44.3\% after combining recordings across seven fMRI datasets and to 63.5\% with joint training across all seven modalities ($P=0.016$). Recordings from other modalities and species thus account for 19.2 of the 31.1 percentage points gained. To adapt NeuroPlato to individuals held out during pretraining, we fit only the weights of the new recording sites. With 1,000 adaptation images, scores improve by 5.4--20.5 percentage points over predictions before adaptation across all six benchmarks, with gains in every individual and the largest on TVSD-LFP (Supplementary Table~\ref{tab:s_enc_cond}). On TVSD-MUA, 100 adaptation images raise the score from 45.9\% to 53.9\%, and 1,000 images bring it to 61.7\%, close to the 65.5\% obtained with 6,000.

\subsection{Neural signal conversion within and across species}\label{sec:conversion}

\begin{figure}[p]
\centering
\includegraphics[width=\linewidth]{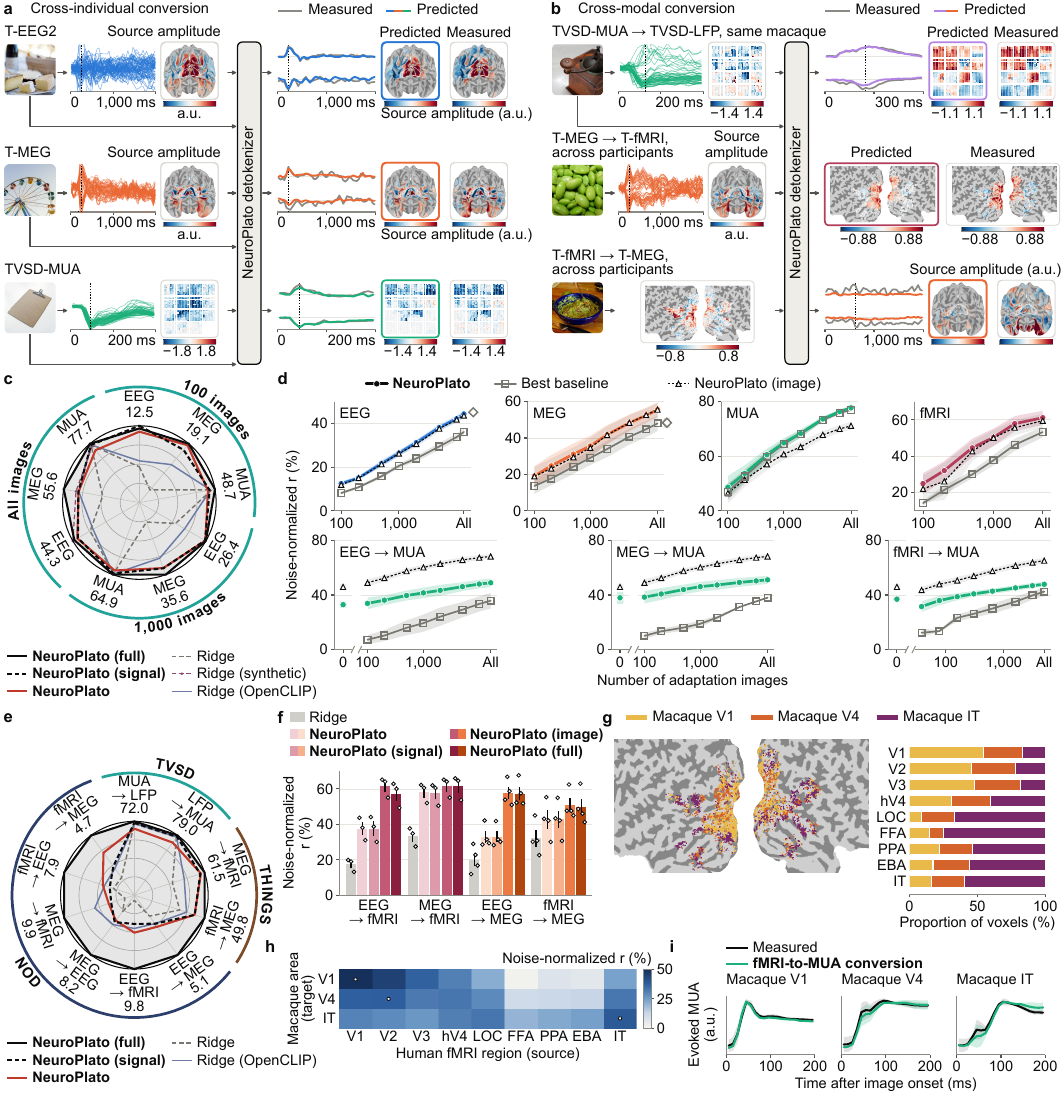}
\caption{\textbf{Neural signal conversion across individuals, modalities and species.}
\textbf{a,b}, Predictions from the source signal and image, except THINGS in \textbf{b} (signal alone). Responses are centred across images. Photographs, selected test concepts.
\textbf{c}, Cross-individual conversion at three adaptation set sizes.
\textbf{d}, Top, NeuroPlato (full) versus the best baseline evaluated at every set size (squares). Diamonds, Ridge (synthetic). Bottom, macaque MUA predicted from human recordings alone (squares, direct ridge). Triangles, image-only predictions. Bands, s.e.m. across participants (10 EEG, 4 MEG, 3 fMRI) or range across two macaques.
\textbf{e}, Cross-modal conversion within macaques, across THINGS and within NOD participants. NeuroPlato (full) outperforms Ridge (OpenCLIP) between T-MEG and T-fMRI ($P=0.025$ and 0.009) and both ridge baselines within NOD (single trials, $n=19$, $P\leq1.2\times10^{-5}$).
\textbf{f}, Adapted conversion across human modalities. Bars, mean $\pm$ s.e.m. Dots, participants (3 fMRI, 4 MEG). NeuroPlato outperforms Ridge throughout ($P\leq0.009$). Two-sided paired $t$-tests in \textbf{e,f}, Holm-adjusted.
\textbf{g}, Macaque area best predicting each reliable human fMRI voxel without adaptation (map, one participant, bars, all three). hV4, human V4.
\textbf{h}, Adapted MUA predictions averaged across two macaques. Dots, row maxima.
\textbf{i}, Measured MUA and unadapted predictions (mean and range, two held-out macaques).
Scores are Pearson correlations (\%), noise-normalized except in NOD. In \textbf{c,e,f}, NeuroPlato uses converted signals, (signal) adds source responses, (image) uses images and (full) combines all three. Ridge uses source responses, Ridge (OpenCLIP) adds image features and Ridge (synthetic) uses synthetic training responses. Numbers in \textbf{c,e}, NeuroPlato (full) scores. Axes start at 20\% (\textbf{c}) or 0\% (\textbf{e}) of each best score.
}
\label{fig:conversion}
\end{figure}

By linking visual decoding and neural encoding in a shared representation space, NeuroPlato predicts responses in one individual or modality from those recorded in another (Fig.~\ref{fig:conversion}a,b). We first examine conversion across individuals within a modality, combining the stimulus image with other individuals' responses to predict activity in a held-out individual. Adaptation sets for the target-specific linear read-out range from 100 images to the full training set. Our model outperforms baselines using publicly available image features at every adaptation set size on THINGS-EEG2, THINGS-MEG, TVSD-MUA and THINGS-fMRI (Fig.~\ref{fig:conversion}c,d). With 1,000 adaptation images, noise-normalized correlations reach 26.4\% on THINGS-EEG2 and 35.6\% on THINGS-MEG, compared with 20.6\% and 29.1\%, respectively, for the strongest baseline, with gains in all 14 participants (Supplementary Fig.~\ref{fig:s_conv}a). With all training images, we evaluate ten representative methods including hyperalignment~\cite{haxby2011hyperalignment} and the shared response model~\cite{chen2015srm}. On THINGS-MEG, NeuroPlato scores 55.6\%, compared with 48.4\% for the strongest alternative (Supplementary Table~\ref{tab:s_conv_all} and Supplementary Fig.~\ref{fig:s_conv}a).

From human neural recordings alone, NeuroPlato predicts how neuronal populations in macaque visual cortex respond to individual images (Fig.~\ref{fig:conversion}d, bottom). We hold out each of the two macaques in turn during pretraining and describe its electrodes by location, cortical area and response profiles from unlabelled trials. Without paired image--response data from the target animal, NeuroPlato predicts macaque MUA from human EEG, MEG and fMRI with scores of 32.9\%, 37.9\% and 36.9\%, respectively. All three exceed the 18.9--26.2\% achieved by direct ridge regression trained on paired responses to 1,000 images for EEG and MEG or 303 for fMRI. With all training images, scores reach 47.8--51.1\% for NeuroPlato and 35.8--42.5\% for ridge regression (Fig.~\ref{fig:conversion}d, bottom). Converted signals also preserve image identity. In individuals included in pretraining, adapted NeuroPlato outperforms ridge regression in both top-1 and pairwise image identification across all seven directions within and between species (Supplementary Fig.~\ref{fig:s_conv}e).

Within individuals, paired recordings reveal how well one measurement of a visual response predicts another (Fig.~\ref{fig:conversion}e). In TVSD, the same electrodes record MUA and LFP in macaque V1, V4 and IT~\cite{papale2025tvsd}. The source and target signals come from separate presentations of each image. Given the source signal and stimulus image, NeuroPlato scores 72.0\% for MUA-to-LFP conversion and 79.0\% in the reverse direction, compared with 70.1\% and 77.0\%, respectively, for OpenCLIP ViT-H~\cite{cherti2023openclip} combined with the source signal (Supplementary Fig.~\ref{fig:s_conv}b). Recordings from 19 participants in the Natural Object Dataset (NOD)~\cite{gong2023nod,zhang2025nod} extend this analysis to single-trial conversion between electrophysiological and haemodynamic signals. NeuroPlato outperforms direct ridge regression and the OpenCLIP baseline in all six directions among EEG, MEG and fMRI (all $P\leq1.2\times10^{-5}$, Fig.~\ref{fig:conversion}e).

In THINGS, we examine conversion across both modalities and individuals using MEG and fMRI recordings from separate groups viewing the same images~\cite{hebart2023thingsdata} (Fig.~\ref{fig:conversion}f). Given the stimulus image and source recordings, NeuroPlato scores 61.5\% for MEG-to-fMRI conversion and 49.8\% in the reverse direction. With neural recordings alone, the corresponding scores are 58.3\% and 42.7\%, compared with 33.4\% and 32.2\% for direct ridge regression ($P=0.001$ and $P=0.009$). NeuroPlato also outperforms ridge regression in predicting fMRI and MEG responses from THINGS-EEG1 (37.7\% versus 17.4\% and 32.9\% versus 20.1\%, both $P=0.009$). The advantage for MEG-to-fMRI conversion extends to all eight visual regions in each participant (Supplementary Fig.~\ref{fig:s_conv}d). Time-resolved conversion reveals a progression from early to higher visual areas. In all three fMRI participants, MEG activity at 100--200~ms after image onset best predicts fMRI responses in V1--V3, whereas activity at 400--500~ms best predicts responses in the lateral occipital complex (LOC) and extrastriate body area (EBA) (Supplementary Fig.~\ref{fig:s_conv}c).

Restricting the source recordings to individual cortical areas reveals correspondences between the human and macaque visual hierarchies (Fig.~\ref{fig:conversion}g). Without adaptation, macaque V1 best predicts responses in 46--55\% of reliable voxels in human V1--V3. Macaque IT best predicts responses in 53--75\% of voxels in human LOC, EBA, IT, the fusiform face area (FFA) and the parahippocampal place area (PPA). In the reverse direction, human V1 and IT best predict MUA in their macaque counterparts after adaptation, and human V2 gives the highest score for macaque V4 (Fig.~\ref{fig:conversion}h). From human fMRI and target electrode descriptors, NeuroPlato also predicts each area's mean MUA time course without adaptation (Fig.~\ref{fig:conversion}i). The model captures the early transient peak in V1 and the more sustained responses in V4 and IT. Predicted and measured time courses correlate closely in all three areas of both macaques ($r\geq0.98$).

\subsection{Probing population codes in mouse visual cortex}\label{sec:mouse}

\begin{figure}[p]
\centering
\includegraphics[width=\linewidth]{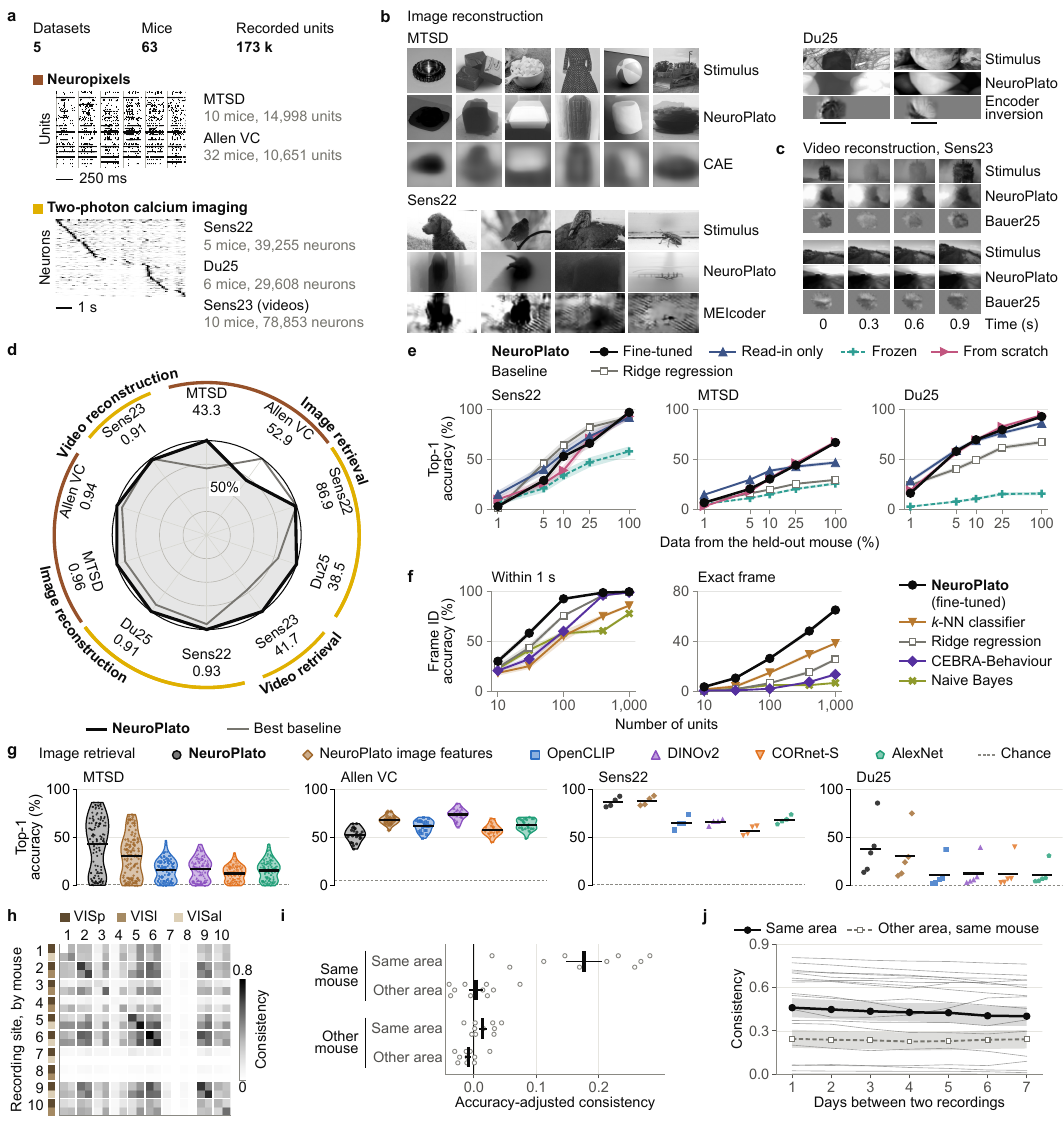}
\caption{\textbf{Decoding images and videos from mouse neuronal populations.}
\textbf{a}, Datasets with example MTSD spikes and Sens23 calcium signals.
\textbf{b,c}, Selected examples, one mouse per dataset, versus CAE~\cite{chen2024cae}, MEIcoder~\cite{sobotka2025meicoder}, encoder inversion~\cite{cobos2022metamers} and Bauer25~\cite{bauer2025movie}. Grey, masked regions. Bars, where reconstructions and stimuli correlate across images.
\textbf{d}, Axes span zero to the higher score. Arc colours as in \textbf{a}. Numbers, NeuroPlato's top-1 accuracy (\%) or mean normalized reconstruction score. Retrieval versus ridge regression, $P=0.002$ (MTSD, $n=9$ mice), 0.008 (Du25, $n=5$) and $4.8\times10^{-5}$ (Sens23, $n=8$).
\textbf{e}, One held-out mouse per dataset. Read-in only, input adaptation. From scratch, randomly initialized encoder. Ridge regression predicts NeuroPlato image embeddings. Shading, s.e.m. across 16 MTSD recordings or test images (Sens22, Du25).
\textbf{f}, Identification among 891 frames of Allen~VC Natural Movie~1 (mean $\pm$ s.e.m., five unit draws).
\textbf{g}, Top-1 image retrieval by NeuroPlato and ridge regression to each model's image features. NeuroPlato outperforms public models in all 18 MTSD, Sens22 and Du25 mice (each $P=7.6\times10^{-6}$). Dots, recordings or mice (Sens22, Du25). Lines, means.
\textbf{h}, Consistency across 20 MTSD probes (mouse--area pairs), mean embedding similarity of matching minus non-matching images.
\textbf{i}, Accuracy-adjusted consistency is higher for the same area within and across mice ($n=10$, $P<0.001$).
\textbf{j}, Consistency declines within probes (16 of 18 slopes negative, $P=8.4\times10^{-4}$), with no trend across areas within mice ($P=0.85$). Thin lines, probes. Thick lines and shading (\textbf{i}, lines), means $\pm$ s.e.m.
Two-sided paired $t$-tests, Holm-adjusted (\textbf{d,i}), or Wilcoxon signed-rank tests (\textbf{g,j}).
Stimuli, THINGS~\cite{hebart2019things}, Sens22~\cite{willeke2022sensorium}, Du25~\cite{du2025minimodel} (CC BY 4.0) and Sens23~\cite{turishcheva2023sensorium}.
}
\label{fig:mouse}
\end{figure}

Mouse spiking activity and two-photon calcium signals contribute to joint pretraining alongside human and macaque recordings. We examine visual coding across five datasets comprising 173,365 units in 63 mice (Fig.~\ref{fig:mouse}a). For our Mouse THINGS Spiking Dataset (MTSD), we used chronically implanted Neuropixels probes to record from 14,998 units in ten mice viewing 22,348 greyscale THINGS images~\cite{hebart2019things}. Recordings span primary visual cortex (VISp) and two higher visual areas (VISl and VISal).

At the population level, reconstructions from spikes and calcium signals preserve the size and position of objects in natural scenes (Fig.~\ref{fig:mouse}b,c and Supplementary Figs.~\ref{fig:s_recon_mouse} and~\ref{fig:s_recon_mouse_wide}). In two-way image identification using AlexNet features~\cite{krizhevsky2012imagenet,scotti2024mindeye2}, NeuroPlato achieves 76.7\% on Sens22~\cite{willeke2022sensorium} and 85.4\% on Du25~\cite{du2025minimodel}, compared with 72.0\% for MEIcoder~\cite{sobotka2025meicoder} and 73.5\% for encoder inversion~\cite{cobos2022metamers}, respectively (Supplementary Table~\ref{tab:s_recon}). For images reconstructed from VISp spikes in MTSD, accuracy reaches 74.4\%, compared with 53.3\% for MEIcoder (Supplementary Table~\ref{tab:s_recon}).

In MTSD mice included in training, NeuroPlato improves top-1 retrieval accuracy among 100 images by 12.8 percentage points over ridge regression (43.3\% versus 30.5\%, $P=0.002$, Fig.~\ref{fig:mouse}d and Supplementary Table~\ref{tab:s_mouse_retr}), with gains in 114 of 126 recordings. On Du25, accuracy among 500 images rises from 30.6\% to 38.5\% ($P=0.008$, Fig.~\ref{fig:mouse}d). On Sens23~\cite{turishcheva2023sensorium}, NeuroPlato retrieves 1-s video segments with 41.7\% top-1 accuracy, compared with 30.1\% for ridge regression ($P=4.8\times10^{-5}$, Fig.~\ref{fig:mouse}d). To transfer the decoder to a new mouse, we adapt only the input mapping for its neurons, keeping the backbone frozen (Fig.~\ref{fig:mouse}e). With approximately 10\% of the training images from the held-out MTSD mouse, accuracy reaches 38.6\% across 16 recordings, compared with 30.4\% for full fine-tuning and 19.9\% for ridge regression. At this training fraction, input adaptation outperforms training from scratch in 15 of 16 MTSD recordings (mean accuracy from scratch, 31.1\%) and in the held-out Sens22 mouse (56.0\% versus 39.0\%). With all training images, full fine-tuning reaches 66.9\% on MTSD, 97.0\% on Sens22 and 92.8\% on Du25 (Fig.~\ref{fig:mouse}e).

In Allen~VC~\cite{siegle2021allen}, the temporal precision of decoding increases with the number of neurons sampled (Fig.~\ref{fig:mouse}f). We identify frames of Natural Movie~1 from 330-ms windows of VISp activity. With 100 units, NeuroPlato identifies the viewed frame to within 1~s in 92.8\% of trials, compared with 76.0\% for ridge regression from spike counts to DINO features and 60.4\% for CEBRA-Behaviour~\cite{schneider2023cebra}. Increasing the population from 100 to 1,000 units raises exact-frame accuracy from 26.6\% to 65.3\%. At 1,000 units, accuracy reaches 38.7\% for a $k$-nearest-neighbour classifier on spike counts, 25.8\% for ridge regression to DINO features and 13.8\% for CEBRA-Behaviour (Fig.~\ref{fig:mouse}f). For still images, we examine how the choice of visual features affects retrieval by ridge regression (Fig.~\ref{fig:mouse}g). NeuroPlato outperforms ridge decoders trained to predict OpenCLIP, DINOv2, CORnet-S or AlexNet features on both spiking (MTSD) and calcium recordings (Sens22 and Du25), with gains in all 18 mice.

On Sens23, reconstructed videos capture changes in the distribution of light and dark regions across frames (Fig.~\ref{fig:mouse}c). Compared with Bauer25~\cite{bauer2025movie}, NeuroPlato more than doubles 50-way frame identification accuracy (22.8\% versus 9.6\%, $P=0.008$) and improves two-way sequence identification from 76.9\% to 86.0\% ($P=0.016$, Supplementary Table~\ref{tab:s_video}).

For single-neuron encoding, image encoders adapted to mouse recordings outperform the frozen OpenCLIP ViT-H/14 backbone~\cite{cherti2023openclip} across all visual areas examined (all $P<0.001$, Supplementary Fig.~\ref{fig:ed_mouse_enc} and Supplementary Table~\ref{tab:s_mouse_enc}). Noise-normalized correlations range from 47.2\% to 59.8\% across MTSD areas and reach 64.4\% on Sens22, compared with 38.3--50.3\% and 41.7\%, respectively, for the strongest frozen features. With only the linear read-outs refitted, the MTSD encoder also outperforms the strongest frozen features across six visual areas in Allen~VC (35.9--38.4\% versus 27.1--29.2\%, all $P\leq9.6\times10^{-6}$).

To examine the stability of population codes, we analyse 142 MTSD recordings from mice viewing the same 100 images over eight recording days per mouse (Fig.~\ref{fig:mouse}h). We measure consistency between recordings by subtracting the mean cosine similarity of decoder embeddings for different images from that for matching images. After adjustment for retrieval accuracy, consistency is higher for the same visual area than for different areas (Fig.~\ref{fig:mouse}i). The mean difference is 0.173 within mice and 0.023 across mice (both $P<0.001$). Within probes, mean consistency declines from 0.46 for recordings one day apart to 0.40 for recordings seven days apart, retaining 87\% of the one-day value ($P=8.4\times10^{-4}$, Fig.~\ref{fig:mouse}j). Consistency between areas within mice remains largely stable (Fig.~\ref{fig:mouse}j). Population codes thus share area-specific features across mice while changing gradually at individual recording sites.

\subsection{Shared principles of visual coding across species}\label{sec:mechanism}

\begin{figure}[p]
\centering
\includegraphics[width=\linewidth]{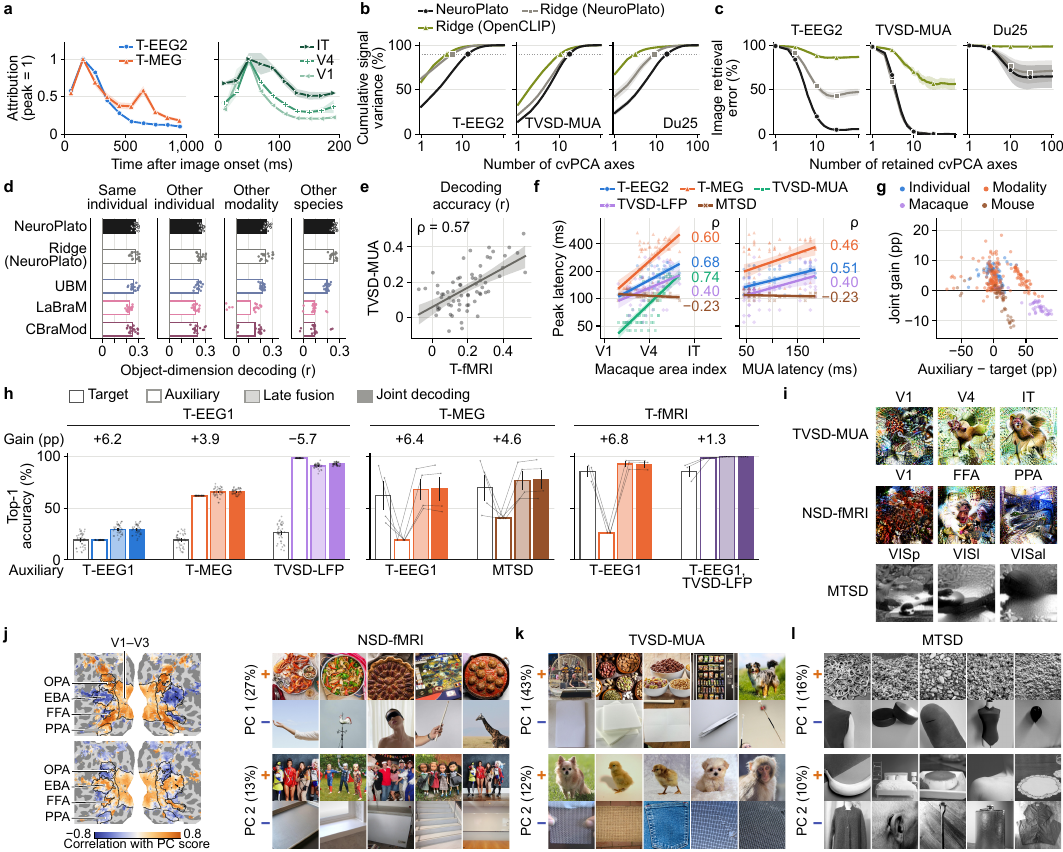}
\caption{\textbf{Shared principles of visual coding across humans, macaques and mice.}
\textbf{a}, Peak-normalized attribution over time. Bands, s.e.m. across participants (10 EEG, 4 MEG) or range across two macaques.
\textbf{b}, Cumulative signal (stimulus-related) variance of neural embeddings from cross-validated principal component analysis (cvPCA)~\cite{stringer2019high}. Markers, 90\% of the variance.
\textbf{c}, Top-1 image-retrieval error with the leading cvPCA axes. Shading in \textbf{b,c}, s.e.m. across individuals (10 T-EEG2, 2 TVSD-MUA, 5 Du25). With ten dimensions, $P=9.6\times10^{-8}$ for NeuroPlato versus Ridge (NeuroPlato) across eight benchmarks (two-sided Wilcoxon signed-rank test, $n=37$).
\textbf{d}, Linear decoder transfer for 66 object dimensions. Bars, means across 18 target recordings (dots). NeuroPlato versus UBM, LaBraM and CBraMod across modalities and species, all $P<0.001$ (same test). Ridge baselines (\textbf{b--d}), regression onto image embeddings from NeuroPlato or OpenCLIP.
\textbf{e,f}, Spearman correlations across dimensions (\textbf{e}, $n=66$, $P=7\times10^{-7}$. \textbf{f}, $n=59$, 61, 66, 66 and 34 in legend order, both MTSD comparisons $P=0.19$). Lines, least-squares fits (95\% bootstrap confidence intervals).
\textbf{g}, Joint decoding gain over the best single input versus accuracy difference between inputs (pp, percentage points).
\textbf{h}, Mean $\pm$ s.e.m. across target participants (40 T-EEG1, 4 T-MEG, 3 T-fMRI). Pairs of T-EEG1 participants, $P=1.7\times10^{-20}$ (two-sided one-sample $t$-test on gain). Colours as in \textbf{g}.
\textbf{i}, Images maximizing predicted responses in two macaques, one NSD participant and pooled MTSD units.
\textbf{j--l}, Principal components of predicted image responses, pooled across eight NSD participants (\textbf{j}), two macaques (\textbf{k}) and ten mice (\textbf{l}). Photographs, highest ($+$) and lowest ($-$) scores. Maps, one participant.
}
\label{fig:mechanism}
\end{figure}

We use expected gradients~\cite{erion2021expected} to identify when and where neural activity contributes most to retrieval (Fig.~\ref{fig:mechanism}a and Supplementary Fig.~\ref{fig:ed1}a,e). In human EEG and MEG, attribution peaks 100--200~ms after image onset and is strongest in occipital cortex, where it reaches 2.7--4.3 times the cortical mean. In macaque MUA, attribution peaks at 40--60~ms in V1 and V4 and 40--80~ms in IT. In human fMRI, attribution per voxel is highest in V1. The reverse mapping captures cortical retinotopy, with predicted receptive-field centres closely matching measured centres across 465 V1--V3 voxels in one THINGS-fMRI participant~\cite{dumoulin2008prf,hebart2023thingsdata} ($r=0.93$ horizontally and $0.95$ vertically, Supplementary Fig.~\ref{fig:ed1}b). Median receptive-field size increases from primary to higher visual areas in all three species (Supplementary Figs.~\ref{fig:ed1}b and~\ref{fig:s_mech_stats}a).

The Platonic representation hypothesis~\cite{huh2024platonic,balestriero2026platonic} suggests that different systems can preserve similar geometric relationships among stimuli. Within individuals, NeuroPlato distributes signal variance over more dimensions than ridge regression (Fig.~\ref{fig:mechanism}b). With ten retained dimensions, it lowers image-retrieval error from 55.0\% to 40.7\% across humans, macaques and mice ($P=9.6\times10^{-8}$, Fig.~\ref{fig:mechanism}c). We next ask whether neural embeddings aligned through visual content also encode object properties along shared directions. We train a linear decoder on one recording to recover 66 object dimensions derived from human similarity judgements~\cite{hebart2023thingsdata} and test it without refitting on held-out concepts across individuals, modalities and species (Fig.~\ref{fig:mechanism}d). Across 18 human and macaque recordings, NeuroPlato outperforms UBM~\cite{banville2026universal}, LaBraM~\cite{jiang2024labram} and CBraMod~\cite{wang2025cbramod} in both cross-modal and cross-species transfer (all $P<0.001$). Mean correlations reach $r=0.250$ across modalities and $0.255$ across species, compared with $0.213$ and $0.195$ for UBM. NeuroPlato also identifies individual images more accurately than ridge regression from human EEG, MEG and fMRI (Supplementary Figs.~\ref{fig:s_geometry}g and~\ref{fig:s_geometry_levels}a).

Decoding the same dimensions directly from neural recordings links response timing to the visual hierarchy (Fig.~\ref{fig:mechanism}e,f). Across the 66 dimensions, decoding accuracy in human fMRI correlates with that in macaque MUA ($\rho=0.57$, $P=7\times10^{-7}$, Fig.~\ref{fig:mechanism}e). Dimensions preferentially represented in higher macaque visual areas tend to peak later in human EEG and MEG ($\rho=0.68$ and $0.60$, respectively) and in macaque MUA and LFP ($\rho=0.74$ and $0.40$, all $P\leq9\times10^{-4}$, Fig.~\ref{fig:mechanism}f). On 100 images shared across species, decoding profiles for 58 non-colour dimensions in mouse visual cortex correlate positively with those in human V1--V3 and macaque MUA (Supplementary Fig.~\ref{fig:s_dim}b). In both macaques and all five mice with paired recordings, category information is more readily decoded from higher visual areas than from primary visual cortex ($P=0.008$ in mice, Supplementary Fig.~\ref{fig:s_dim_classes}).

Recordings that share information about object properties can also provide complementary information about individual images at inference (Fig.~\ref{fig:mechanism}g,h, Supplementary Fig.~\ref{fig:s_xm_infer} and Supplementary Table~\ref{tab:s_joint}). Jointly decoding THINGS-EEG1 responses from two participants raises mean top-1 accuracy from 23.2\% for the better single input to 29.4\%, with gains for 39 of 40 participants ($P=1.7\times10^{-20}$). Adding THINGS-EEG1 improves accuracy by 6.4 percentage points on THINGS-MEG and 6.8 points on THINGS-fMRI, with gains for every participant. Adding MTSD spikes raises accuracy from 26.2\% to 42.5\% on THINGS-EEG1, with gains over EEG alone for all 40 participants ($P=4.7\times10^{-32}$, Supplementary Table~\ref{tab:s_joint}), and from 69.8\% to 77.9\% on THINGS-MEG, with gains for all four participants (Fig.~\ref{fig:mechanism}h). Across 360 combinations of a target recording and an auxiliary dataset, gains tend to be larger when the two inputs yield similar retrieval accuracies (Spearman's $\rho=-0.41$ between gain and absolute accuracy difference, 95\% confidence interval $-0.51$ to $-0.31$, Fig.~\ref{fig:mechanism}g).

Finally, we use the encoding model to probe neural selectivity with optimized and natural images~\cite{bashivan2019control}. For each neural target, we optimize an image to maximize the predicted response (Fig.~\ref{fig:mechanism}i). Predicted responses reach 6.6--12.7 standard deviations above the natural-image mean, compared with 2.5--4.9 for the most effective natural images. Across 1,854 THINGS object concepts~\cite{hebart2019things}, the model predicts preferences for animals in human face- and body-selective regions and for vehicles and furniture in place-selective regions (Supplementary Figs.~\ref{fig:ed1}c,f and~\ref{fig:s_mech_stats}b). These selectivity profiles are consistent across participants from different datasets (mean $r=0.81$, $P=0.001$). The first principal component of predicted responses to individual images tracks edge energy in humans, macaques and mice (Spearman's $|\rho|=0.59$, $0.64$ and $0.86$, respectively, Fig.~\ref{fig:mechanism}j--l). The second component distinguishes images of people from other images in humans and macaques (area under the receiver operating characteristic curve, 0.97 and 0.96, respectively), with chance-level discrimination in mice (0.50).

\section{Discussion}\label{sec:discussion}

NeuroPlato establishes a scalable foundation for modelling visual brain activity across recording modalities and species. Through joint pretraining on seven modalities in humans, macaques and mice, NeuroPlato links visual decoding, neural encoding and signal conversion in a shared representation space. In humans and macaques, the same pretrained backbone supports all three tasks without task-specific fine-tuning. For both single-trial and repetition-averaged image retrieval, NeuroPlato substantially outperforms the strongest baselines on human EEG, MEG and fMRI (Fig.~\ref{fig:decoding}b). In neural encoding, visual features aligned with neural activity outperform those of the frozen vision backbone on all six benchmarks (Fig.~\ref{fig:encoding}b). Signal conversion brings these two directions together. From non-invasive human recordings, NeuroPlato predicts how local neuronal populations in macaques respond to individual images, extending established comparisons of cortical organization and object representations across primates~\cite{kriegeskorte2008matching,meyer2025expansion}.

Our results suggest that models of visual brain activity can scale beyond the data available for any one modality or species. On THINGS-fMRI, adding recordings from other modalities and species accounts for more than half the gain in response prediction over individual-specific models. Sampling more images broadens the range of visual features available for learning, while presenting common stimuli to more individuals helps identify which distinctions generalize across brains. Given differences in acquisition costs and throughput~\cite{li2024atm,scotti2024mindeye2,siegle2021allen}, a practical strategy is to share a core set of images across experiments and sample more widely where recordings are easier to obtain. Future studies can test when predictions of human brain activity benefit more from broader stimulus coverage in macaques or mice than from additional human recordings.

The Platonic representation hypothesis~\cite{huh2024platonic,balestriero2026platonic} posits that systems learning from different observations of the world can converge on a shared representational geometry. A rotation can change the direction along which an object property is encoded while preserving pairwise distances between stimuli. NeuroPlato uses visual content as a common reference to align neural representations across experiments~\cite{girdhar2023imagebind}. A linear decoder of 66 object dimensions derived from human similarity judgements~\cite{hebart2023thingsdata} transfers between human and macaque neural embeddings without refitting, revealing shared directions for properties never specified as pretraining targets. Aligned representations can also retain complementary information about individual images, as shown in the retrieval gains from combining mouse spiking activity with human MEG. NeuroPlato draws on the information shared across brains to infer one individual's response from another's neural embedding without first reconstructing the stimulus. During pretraining, NeuroPlato also predicts the latent tokens of one recording from other recordings of the same image, an objective related to joint-embedding predictive architectures (JEPAs)~\cite{assran2025vjepa2}.

For brain-computer interfaces, representational alignment may reduce the amount of data needed to adapt a model to a new user~\cite{wen2023rapid}. Sensor descriptors derived from unlabelled recordings enable decoding before labelled trials are available, while neural reconstruction supports single-trial denoising without the stimulus image (Supplementary Figs.~\ref{fig:ed1}d and~\ref{fig:s_mech_stats}c). Fitting a user-specific linear read-out to labelled trials improves response prediction while keeping the shared representation fixed. These predictions may also guide the choice of images for adaptation. In one proposed scheme, NeuroPlato estimates a new user's responses to candidate images from recordings of previous users. The encoding model then selects images predicted to elicit distinct responses, with each observation refining the read-out and guiding the next presentation. A comparison with fixed sequences would establish whether adaptive selection reduces the time needed to reach a given decoding accuracy.

In comparative neuroscience, complementary measurements help trace object representations across time, cortical areas and species~\cite{cichy2014resolving,logothetis2001neurophysiological}. In human EEG and MEG, decoding accuracy tends to peak later for object dimensions preferentially represented in higher macaque visual areas. This correspondence emerges directly from the recordings, providing a biological reference for interpreting the alignment learned by NeuroPlato. Our chronic Neuropixels recordings in mice extend these comparisons beyond primates. In both macaques and mice, category information is more readily decoded from higher visual areas than from primary visual cortex. Model-guided experiments~\cite{bashivan2019control,wang2025foundation} could test whether this advantage persists when low-level features such as edge energy are matched across categories.

A related question is how visual representations shared across individuals change within each brain over time. In MTSD, decoder embeddings are more consistent across mice for the same visual area than for different areas, yet consistency at a given site declines over days (Fig.~\ref{fig:mouse}i,j). We evaluate cross-species prediction of MUA in two macaques held out in turn and decoder adaptation in one held-out mouse from each of three datasets. Larger longitudinal studies could distinguish individual variation in transfer from changes within the same brain. Tracking the same neuronal populations during learning would test whether the object dimensions that generalize best across individuals are also the most stable. The broader promise of cross-brain prediction is to reveal how neural circuits that differ across species and change with experience come to represent the same world.

\section{Methods}\label{sec:methods}

\begingroup
\setlength{\emergencystretch}{1em}
\renewcommand{\paragraph}[1]{\par\addvspace{7pt plus 2pt}\noindent\textbf{#1.}\hspace{0.5em}\ignorespaces}

We jointly pretrain NeuroPlato across seven recording modalities in humans, macaques and mice, using visual stimuli to align neural representations. We assess visual decoding, neural encoding and signal conversion on held-out images and in new individuals. We examine how performance scales with data and computation and compare visual representations across cortical areas, time and species. The Supplementary Information provides full protocols, model specifications and experimental procedures.

\paragraph{Datasets}
Our training and evaluation corpus comprises 6.5 million trials in response to 189,000 images across 16 datasets (Supplementary Sec.~\ref{sec:si_datasets} and Supplementary Table~\ref{tab:s_datasets}). Human EEG recordings come from THINGS-EEG1~\cite{grootswagers2022eeg1}, THINGS-EEG2~\cite{gifford2022eeg2} and Alljoined-1.6M~\cite{xu2025alljoined16m}, and MEG recordings from THINGS-MEG~\cite{hebart2023thingsdata} and Active Visual Semantics (AVS)~\cite{sulewski2026avs}. We use fMRI from THINGS-fMRI~\cite{hebart2023thingsdata}, CNeuroMod-THINGS~\cite{stlaurent2026cneuromod}, the Natural Scenes Dataset (NSD)~\cite{allen2022nsd}, LAION-fMRI~\cite{zerbe2026laionfmri}, BOLD5000~\cite{chang2019bold5000} and the Caption Scene Dataset (CSD)~\cite{csd2026}. The Natural Object Dataset (NOD)~\cite{gong2023nod,zhang2025nod} includes all three modalities. The THINGS Ventral-stream Spiking Dataset (TVSD)~\cite{papale2025tvsd} provides MUA and LFP from the same electrodes in V1, V4 and inferior temporal cortex (IT) of two macaques. Mouse recordings comprise spikes from our Mouse THINGS Spiking Dataset (MTSD) and two-photon calcium signals from Sensorium 2022 (Sens22)~\cite{willeke2022sensorium} and Du et al.\ (Du25)~\cite{du2025minimodel}. We use two additional mouse datasets, Allen Visual Coding (Allen~VC)~\cite{siegle2021allen} and Sensorium 2023 (Sens23)~\cite{turishcheva2023sensorium}, for downstream analyses in mice.

\paragraph{Mouse THINGS Spiking Dataset}
We adapted the TVSD paradigm for ten wild-type male C57BL/6J mice aged 10--12 weeks. Using chronically implanted Neuropixels 1.0 probes~\cite{bimbardAdaptableReusableLight2025}, we recorded from the primary (VISp), lateromedial (VISl) and anterolateral (VISal) visual areas of the left hemisphere. Each mouse completed eight sessions on separate days while awake and head-fixed, with free access to a running wheel. Each mouse viewed 22,348 greyscale THINGS images~\cite{hebart2019things} normalized for luminance and contrast. We divided 22,248 images into eight subsets with disjoint object categories, one per session, and presented each image eight times. The remaining 100 images appeared 10 or 20 times each in every session. Images appeared in random order for 100~ms each, separated by 200-ms grey intervals. We sorted spikes separately for each probe and session using Kilosort~2. MTSD comprises 14,998 units across 142 recordings, each covering one area in one mouse on one day.

\paragraph{Preprocessing}
We align responses to image onset or, for AVS, fixation onset (Supplementary Sec.~\ref{sec:si_prep}). For NeuroPlato, we use the first second of THINGS-EEG2 and THINGS-MEG responses, with session-wise whitening for EEG and participant-wise Euclidean alignment for MEG. For TVSD, we retain baseline-corrected responses from image onset to 200~ms for MUA and 298~ms for LFP. We use single-trial fMRI estimates from voxels selected by anatomical or functional criteria. Mouse inputs for pretraining comprise square-root-transformed spike counts in 10-ms bins over 200~ms or one deconvolved calcium response per neuron per image presentation. We estimate preprocessing statistics from training recordings. For held-out individuals, we use their own unlabelled recordings. For AVS, NOD-EEG and NOD-MEG, whitening uses all unlabelled trials in each session, including test trials.

\paragraph{Dataset splits}
We retain the original test images (Supplementary Sec.~\ref{sec:si_splits}). We exclude from training the 372 THINGS concepts represented in the THINGS-EEG2, THINGS-MEG and TVSD test sets and 149 further concepts reserved for validation. We identify these concepts using THINGS annotations, a pretrained image--text classifier for BOLD5000, LAION-fMRI, CSD, Sens22 and Du25, and ImageNet classes and their parent categories for NOD. For NSD and AVS, we exclude test images by identity alone. We evaluate retrieval in new individuals using fivefold cross-validation for THINGS-EEG2, THINGS-MEG, TVSD, THINGS-fMRI and NSD, and separate cohorts for seven other datasets. Each fold holds out individuals simultaneously across datasets and modalities. Four additional NSD participants are excluded from all joint pretraining runs. For held-out humans and macaques, we estimate sensor descriptors from unlabelled recordings without updating decoder weights.

\paragraph{Sensor descriptors and tokenization}
A trial $\mathbf{X}\in\mathbb{R}^{C\times T}$ contains $T$ samples from each of $C$ recording sites (Supplementary Sec.~\ref{sec:si_model}). The tokenizer and detokenizer share a 128-dimensional sensor embedding $\mathbf{e}_c$ at each site $c$. Except for fMRI, descriptors include sensor position, orientation, type and mean response over unlabelled trials. For training participants, EEG and MEG descriptors also include regression coefficients on image features. Mouse descriptors include tuning fingerprints along 64 shared image feature directions. For fMRI, we use voxel coordinates, region labels and correlations with mean responses in cortical regions and patches. We divide EEG, MEG, MUA, LFP and mouse spiking activity into ten temporal patches. Within each patch, 64 learned modality-specific queries pool responses across sites by attention. For fMRI, local cross-attention pools voxel responses around 256 cortical centres, with each voxel contributing to its eight nearest centres. For calcium imaging, we sum weighted responses within each of 128 spatial patches.

\paragraph{Shared representation space}
The multimodal transformer comprises 12 blocks of width 384. Each block applies self-attention over time and then over space, with a feed-forward layer after each operation~\cite{vaswani2017attention}. Modalities share attention and normalization parameters but have separate input projections, feed-forward layers and read-out queries~\cite{bao2022vlmo}. Direct linear paths to the read-out carry calcium responses from neurons seen during training and voxel responses from training participants outside THINGS-fMRI. A shared projection head maps the read-out to a neural embedding $\mathbf{z}$. A trainable image projection head pools patch tokens from layers 8, 11, 16 and 24 of a frozen OpenCLIP ViT-H vision transformer~\cite{cherti2023openclip} to produce a visual embedding $\mathbf{v}$. Both embeddings lie in $\mathbb{R}^{D}$, with $D=1{,}024$.

\paragraph{Neural response generation}
Given a visual or neural embedding $\mathbf{u}$ and target modality $m'$, the detokenizer generates $J=128$ latent sources $\mathbf{b}_{p,1},\ldots,\mathbf{b}_{p,J}$ for each temporal patch $p$ and mixes them at each target site $c$,
\begin{equation}
\begin{aligned}
\left[\mathbf{b}_{p,1},\ldots,\mathbf{b}_{p,J}\right]
&=\mathrm{Linear}_{m'}\bigl(\mathrm{MLP}(\mathbf{u},t'_p,\Delta'_p,m',\eta)\bigr),\\
\hat{\mathbf{x}}'_{c,p} &= \frac{1}{\sqrt{J}}\sum_{j=1}^{J}w'_{c,j}\,\mathbf{b}_{p,j}.
\end{aligned}
\label{eq:m_detok}
\end{equation}
The shared multilayer perceptron (MLP) is conditioned on patch centre $t'_p$, duration $\Delta'_p$, target modality and input type $\eta$ (visual or neural). A modality-specific linear layer produces the source waveforms $\mathbf{b}_{p,j}$, and a second shared MLP predicts the sensor weights $w'_{c,j}$ from the target sensor embedding $\mathbf{e}'_c$. After joint pretraining, we initialize the spike output layer and modality embedding from their MUA counterparts and train only these parameters on MTSD.

\paragraph{Training objectives}
For a batch of $B$ image--response pairs, we align neural and visual embeddings (Supplementary Sec.~\ref{sec:si_training}) with a bidirectional contrastive loss~\cite{radford2021clip},
\begin{equation}
\mathcal{L}_{\mathrm{con}}
=-\frac{1}{2B}\sum_{b=1}^{B}
\left[
\log\frac{\exp(S_{bb}/\tau)}{\sum_{b'\in\mathcal{N}_b}\exp(S_{bb'}/\tau)}
+\log\frac{\exp(S_{bb}/\tau)}{\sum_{b'\in\mathcal{N}_b}\exp(S_{b'b}/\tau)}
\right],
\label{eq:m_con}
\end{equation}
where $S_{bb'}=\cos(\mathbf{z}_b,\mathbf{v}_{b'})$, $\tau$ is a learned modality-specific temperature and $\mathcal{N}_b$ excludes other presentations of the same image. The augmentation loss $\mathcal{L}_{\mathrm{aug}}$ applies the same objective after temporal truncation and sensor subsampling, or neuron subsampling alone for calcium imaging. We omit it for fMRI. A Huber loss $\mathcal{L}_{\mathrm{gen}}$ trains the detokenizer to predict responses from image embeddings. From step 1,000, we replace the image embedding with the mean of unit-normalized neural embeddings from other recordings of that image with probability 0.5 whenever available. An anchor loss $\mathcal{L}_{\mathrm{anc}}$ aligns a linear projection of $\mathbf{v}$ with the image embedding used for diffusion. We sum $\mathcal{L}_{\mathrm{con}}+\mathcal{L}_{\mathrm{aug}}+0.5\,\mathcal{L}_{\mathrm{anc}}+\mathcal{L}_{\mathrm{gen}}$ across active data sources with source-specific weights, omitting $\mathcal{L}_{\mathrm{gen}}$ for MTSD during joint pretraining.

\paragraph{Joint pretraining}
We train the neural encoder, image projection head and detokenizer from scratch for 10,000 steps, with all seven modalities contributing at each step (Supplementary Sec.~\ref{sec:si_training}). Each source batch pairs 128 images (256 for NSD) with responses from one randomly selected training individual. In two additional batches per step, we pair recordings by image, apply $\mathcal{L}_{\mathrm{con}}$ to their joint embeddings and predict the transformer tokens of one masked recording per image from the others, weighting the mean squared error by 0.5. We use Muon~\cite{jordan2024muon} for tokenizer and transformer weight matrices and AdamW~\cite{loshchilov2019adamw} for the remaining parameters. We select the checkpoint with the highest top-1 retrieval accuracy on validation images from training individuals and freeze the pretrained weights for downstream human and macaque analyses.

\paragraph{Image retrieval and decoding baselines}
We rank candidate images by cosine similarity to the neural embedding (Supplementary Sec.~\ref{sec:si_retrieval}). We either average embeddings across repetitions before ranking or rank candidates separately for each trial and average top-1 accuracy. For the main NSD cohort, we average accuracy in each direction over 30 draws of 300 candidates from 1,000 test pairs, always including the match. We train or fine-tune NICE~\cite{song2024nice}, ATM~\cite{li2024atm}, the UBP projector~\cite{wu2025ubp}, EEGNet~\cite{lawhern2018eegnet}, CBraMod~\cite{wang2025cbramod}, LaBraM~\cite{jiang2024labram}, UBM~\cite{banville2026universal} and the MindEye2 brain module~\cite{scotti2024mindeye2} using the same image splits, concept exclusions and evaluation procedure as for NeuroPlato (Supplementary Sec.~\ref{sec:si_baselines}). Where training configurations vary, we select them by validation retrieval accuracy. We evaluate UBM under both NeuralBench and the shared protocol.

\paragraph{Image reconstruction}
We reconstruct images using a frozen Stable Diffusion XL model~\cite{podell2024sdxl} and IP-Adapter~\cite{ye2023ipadapter} (Supplementary Sec.~\ref{sec:si_recon}). From neural embeddings and transformer outputs, a neural conditioner predicts a global image embedding and a latent representation that initializes image-to-image sampling. For most human and macaque datasets, we average standardized predictions from individual-specific kernel ridge regression and an MLP trained across datasets. We use kernel ridge regression alone for LAION-fMRI. For NSD-fMRI, shared reconstruction heads also predict image tokens. We assess reconstructions using eight metrics of pixel and structural similarity, feature-based identification and distance in visual feature spaces~\cite{ozcelik2023braindiffuser,scotti2023mindeye}.

\paragraph{Scaling analysis}
We vary training set size, training duration and model size separately, training on all seven modalities (Supplementary Sec.~\ref{sec:si_scaling}). To vary model size, we increase transformer width and depth together, yielding 14.5, 67.7, 220.1 and 515.0 million parameters in the neural tokenizers and transformer, excluding individual-specific fMRI maps and per-neuron calcium embeddings. We estimate training compute as three times the neural encoder's cumulative forward-pass cost. We record top-1 validation error every 100 steps and fit a power law to the lowest error attained within each budget using least squares in log--log space. For encoding, we hold training duration fixed at 10,000 steps and fit a power law relating unnormalized single-trial validation correlations to the number of distinct image--individual pairs (24,165--1,470,995).

\paragraph{Visual encoding}
Following a common benchmark protocol~\cite{gokce2026multimodal}, we fit ridge read-outs from image features to neural responses for each individual and region (Supplementary Sec.~\ref{sec:si_encoding}). Leave-one-out cross-validation on training images determines the ridge penalty and, for each region, the features with the highest mean correlation across individuals. For NeuroPlato, we use features from the image projection head. At each site $c$, we compute Pearson's $r_c$ between predicted and repetition-averaged test responses. Given the benchmark noise ceiling $\nu_c$, we average $r_c/\sqrt{\nu_c}$ over sites with $\sqrt{\nu_c}>0.1$, then over individuals and regions. Cortical maps show explained variance ($R^2$). For direct predictions from image embeddings via the detokenizer, we report the median $r_c/\sqrt{R_c}$ across sites with Spearman--Brown-corrected split-half reliability $R_c>0.1$. We compare individual-specific, modality-specific and joint models. MEG training also includes NSD-fMRI. For held-out individuals, we refit only the detokenizer's sensor weights by ridge regression on 100, 1,000 or 6,000 image--response pairs (at most 4,992 for THINGS-fMRI).

\paragraph{Neural signal conversion}
For image-assisted conversion across individuals, a ridge read-out predicts target responses from image features, source responses and two detokenizer predictions, one from each input (Supplementary Sec.~\ref{sec:si_conversion}). All methods use identical nested adaptation sets ranging from 100 to all available training images. We use the same inputs for MUA--LFP conversion between separate repetitions in TVSD and MEG--fMRI conversion across THINGS participants. For single-trial conversion within 19 NOD participants, we omit the image projection features. For signal-only conversion, we average unit-normalized source embeddings first across repetitions and then across individuals. The detokenizer maps this mean to responses at the target sites. For held-out macaques, pretraining excludes both MUA and LFP from the target animal. Target electrode descriptors comprise position, cortical area and response profiles from unlabelled trials. For predictions after adaptation, we fit a ridge read-out to measured responses from the converted responses alone or together with the source responses. Scoring follows direct prediction, except for NOD, where single presentations preclude reliability normalization.

\paragraph{Encoding and decoding in mice}
For single-neuron encoding, we adapt OpenCLIP ViT-H/14 to mouse recordings with low-rank adapters~\cite{hu2022lora} (Supplementary Sec.~\ref{sec:si_mouse_enc}). For comparisons across areas, we fine-tune NeuroPlato's image projection branches for layers 8 and 11 and compare adapted and frozen features using session-specific linear read-outs.
For decoding, we use the jointly pretrained model on MTSD, Sens22 and Du25 (Supplementary Sec.~\ref{sec:si_mouse_dec}). For Allen~VC natural scenes and Sens23, which are not part of pretraining, we fine-tune the entire neural encoder. Ridge regressions map decoder features to diffusion inputs. For one held-out mouse per pretraining dataset, we estimate tuning fingerprints from nested subsets of image--response pairs, even for frozen decoders. We compare frozen decoding, adaptation of the input mapping alone and full encoder fine-tuning against ridge regression from responses to image embeddings.

\paragraph{Temporal precision and stability of population codes}
We identify frames of Natural Movie~1 among 891 candidates using 330-ms windows of VISp activity in Allen~VC (Supplementary Sec.~\ref{sec:si_mouse_dec}). We fine-tune the pretrained NeuroPlato on Allen~VC natural scenes and MTSD, then on the movie. CEBRA-Behaviour~\cite{schneider2023cebra} and nearest-neighbour, ridge and Gaussian naive Bayes read-outs of spike counts use the movie alone. All methods use identical units and repetitions. We also identify frames after projecting embeddings onto 3--128 dimensions (Supplementary Fig.~\ref{fig:s_geometry}a--d). Across MTSD recordings, consistency is the mean cosine similarity of decoder embeddings for matching images minus that for different images among 100 shared stimuli. For pairs from different mice, we fit a quadratic regression of consistency on the geometric mean of the two retrieval accuracies. We compare residuals for the same and different areas within and across mice. Separately, we fit a linear trend in consistency over intervals of 1--7 days for each eligible probe.

\paragraph{Attribution, denoising and neural selectivity}
We measure the drop in neural--visual cosine similarity after occluding each location in the $8\times8$ image feature map (Supplementary Sec.~\ref{sec:si_mech}). Expected gradients~\cite{erion2021expected} attribute this similarity to recording sites and time points. For EEG and MEG, we propagate attribution to cortical sources through a template head model. To assess denoising, we reconstruct single trials without the image and correlate both recorded and reconstructed responses with the mean of held-out repetitions. We estimate receptive fields by weighting image locations by their contributions to prediction variance. We predict responses to 22,470 THINGS images, average them within 1,854 concepts to measure category preferences, and apply principal component analysis to the image-by-site matrices pooled across individuals. For nine neural targets, we optimize images in the Fourier domain~\cite{olah2017feature} to maximize predicted responses.

\paragraph{Object representations across recordings}
For each recording, we fit a ridge decoder from concept-averaged neural embeddings to 66 object dimensions derived from human similarity judgements~\cite{hebart2023thingsdata}. We test it on held-out concepts in the same and other recordings without refitting (Supplementary Sec.~\ref{sec:si_mech}). We also classify images into eight object categories using discriminant axes fitted to other datasets (Supplementary Fig.~\ref{fig:s_geometry}e,f). For direct decoding, we weight each site's response at each time bin by its correlation with the relevant dimension across training images. We average squared correlations across sites and identify the peak latency after smoothing over three bins. We compute a macaque area index by averaging area labels (1 for V1, 2 for V4 and 3 for IT) weighted by squared MUA correlations. We relate this index to peak latency using Spearman's $\rho$. To test for complementary information, we jointly decode recordings of the same image using two additional cross-modal attention layers. On identical candidate sets, we compare joint decoding with averaging normalized embeddings and measure gains over the best single input.

\paragraph{Statistics}
Group-level $t$-tests are two-sided and require at least three observations. The analysis unit is the individual, except for decoder transfer (recording) and mouse encoding (session) (Supplementary Sec.~\ref{sec:si_stats}). We use Wilcoxon signed-rank tests for spatial attribution, decoder transfer, consistency slopes and comparisons with ridge regression to image-model features. We apply Holm correction~\cite{holm1979simple} within panels unless otherwise specified. For cortical maps, we test for positive correlations using one-sided $t$-tests and control the false discovery rate at 0.05 across each participant's voxels using the Benjamini--Hochberg procedure~\cite{benjamini1995fdr}. Error bars show the s.e.m.\ across individuals unless indicated. We average the main retrieval scores over two seeds for individuals in training and independent held-out cohorts. Other analyses use one run or one per cross-validation fold unless specified. Supplementary Sec.~\ref{sec:si_images} describes how we sourced and selected figure images.
\par\endgroup

\backmatter

\begingroup
\hypersetup{urlcolor=blue,citecolor=black}

\section*{Data availability}
The human EEG datasets include \href{https://openneuro.org/datasets/ds003825}{THINGS-EEG1} (ds003825)~\cite{grootswagers2022eeg1} on OpenNeuro, \href{https://doi.org/10.17605/OSF.IO/3JK45}{THINGS-EEG2}~\cite{gifford2022eeg2} on the Open Science Framework (OSF) and \href{https://huggingface.co/datasets/Alljoined/Alljoined-1.6M}{Alljoined-1.6M}~\cite{xu2025alljoined16m} on Hugging Face. Figshare hosts the preprocessed \href{https://doi.org/10.25452/figshare.plus.21215246}{THINGS-MEG} and \href{https://doi.org/10.25452/figshare.plus.20492835}{THINGS-fMRI}~\cite{hebart2023thingsdata} recordings. The \href{https://registry.opendata.aws/avs/}{Active Visual Semantics}~\cite{sulewski2026avs} MEG dataset is available through the Registry of Open Data on AWS.
Additional human fMRI recordings are available from \href{https://doi.org/10.5281/zenodo.17881592}{CNeuroMod-THINGS}~\cite{stlaurent2026cneuromod}, \href{https://bold5000-dataset.github.io/website/download.html}{BOLD5000}~\cite{chang2019bold5000} and the \href{https://doi.org/10.57760/sciencedb.27580}{Caption Scene Dataset}~\cite{csd2026}. The \href{https://naturalscenesdataset.org/}{Natural~Scenes~Dataset}~\cite{allen2022nsd} requires a data access agreement. \href{https://laion-fmri.hebartlab.com/data_access.html}{LAION-fMRI}~\cite{zerbe2026laionfmri} recordings are public, but access to the original images requires a data use agreement. The three components of the Natural Object Dataset are available on OpenNeuro as \href{https://openneuro.org/datasets/ds004496}{NOD-fMRI} (ds004496)~\cite{gong2023nod}, \href{https://openneuro.org/datasets/ds005810}{NOD-MEG} (ds005810) and \href{https://openneuro.org/datasets/ds005811}{NOD-EEG} (ds005811)~\cite{zhang2025nod}.
The \href{https://doi.org/10.12751/g-node.hc7zlv}{THINGS Ventral-stream Spiking Dataset}~\cite{papale2025tvsd} provides macaque recordings, and \href{https://allensdk.readthedocs.io/en/stable/visual_coding_neuropixels.html}{Allen Visual Coding}~\cite{siegle2021allen} provides mouse Neuropixels recordings. For natural images, two-photon calcium imaging data are available from \href{https://gin.g-node.org/cajal/Sensorium2022}{Sensorium~2022}~\cite{willeke2022sensorium} and \href{https://doi.org/10.25378/janelia.28797638.v2}{A simplified minimodel of visual cortical neurons}~\cite{du2025minimodel}. GIN hosts video responses from the \href{https://gin.g-node.org/pollytur/sensorium_2023_dataset}{Sensorium~2023} competition cohort and the additional \href{https://gin.g-node.org/pollytur/sensorium_2023_data}{Sensorium~2023} cohort~\cite{turishcheva2023sensorium}.
OSF hosts the \href{https://doi.org/10.17605/OSF.IO/JUM2F}{THINGS}~\cite{hebart2019things} image database, photographs and metadata from \href{https://doi.org/10.17605/OSF.IO/JUM2F}{THINGSplus}~\cite{stoinski2024thingsplus} and 66-dimensional object embeddings derived from human similarity judgements in \href{https://doi.org/10.17605/OSF.IO/F5RN6}{THINGS similarity}~\cite{hebart2023thingsdata}. Additional stimulus images are available from \href{https://cocodataset.org/}{COCO}~\cite{lin2014coco} and \href{https://www.image-net.org/download.php}{ImageNet}~\cite{deng2009imagenet}. Use of stimulus images is subject to the respective providers' terms.
Researchers interested in accessing the Mouse THINGS Spiking Dataset (MTSD) may contact the corresponding authors for further information.

\section*{Code availability}
The source code and pretrained weights for NeuroPlato are available on \href{https://github.com/NeuroPlato/NeuroPlato}{GitHub} and \href{https://huggingface.co/NeuroPlato/neuroplato-base}{Hugging Face} and through the project webpage (\url{https://neuroplato.github.io}). The \href{https://github.com/epflneuroailab/multimodal-brain-scaling}{multimodal-brain-scaling} repository provides the preprocessing and evaluation code for the visual encoding benchmark~\cite{gokce2026multimodal}.

\par
\endgroup

\section*{Acknowledgements}
This work was supported by the Beijing Major Science and Technology Project (No. Z261100001226068, No. Z251100008125058), the NSFC Project (No.~T2622023), the Beijing Nova Program (No.~202604841279), and the Tsinghua University Dushi Program. We thank Ying Zhou and Zimo Zhangren for help with the mouse surgeries. %

\section*{Author contributions}
D.L., L.W. and X.J. conceived the project.
D.L., L.W. and X.J. designed the computational model.
D.L. performed the main experiments.
D.L., L.W. and X.J. analysed the results.
D.L., L.W., F.Y. and X.J. wrote the manuscript.
F.Y. and X.J. curated the chronic Neuropixels dataset.
All authors discussed the results and revised the manuscript.
L.W. and X.J. supervised the project.

\section*{Competing interests}
The authors declare no competing interests.

\clearpage
\makeatletter
\def\bpublisher#1{#1\@ifnextchar,{\NPafterpublisher}{}}
\def\NPafterpublisher,{\@ifnextchar\blocation{\NPprintlocation}{, }}
\def\NPprintlocation\blocation#1{%
  \def\NPplace{#1}\def\NPunknown{???}%
  \ifx\NPplace\NPunknown\else, \blocation{#1}\fi}
\makeatother
\bibliography{references}

\clearpage
\section*{Supplementary Information}
\setcounter{figure}{0}
\setcounter{table}{0}
\renewcommand{\theHfigure}{supp.\arabic{figure}}
\renewcommand{\theHtable}{supp.\arabic{table}}
\renewcommand{\figurename}{Supplementary Fig.}
\renewcommand{\tablename}{Supplementary Table}

\noindent\textbf{Contents}\par
\begin{figure}[p]
\centering
\includegraphics[width=\linewidth]{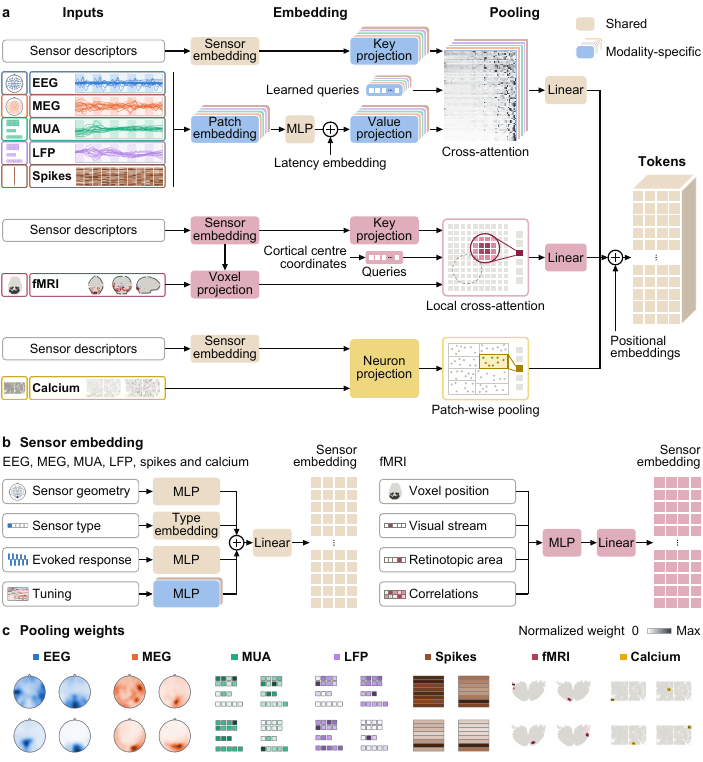}
\caption{\textbf{Tokenization of seven neural recording types.}
\textbf{a}, For EEG, MEG, MUA, LFP and mouse spikes, 64 learned queries pool sensor features within each of ten temporal patches. Their keys also depend on time-averaged patch embeddings (connection omitted). For fMRI, queries are computed from the coordinates of 256 cortical centres, and each voxel contributes to its eight nearest centres. The fMRI keys and voxel projections also depend on voxel positions relative to these centres. Calcium imaging uses 128 spatial patches during joint pretraining.
\textbf{b}, Six modalities share one sensor embedding network, and fMRI has its own. Positions are encoded as Fourier features, and sensor geometry also includes orientations. Evoked responses are averaged over unlabelled trials. Tuning coefficients are fitted on image--response pairs, with one MLP for EEG and MEG and another for mouse recordings, and omitted for held-out humans. Correlations relate each voxel to the mean responses of 14 cortical regions and 256 anatomical patches.
\textbf{c}, Each attention map shows the weights of one query, normalized to their maximum. Macaque electrode arrays span V1, V4 and IT from top to bottom. Calcium maps show each neuron's weight norm within a spatial patch.}
\label{fig:s_tok}
\end{figure}

\begin{figure}[p]
\centering
\includegraphics[width=\linewidth]{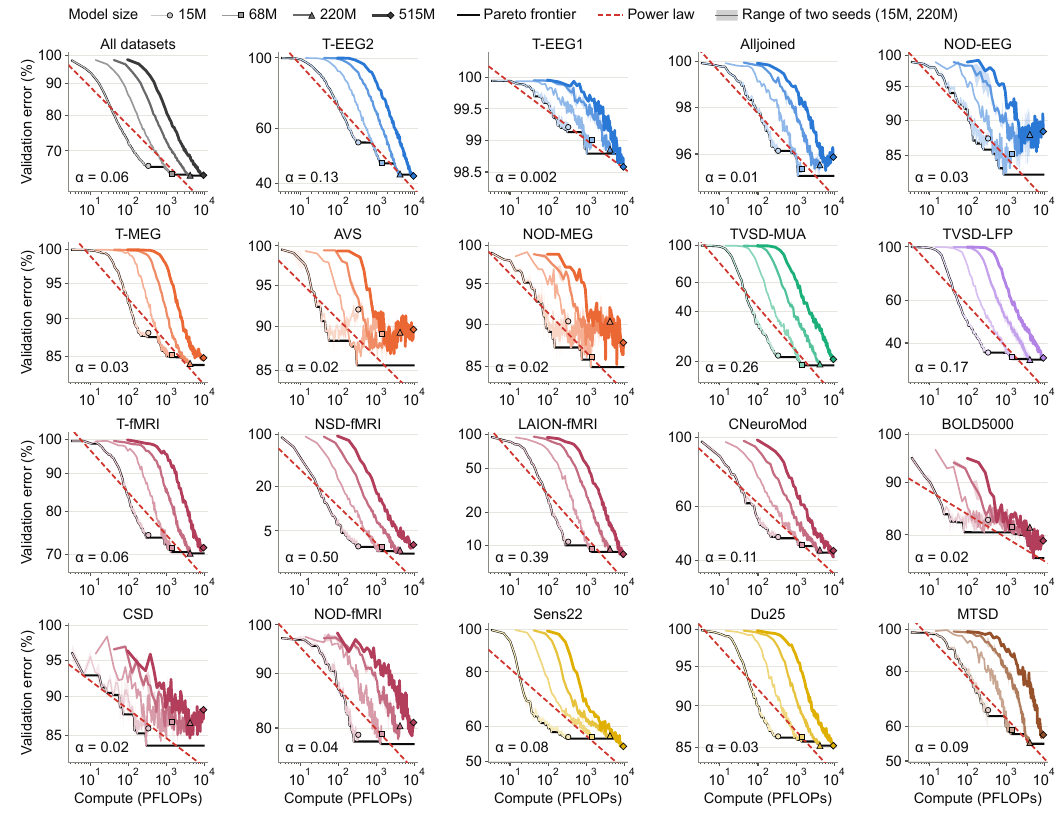}
\caption{\textbf{Visual retrieval across model sizes and training compute budgets.}
We scale transformer width and depth together with training data and duration fixed (10,000 steps). Parameter counts include the neural tokenizers and transformer, excluding individual-specific fMRI maps and per-neuron calcium embeddings. Training compute includes all seven modalities and paired recordings. The aggregate validation error weights the 19 dataset--modality combinations from all 16 pretraining datasets equally. Markers denote training endpoints. We retain two runs each for 15M and 220M and one each for 68M and 515M. The frontier gives the lowest error attained within each compute budget. Power-law fits ($\alpha$, exponent) use 24 logarithmically spaced budgets.}
\label{fig:s_scal_sizes}
\end{figure}

\begin{figure}[p]
\centering
\includegraphics[width=\linewidth]{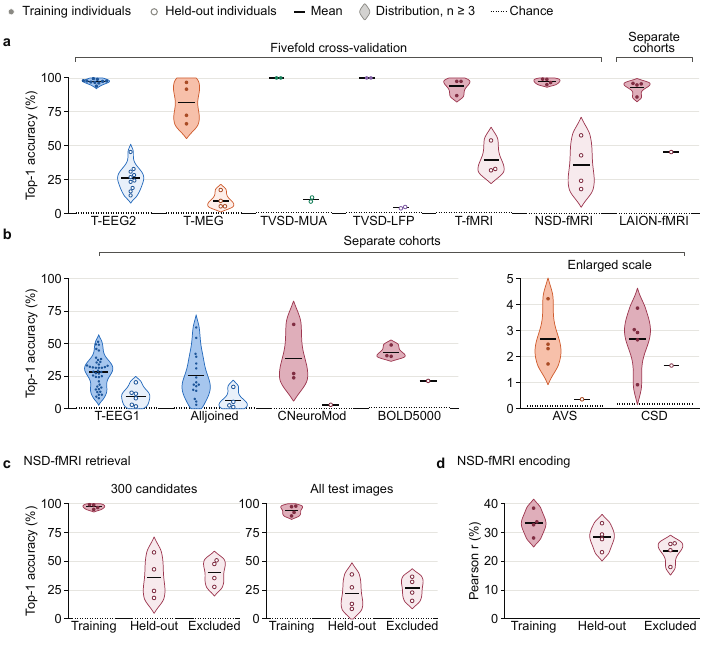}
\caption{\textbf{Image retrieval and visual encoding in training and held-out individuals.}
\textbf{a,b}, Retrieval averages across repetitions and uses all available test images (300 candidates for NSD-fMRI). In fivefold cross-validation, held-out scores come from models trained without that individual in any recording modality. Decoding uses unlabelled recordings from each new individual with model weights fixed. Two-sided one-sample $t$-tests against chance in held-out participants give Holm-adjusted $P=6.1\times10^{-5}$ for T-EEG2, $P=0.12$ each for T-MEG, T-fMRI, NSD-fMRI and T-EEG1 and $P=0.19$ for Alljoined (six datasets with $n\geq3$, Supplementary Table~\ref{tab:s_newind}).
\textbf{c}, Participants 1, 2, 5 and 7 are held out in turn by cross-validation, and participants 3, 4, 6 and 8 are excluded from all pretraining runs (neural-to-image retrieval versus chance, $P=0.005$, two-sided one-sample $t$-test, $n=4$). The full test set contains 1,000 images for each participant included in cross-validation, 930 for participants 3 and 6 and 907 for participants 4 and 8.
\textbf{d}, NSD encoding scores are unnormalized Pearson correlations across test images, averaged over voxels. Dots denote individuals throughout.}
\label{fig:ed_decoding}
\end{figure}

\begin{figure}[p]
\centering
\includegraphics[width=\linewidth]{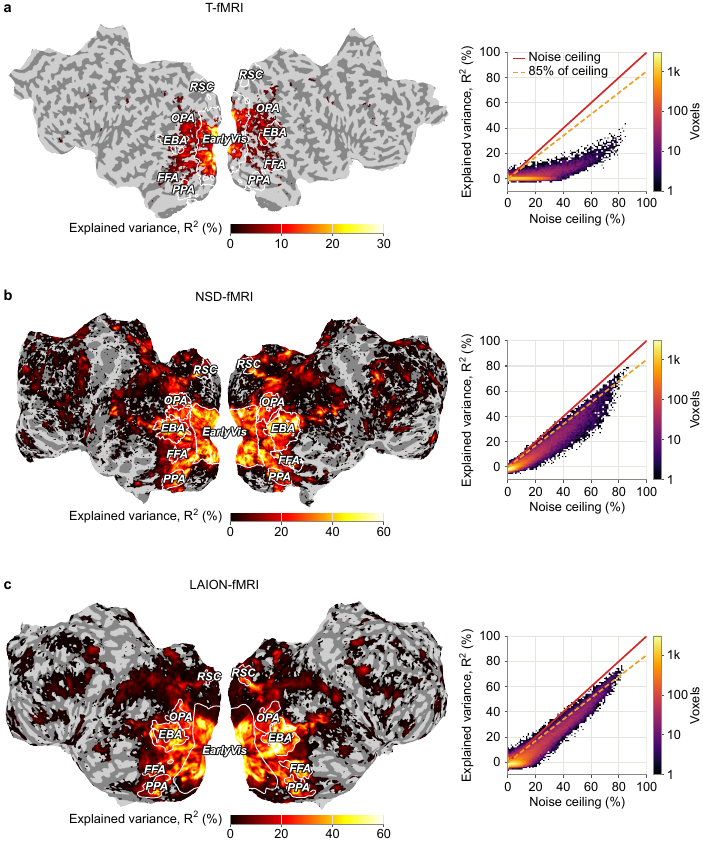}
\caption{\textbf{Explained variance across the cortex relative to the noise ceiling.}
Left, whole-cortex maps for the participants in Fig.~\ref{fig:encoding}e, using linear read-outs from the first NeuroPlato training seed. Test responses are averaged over 12 presentations for T-fMRI (\textbf{a}, 100 images), up to three for NSD-fMRI (\textbf{b}, 1,000 images) and the first three of 12 for LAION-fMRI (\textbf{c}, 881 images). The LAION-fMRI noise ceiling uses the same three presentations. Grey indicates FDR $q\geq0.05$ or no data. Both $R^2$ and the noise ceiling refer to the variance of repetition-averaged responses. RSC, retrosplenial cortex. Right, voxel counts by noise ceiling and explained variance.}
\label{fig:s_flat_ev}
\end{figure}

\begin{figure}[p]
\centering
\includegraphics[width=\linewidth]{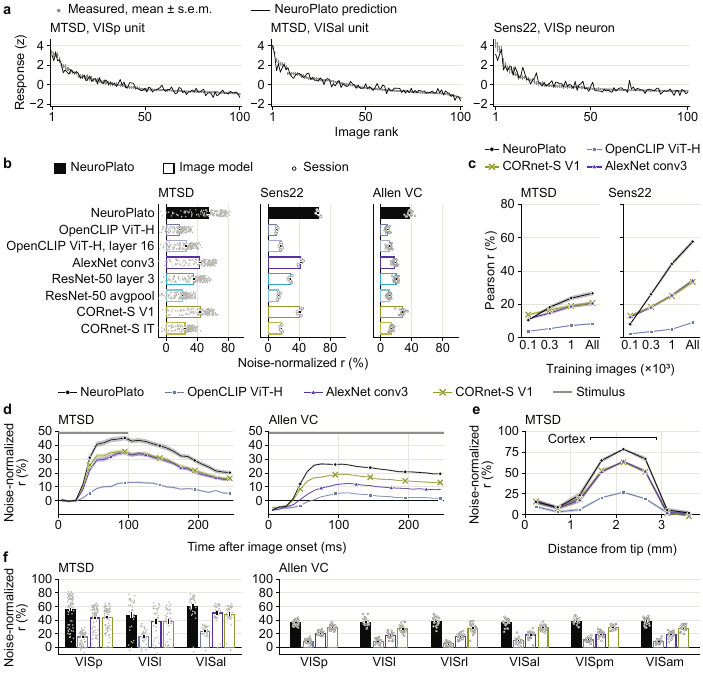}
\caption{\textbf{Encoding in mouse visual cortex.}
\textbf{a}, Best-predicted unit in each example, with test images ranked by measured response.
\textbf{b}, Session-specific linear read-outs from adapted and frozen features, averaged across areas within each session. Allen~VC uses the MTSD encoder with refitted read-outs.
\textbf{c}, The encoder, initialized from NeuroPlato, and neuronal read-outs are jointly optimized. Scores are unnormalized correlations with trial-averaged responses. Sens22 behavioural inputs are fixed at training means during testing. With 100 training images, NeuroPlato and CORnet-S V1 score 8.0\% and 13.1\% on Sens22 ($P=1.5\times10^{-4}$).
\textbf{d,e}, Encoding in 10-ms bins (grey bars, stimulus duration) and $480\,\mu\mathrm{m}$ probe segments (bracket, visual cortex).
\textbf{f}, Scores by visual area (VISrl, rostrolateral, VISpm, posteromedial, VISam, anteromedial). In \textbf{b,f}, NeuroPlato outperforms OpenCLIP ViT-H (all $P<0.001$) and the strongest frozen features (AlexNet conv3 or CORnet-S V1, all $P\leq9.6\times10^{-6}$) across sessions. For VISp, VISl and VISal ($n=10$, 5 and 5 mice), comparisons of mouse-averaged MTSD scores give $P<0.001$, $0.012$ and $0.021$ versus OpenCLIP and $P=3.7\times10^{-4}$, $0.007$ and $0.09$ versus the strongest frozen features, respectively. Tests are two-sided paired $t$-tests with Holm correction for multiple comparisons.
Error bars and shading in \textbf{b--f} show the s.e.m. across sessions (142 MTSD recordings from 10 mice, 5 Sens22 and 32 Allen~VC sessions), with bootstrap standard errors in \textbf{e}.}
\label{fig:ed_mouse_enc}
\end{figure}

\begin{figure}[p]
\centering
\includegraphics[width=\linewidth]{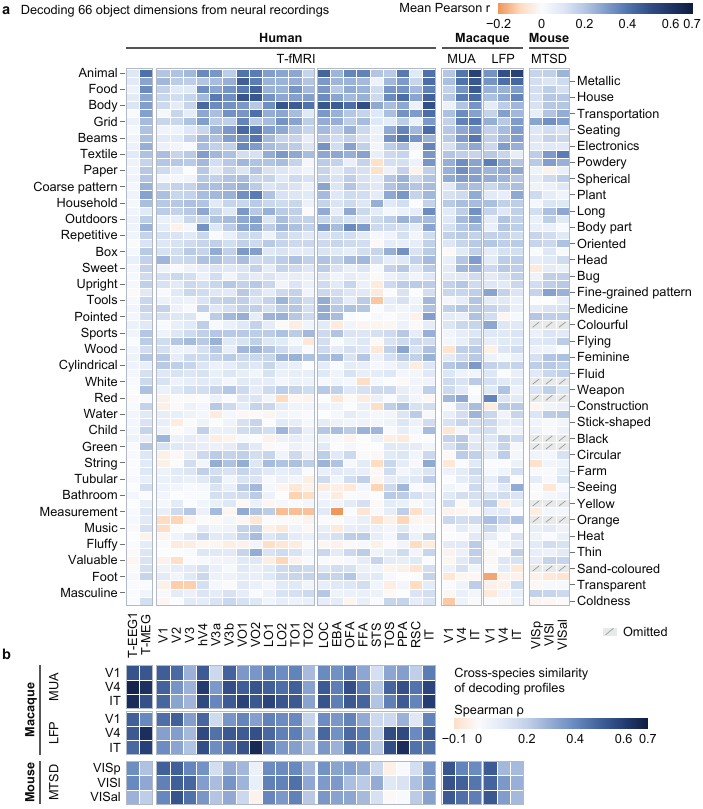}
\caption{\textbf{Object dimensions across species on 100 shared images.}
\textbf{a}, Decoders fitted on images of other concepts predict 66 object dimensions derived from human similarity judgements~\cite{hebart2023thingsdata}. Test images are matched by THINGS image ID. Pearson correlations across images are averaged across individuals ($n=40$ for T-EEG1, 4 for T-MEG, 3 for T-fMRI except 2 for STS, and 2 for TVSD). T-fMRI regions pool both hemispheres. MTSD scores average 50 draws of 150 units per mouse and area (split-half reliability $>0.1$, $n=7$, 4 and 4 mice for VISp, VISl and VISal). Hatching marks eight colour dimensions omitted for mice viewing greyscale images.
\textbf{b}, Spearman correlations between columns of \textbf{a} across the 58 non-colour dimensions. Mouse profiles correlate with those in human V1--V3 and macaque MUA ($\rho=0.40$--$0.54$, all $P\leq0.002$). VO, LO and TO, ventral, lateral and temporal occipital areas. STS, superior temporal sulcus. TOS, transverse occipital sulcus.}
\label{fig:s_dim}
\end{figure}

\begin{figure}[p]
\centering
\includegraphics[width=\linewidth]{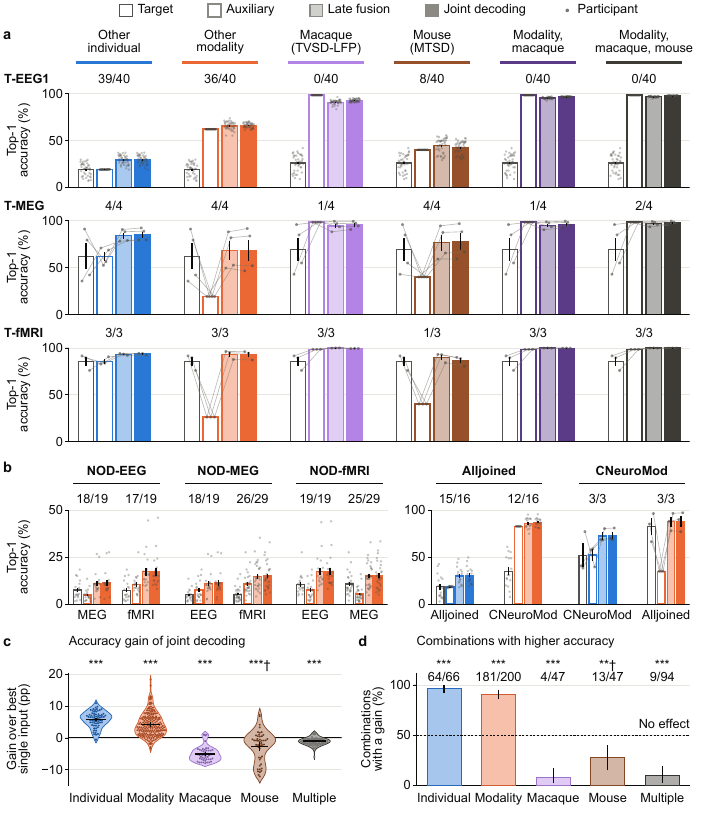}
\caption{\textbf{Visual decoding from multiple recordings at inference.}
\textbf{a,b}, Top-1 accuracy for the target recording (row names in \textbf{a}, bold headings in \textbf{b}), the auxiliary recordings and both, on the same test images. Accuracy is averaged over auxiliary individuals and two training seeds. Late fusion averages normalized embeddings. Joint decoding processes all inputs together. In \textbf{a}, the other modality is T-MEG for T-EEG1 and T-EEG1 for T-MEG and T-fMRI, with 200 candidates for EEG and MEG pairs and 100 otherwise. Candidates in \textbf{b} number 103--412 for NOD, 200 within Alljoined, 500 within CNeuroMod and 45 between them. Colours as in Fig.~\ref{fig:mechanism}g. Error bars show the s.e.m.\ across participants and lines connect scores from the same participant ($n\leq4$). Fractions indicate how many participants improve over the best single input. NOD recordings are paired within participants.
\textbf{c,d}, The 360 combinations in Fig.~\ref{fig:mechanism}g are supplemented by 94 combinations of three or four recordings (Multiple). Error bars show 95\% bootstrap confidence intervals across participants. Two-sided one-sample $t$-tests (\textbf{c}) and sign tests (\textbf{d}) use each participant's mean gain ($n=66$, 95, 47, 47 and 47 from left to right), with Holm correction across groups ($^{***}P<0.001$, $^{**}P<0.01$). For MTSD, adjusted $P=4.7\times10^{-4}$ and $0.003$, respectively. Pooling human targets and testing across ten mice gives $^{\dagger}P=0.30$ (two-sided one-sample $t$-test).}
\label{fig:s_xm_infer}
\end{figure}

\smallskip
{\fontsize{8.5}{10.6}\selectfont\noindent
\textbf{Implementation details.} \ref{sec:si_datasets}~Datasets, \ref{sec:si_prep}~Preprocessing, \ref{sec:si_splits}~Dataset splits, \ref{sec:si_model}~Model architecture, \ref{sec:si_training}~Training, \ref{sec:si_retrieval}~Retrieval, \ref{sec:si_baselines}~Comparison methods, \ref{sec:si_recon}~Reconstruction, \ref{sec:si_scaling}~Scaling analysis, \ref{sec:si_encoding}~Visual encoding, \ref{sec:si_conversion}~Neural signal conversion, \ref{sec:si_mouse_enc}~Encoding in mouse visual cortex, \ref{sec:si_mouse_dec}~Decoding from mouse recordings, \ref{sec:si_mech}~Mechanistic analyses, \ref{sec:si_stats}~Statistics, \ref{sec:si_images}~Images shown in the figures.\par\smallskip
\noindent
Supplementary Fig.~\ref{fig:s_tok}. Tokenization of seven neural recording types.\\
Supplementary Fig.~\ref{fig:ed3}. Scaling of visual retrieval with training data, duration and model size.\\
Supplementary Fig.~\ref{fig:s_scal_sizes}. Visual retrieval across model sizes and training compute budgets.\\
Supplementary Fig.~\ref{fig:ed_decoding}. Image retrieval and visual encoding in training and held-out individuals.\\
Supplementary Fig.~\ref{fig:s_recon_human}. Best, median and worst reconstructions from human EEG, MEG and fMRI.\\
Supplementary Fig.~\ref{fig:s_recon_scenes}. Best, median and worst reconstructions from fMRI of natural scenes and macaque recordings.\\
Supplementary Fig.~\ref{fig:s_flat_ev}. Explained variance across the cortex relative to the noise ceiling.\\
Supplementary Fig.~\ref{fig:s_conv}. Neural signal conversion across time and visual cortical areas.\\
Supplementary Fig.~\ref{fig:s_recon_mouse}. Best, median and worst reconstructions from mouse visual cortex.\\
Supplementary Fig.~\ref{fig:s_recon_mouse_wide}. Best, median and worst reconstructions of wide images and videos.\\
Supplementary Fig.~\ref{fig:ed_mouse_enc}. Encoding in mouse visual cortex.\\
Supplementary Fig.~\ref{fig:ed1}. Sensor and cortical attribution, receptive fields and object preferences across recordings.\\
Supplementary Fig.~\ref{fig:s_mech_stats}. Receptive fields, category selectivity and neural denoising.\\
Supplementary Fig.~\ref{fig:s_geometry}. Geometry of neural embeddings for movies and still images.\\
Supplementary Fig.~\ref{fig:s_geometry_levels}. Geometry of image discrimination in neural embeddings.\\
Supplementary Fig.~\ref{fig:s_dim}. Object dimensions across species on 100 shared images.\\
Supplementary Fig.~\ref{fig:s_dim_classes}. Colour, shape and object category in neural recordings.\\
Supplementary Fig.~\ref{fig:s_xm_infer}. Visual decoding from multiple recordings at inference.\par\smallskip
\noindent
Supplementary Table~\ref{tab:s_datasets}. Datasets used for joint pretraining and evaluation.\\
Supplementary Table~\ref{tab:s_baselines}. Training configurations for visual decoding baselines.\\
Supplementary Table~\ref{tab:s_ubm}. Universal Brain Model under two training protocols.\\
Supplementary Table~\ref{tab:s_retr}. Image retrieval across visual decoding methods.\\
Supplementary Table~\ref{tab:s_newind}. Image retrieval in training and held-out individuals.\\
Supplementary Table~\ref{tab:s_recon}. Image reconstruction from human, macaque and mouse recordings.\\
Supplementary Table~\ref{tab:s_enc_scores}. Visual encoding across image models and read-outs.\\
Supplementary Table~\ref{tab:s_enc_cond}. Visual encoding by training set size, pooling and adaptation.\\
Supplementary Table~\ref{tab:s_conv_all}. Neural signal conversion to held-out individuals with all training images.\\
Supplementary Table~\ref{tab:s_mouse_retr}. Image and video retrieval from mouse recordings.\\
Supplementary Table~\ref{tab:s_video}. Video reconstruction from mouse calcium imaging.\\
Supplementary Table~\ref{tab:s_mouse_enc}. Encoding in mouse visual areas across image and mouse models.\\
Supplementary Table~\ref{tab:s_joint}. Joint decoding of multiple recordings.\par}

\clearpage

\setcounter{equation}{0}
\renewcommand{\theequation}{S\arabic{equation}}
\renewcommand{\theHequation}{supp.\arabic{equation}}
\newcounter{sisection}
\renewcommand{\thesisection}{S\arabic{sisection}}
\newcommand{\sisection}[2]{\refstepcounter{sisection}\subsection*{\thesisection\hspace{0.6em}#1}\label{#2}}

\section*{Implementation details}

\sisection{Datasets}{sec:si_datasets}
The 16 datasets used for joint pretraining and evaluation span seven recording modalities in humans, macaques and mice (Fig.~\ref{fig:overview}a). Several share images from THINGS~\cite{hebart2019things}. Image counts refer to the original stimulus sets before exclusion of held-out concepts and validation images.

\textbf{Human EEG and MEG.}
In THINGS-EEG2~\cite{gifford2022eeg2}, 10 participants viewed 16,540 training images four times each and 200 test images 80 times each. Alljoined-1.6M~\cite{xu2025alljoined16m} used the same images with 20 participants. In THINGS-EEG1~\cite{grootswagers2022eeg1} and THINGS-MEG~\cite{hebart2023thingsdata}, participants viewed 22,248 images once and 200 test images 12 times each. THINGS-EEG1 used rapid serial visual presentation at 10~Hz. We include all four THINGS-MEG participants and the 46 THINGS-EEG1 participants with available preprocessed recordings (out of 50). In Active Visual Semantics (AVS)~\cite{sulewski2026avs}, five participants freely viewed scenes from the Natural Scenes Dataset (NSD)~\cite{allen2022nsd} for 4~s each. We pair each fixation-locked MEG epoch with the full scene.

\textbf{Human fMRI and multimodal recordings.}
In THINGS-fMRI~\cite{hebart2023thingsdata}, three participants viewed 8,640 images from 720 concepts once and 100 test images 12 times each. In CNeuroMod-THINGS~\cite{stlaurent2026cneuromod}, four participants viewed up to 4,320 distinct images three times each. NSD participants 1, 2, 5 and 7 contribute to joint pretraining and share 1,000 test images with three presentations each. Our LAION-fMRI subset~\cite{zerbe2026laionfmri} comprises five participants and 6,204 images per participant, including 881 test images presented 12 times each. Two test images have a cosine similarity of at least 0.99 to a training image in visual feature space. BOLD5000~\cite{chang2019bold5000} contributes four participants with 96--103 test images each. For the Caption Scene Dataset (CSD)~\cite{csd2026}, we use responses to COCO photographs from six of eight participants.
The Natural Object Dataset (NOD)~\cite{gong2023nod,zhang2025nod} provides responses to single presentations of ImageNet images, with EEG from 19 participants and MEG and fMRI from 30 participants each. Only 29 participants contribute fMRI to pretraining because the images shown to one participant lack precomputed features. The 19 participants with all three modalities contribute to single-trial conversion and to joint retrieval involving EEG. Of the 29 pairs used for joint MEG--fMRI retrieval, we match one by the images presented because the participant identifiers differ between modalities.

\textbf{Macaque and mouse recordings.}
The THINGS Ventral-stream Spiking Dataset (TVSD)~\cite{papale2025tvsd} provides MUA and LFP from the same electrodes in V1, V4 and inferior temporal cortex (IT) of two macaques (1,024 and 960 electrodes). Each animal viewed 22,248 images once and 100 test images 30 times each. We treat MUA and LFP as separate modalities. Across five mouse datasets, we analyse 173,365 units from 63 mice. Joint pretraining uses spiking activity from our Mouse THINGS Spiking Dataset (MTSD) and two-photon calcium responses in primary visual cortex (VISp) from Sensorium 2022 (Sens22, five mice)~\cite{willeke2022sensorium} and Du et al.\ (Du25, six mice)~\cite{du2025minimodel}. Two additional datasets support downstream analyses. Allen Visual Coding (Allen~VC)~\cite{siegle2021allen} provides Neuropixels recordings from 10,651 units across 32 sessions with 118 natural scenes. Sensorium 2023 (Sens23)~\cite{turishcheva2023sensorium} provides calcium responses to videos from 78,853 neurons in ten mice.

\textbf{MTSD acquisition.}
We adapted the TVSD paradigm for passive viewing in ten wild-type male C57BL/6J mice aged 10--12 weeks. We chronically implanted Neuropixels 1.0 probes using a design adapted from Bimbard et al.~\cite{bimbardAdaptableReusableLight2025}. Recordings targeted VISp and two higher visual areas, lateromedial (VISl) and anterolateral (VISal), in the left hemisphere. Each mouse completed eight sessions on separate days while awake and head-fixed, with free access to a running wheel. We sorted spikes separately for each probe and session using Kilosort~2. MTSD comprises 14,998 units across 142 recordings, each covering one area in one mouse on one day.
Each mouse viewed 22,348 greyscale THINGS images normalized for luminance and contrast. We divided 22,248 images (12 exemplars of each of 1,854 object categories) into eight subsets with disjoint categories. Each mouse viewed one subset per session, with eight presentations per image. The remaining 100 images were shared across sessions, with 10 or 20 presentations per image per session. Images appeared in random order for 100~ms each, separated by 200-ms grey intervals. The monitor subtended $130^\circ\times100^\circ$ in the right visual field at a viewing distance of approximately 12.5~cm. We applied cylindrical warping in Bonsai to compensate for the geometry of the flat display.

\sisection{Preprocessing}{sec:si_prep}
We estimate means, scales and whitening matrices from training recordings. For held-out individuals, we use their own unlabelled recordings. For AVS, NOD-EEG and NOD-MEG, whitening covariances are estimated from all unlabelled trials in each session, including test trials. AVS fixation rejection thresholds also use the full session. We select voxels and units on the basis of training responses. For receptive-field analyses, we additionally require a test correlation of $r>0.2$ for voxels and $r>0.3$ for electrodes and mouse units.

\textbf{EEG and MEG.}
We epoch THINGS-EEG2 at 250~Hz from $-0.2$ to 1.0~s relative to image onset, subtract the pre-stimulus baseline and retain the 0--1~s interval. For NeuroPlato, we whiten channels separately within each session using the covariance of unlabelled post-stimulus training samples. Retrieval baselines other than UBM with NeuralBench use the same epochs, trials, splits and session-wise whitening. We re-reference THINGS-EEG1 to the channel average and baseline-correct each trial. For Alljoined-1.6M, we use the released whitened epochs. For participant 8, whose released epochs are not whitened, we apply the authors' preprocessing code to the raw recordings. For THINGS-MEG, we retain the first second of the released epochs, filtered at 0.1--40~Hz and sampled at 200~Hz. For NeuroPlato alone, we scale each channel within each session and then apply Euclidean alignment by multiplying sensor responses by the inverse square root of the mean covariance over 2,000 unlabelled training trials per participant.
For NOD-EEG (250~Hz) and NOD-MEG (200~Hz), we retain 0--0.8~s after image onset. For AVS (200~Hz), we use the same interval after fixation onset. In all three cases, we subtract the mean response over the preceding 100~ms. For each whitened THINGS-EEG2 and NOD-EEG trial, we compute the temporal standard deviation of each channel and rescale the trial so that the median across channels equals $\sigma=0.7$. Before averaging repetitions, we transform each deviation $v$ from its channel's temporal mean to $6\sigma\tanh(v/(6\sigma))$. This transformation applies to training and test inputs and to measured THINGS-EEG2 responses in Fig.~\ref{fig:encoding}a,e. At the encoder input, we divide EEG trials by $\sigma$ and scale each MEG, MUA, LFP and fMRI trial to unit root mean square across sensors and time.

\textbf{fMRI.}
We use single-trial response estimates. For THINGS-fMRI, we combine the released visual-region annotations with 26 visual areas from the HCP-MMP1.0 parcellation~\cite{glasser2016multimodal}, retaining up to 18,155 voxels per participant. For NSD, all methods use the \textit{nsdgeneral} mask except in the encoding benchmark (Fig.~\ref{fig:encoding}b,d,e), which specifies a common voxel selection for all image models. For CNeuroMod-THINGS, we select up to 8,000 voxels by split-half reliability on training images ($r>0.05$) and retain those within the NSD visual streams. For LAION-fMRI, BOLD5000, CSD and NOD-fMRI, each eligible voxel or surface vertex must lie within 3~mm in MNI space of at least eight \textit{nsdgeneral} voxels pooled across the four NSD training participants. We retain up to 15,000 voxels per participant for LAION-fMRI and BOLD5000, ranking them by training split-half reliability and number of such neighbours, respectively.

\textbf{Macaque and mouse recordings.}
We retain all TVSD electrodes. We sample MUA at 1~kHz over 0--200~ms after image onset and subtract the mean of the preceding 100~ms per trial. We sample LFP at 500~Hz over 0--298~ms, low-pass filter at 150~Hz, remove sinusoidal components at 50, 100 and 150~Hz and correct for baseline. For joint pretraining on mouse electrophysiology, we count spikes per unit in 20 consecutive 10-ms bins after image onset and take the square root of each count. For calcium imaging, we average deconvolved responses over 50--550~ms in Sens22 and over two consecutive 30-Hz frames in Du25, starting 117, 133 or 150~ms after onset depending on the mouse. For both mouse modalities, we standardize responses per unit using training means and standard deviations, clip values to $[-8,8]$ and rescale each input to unit root mean square across units and time.

\sisection{Dataset splits}{sec:si_splits}
\textbf{Images and concepts.}
We retain each dataset's original test set where available. The THINGS-EEG2, THINGS-MEG and TVSD test sets cover 372 distinct THINGS concepts. We reserve 149 additional concepts for validation. We exclude images from both sets of concepts when training the neural and visual components of NeuroPlato. For datasets with THINGS annotations, we use the assigned concept directly. For BOLD5000, LAION-fMRI, CSD, Sens22 and Du25, a pretrained image--text classifier assigns probabilities over all 1,854 THINGS concepts. We exclude an image if a test or validation concept ranks first, or ranks second to fifth with probability at least 0.2. For NOD, we match ImageNet class names to THINGS concepts, assigning 103 classes to testing and 22 to validation. We exclude 257 additional classes whose names or parent categories overlap with held-out concepts. For NSD and AVS, we exclude test images by identity alone. Checkpoint selection uses validation recordings from training individuals only.

\textbf{Main training split.}
The main split comprises 146 training and 18 held-out individuals. For the main model and scaling experiments, we order participants by identifier and hold out the last six in THINGS-EEG1, the last four in Alljoined-1.6M and the last participant in each of CNeuroMod-THINGS, LAION-fMRI, BOLD5000, AVS and CSD. We also hold out one mouse each from MTSD, Sens22 and Du25. Four additional NSD participants (3, 4, 6 and 8) completed fewer sessions and are excluded from all joint pretraining runs. Of the 1,000 shared test images, participants 3 and 6 viewed 930 each and participants 4 and 8 viewed 907 each. We evaluate retrieval and response prediction in these four participants using two independently pretrained models without adaptation.

\textbf{Cross-validation across individuals.}
Within each dataset, we order individuals by identifier and divide them into five consecutive groups of approximately equal size. If there are fewer than five individuals, we assign one to each successive group and leave the remaining groups empty. Fold $k$ excludes group $k$ from every dataset simultaneously, keeping all modalities and recordings from each individual together. This excludes both MUA and LFP from each held-out macaque and all recordings from two MTSD mice per fold. Each individual in the cross-validation cohort is held out once, except for 11 NOD participants without EEG who remain in training throughout. We train one NeuroPlato model per fold and verify that no held-out individual contributed training data to that model. Baselines use the folds with held-out individuals in the relevant dataset (five for THINGS-EEG2, four each for THINGS-MEG and NSD, three for THINGS-fMRI and two for TVSD). For decoding in held-out humans and macaques, we derive sensor descriptors from unlabelled recordings in the training partition and keep the decoder fixed.

\sisection{Model architecture}{sec:si_model}

\textbf{Notation.}
A trial consists of a recording $\mathbf{X}\in\mathbb{R}^{C\times T}$, sensor descriptors $\mathbf{s}_1,\ldots,\mathbf{s}_C$ and a stimulus image $y$. The recording contains $T$ samples from each of $C$ sensors (electrodes, MEG sensors, voxels, sorted units or imaged neurons), with $T=1$ for fMRI and calcium responses to static images. For modality $m$, individual $i$ and data source $a$, the neural encoder and image encoder produce embeddings $\mathbf{z}=f_\theta(\mathbf{X},\mathbf{s}_{1:C},m,i)$ and $\mathbf{v}=g_\phi(y,a)$ in $\mathbb{R}^{D}$, where $D=1{,}024$. The indices $i$ and $a$ select an optional individual-specific fMRI projection and source-specific image pooling queries, respectively. The detokenizer predicts $\hat{\mathbf{X}}'=d_\psi(\mathbf{u},\mathbf{s}'_{1:C'},m',\eta)\in\mathbb{R}^{C'\times T'}$ for target sensors with descriptors $\mathbf{s}'_{1:C'}$ and modality $m'$. The input type $\eta$ indicates whether $\mathbf{u}$ comes from an image or a neural recording. We use $\mathbf{z}$ for visual decoding and the detokenizer for direct response prediction and signal conversion. The linear encoding benchmark uses features from the image projection head.

\textbf{Sensor embeddings.}
Each sensor has a 128-dimensional embedding shared by the tokenizer and detokenizer. For all modalities except fMRI, a common network computes $\mathbf{e}_c=E(\mathbf{s}_c)$ from sensor position, orientation, type and response statistics over 1,000 unlabelled trials from the individual's training partition. These statistics comprise the mean response in ten temporal patches, the overall response amplitude and each sensor's relative standard deviation. For EEG and MEG, we also regress sensor responses on 32 principal components of image features using training image--response pairs. We omit the resulting coefficients with probability 0.3 during training and always omit them for held-out individuals. For fMRI, a separate network $E_{\mathrm{vox}}$ uses voxel coordinates in MNI space, labels of visual streams and retinotopic areas, and correlations of each voxel's responses with the mean responses of 14 regions and 256 anatomical patches, estimated across unlabelled training trials.
For mouse spiking activity, position denotes probe depth standardized within each recording, and sensor type distinguishes VISp from higher visual areas. For calcium imaging, position includes the neuron's horizontal coordinates centred within the recording and its cortical depth. Both modalities include tuning fingerprints along 64 shared image feature directions. Estimating these fingerprints for a new mouse requires paired images and responses even when decoder weights remain fixed.

\textbf{Temporal tokenization.}
For EEG, MEG, MUA, LFP and spikes, we divide each sensor response into $P=10$ temporal patches, cropping or zero-padding as needed. Each patch contains $n_m$ samples (25, 20, 20, 15 and 2, respectively). For patch $p$ centred at $t_p$ seconds after stimulus onset, we embed $\mathbf{x}_{c,p}\in\mathbb{R}^{n_m}$ using a modality-specific projection $\mathbf{W}_m\in\mathbb{R}^{128\times n_m}$, a shared multilayer perceptron (MLP) and a latency embedding $\gamma_{\mathrm{patch}}(t_p)$. Omitting biases and dropout,
\begin{equation}
\mathbf{h}_{c,p}
=\mathrm{MLP}(\mathbf{W}_m\mathbf{x}_{c,p})+\gamma_{\mathrm{patch}}(t_p).
\end{equation}
At each patch, $K=64$ learned modality-specific queries $\mathbf{q}_k$ pool responses over the nonempty set $\mathcal{V}$ of unmasked sensors through multi-head cross-attention~\cite{vaswani2017attention}. Omitting head and modality indices,
\begin{equation}
\mathbf{o}_{k,p}
=\sum_{c\in\mathcal{V}}\alpha_{k,c}\,\mathbf{W}_{\mathrm{v}}\mathbf{h}_{c,p},
\qquad
\alpha_{k,c}
=\operatorname*{softmax}_{c\in\mathcal{V}}
\left(\frac{\mathbf{q}_k^\top\mathbf{k}_c}{\sqrt{d_{\mathrm{head}}}}\right).
\label{eq:sensatt}
\end{equation}
Here, $\mathbf{W}_{\mathrm{v}}$ is the value projection. Masked sensors receive zero weight. To form keys $\mathbf{k}_c$, we add a projection of each sensor's time-averaged patch embedding to $\mathbf{e}_c$, project the sum and standardize each coordinate across $\mathcal{V}$. The attention weights are thus shared across temporal patches. We concatenate the outputs of eight heads of width $d_{\mathrm{head}}=16$ and add the mean projected value across unmasked sensors at patch $p$, scaled by a learned gain for each token and channel. After output projection, layer normalization and projection to $d=384$, we add modality-specific token embeddings and latency embeddings to obtain $\mathbf{H}_0\in\mathbb{R}^{K\times P\times d}$.

\textbf{Spatial tokenization.}
For static images, calcium imaging and fMRI each yield one temporal patch ($P=1$). We use weighted sums within spatial patches for calcium imaging and local cross-attention for fMRI. For calcium imaging, a balanced $k$-d tree partitions neurons by horizontal position into $K=128$ patches. If cortical depths span at least $100\,\mu\mathrm{m}$, we first split the neurons into two depth ranges. Let $\Omega_k$ denote the unmasked neurons in patch $k$ and $N_k=\max\{1,|\Omega_k|\}$. We project each response $x_c$ with neuron-specific weights $\mathbf{w}_c$ and pool within the patch,
\begin{equation}
\mathbf{o}_{k}
=\frac{1}{\sqrt{N_k}}\sum_{c\in\Omega_k}x_c\,\mathbf{w}_c.
\label{eq:patchemb}
\end{equation}
The weights are $\mathbf{w}_c=F(\mathbf{e}_c,\mathbf{f}_c)+\boldsymbol{\delta}_c\in\mathbb{R}^{d}$, where $F$ is a modality-specific network and $\mathbf{f}_c$ contains the neuron's position within its patch and its depth. The neuron-specific vector $\boldsymbol{\delta}_c$ is learned for neurons seen during training and zero otherwise. After layer normalization, we add embeddings of patch position, extent, neuron count and depth (above or below $300\,\mu\mathrm{m}$), response latency and duration, and stimulus type (image or video). For static images, $\mathbf{H}_0$ contains 128 tokens.

For fMRI, we use $K=256$ cortical centres shared across datasets. Each voxel contributes to its eight nearest centres. Query $k$ therefore attends to the set $\mathcal{S}_k$ of unmasked voxels that have centre $k$ among their eight nearest. For normalization, $\Omega_k$ contains only unmasked voxels whose nearest centre is $k$, and $N_k=\max\{1,|\Omega_k|\}$. We express the offset from centre $\boldsymbol{\mu}_k$ to voxel position $\boldsymbol{\xi}_c$ as $\tilde{\boldsymbol{\xi}}_{k,c}=(\boldsymbol{\xi}_c-\boldsymbol{\mu}_k)/r_0$, where $r_0=8.4$~mm is the mean nearest-neighbour distance between centres. For each of four heads with query and key width $d_{\mathrm{head}}=32$, the attention weights are
\begin{equation}
\alpha_{k,c}
=\operatorname*{softmax}_{c\in\mathcal{S}_k}
\left(\frac{\mathbf{q}_k^\top\mathbf{k}_{k,c}}{\sqrt{d_{\mathrm{head}}}}
-\beta\,\lVert\tilde{\boldsymbol{\xi}}_{k,c}\rVert_2^2\right),
\label{eq:xattpatch}
\end{equation}
with zero weight outside $\mathcal{S}_k$. A two-layer MLP maps Fourier features of the centre coordinates to queries. Another maps $\mathbf{e}_c$ and Fourier features $\mathbf{f}_{k,c}$ of the offset to keys. Each head learns a distance penalty $\beta>0$ and uses a distinct subset of the output channels of the modality-specific network $F$. Omitting the head index, the output is
\begin{equation}
\mathbf{o}_{k}=\sqrt{N_k}\sum_{c\in\mathcal{S}_k}\alpha_{k,c}\,x_c\,\mathbf{w}_{k,c},
\qquad
\mathbf{w}_{k,c}=F(\mathbf{e}_c,\mathbf{f}_{k,c}).
\label{eq:xatttoken}
\end{equation}
Empty neighbourhoods yield zero output and are masked at read-out. We concatenate the head outputs, project from 128 to $d$ dimensions and add centre and modality embeddings to obtain $\mathbf{H}_0$ with 256 tokens. We initialize the final query layer to zero so that attention initially depends only on distance. For fixed descriptors and masks, attention weights are independent of the trial responses.
Restricting each sensor to its nearest centre and assigning uniform attention within each patch reduces Eq.~(\ref{eq:xatttoken}) to Eq.~(\ref{eq:patchemb}) for the same value weights.

\textbf{Multimodal transformer.}
The base transformer comprises $L=12$ blocks~\cite{vaswani2017attention}. Each block applies temporal self-attention across $P$ patches at each spatial position, followed by spatial self-attention across $K$ tokens at each temporal position. The model therefore stacks $2L$ attention and feed-forward layers, with attention over time for odd $l$ and over space for even $l$,
\begin{equation}
\begin{aligned}
\widetilde{\mathbf{H}}_l
&=\mathbf{H}_{l-1}+\mathrm{MSA}\bigl(\mathrm{LN}(\mathbf{H}_{l-1})\bigr),\\
\mathbf{H}_l
&=\widetilde{\mathbf{H}}_l+\mathrm{FFN}_{m}\bigl(\mathrm{LN}(\widetilde{\mathbf{H}}_l)\bigr),
\qquad l=1,\ldots,2L,
\end{aligned}
\label{eq:block}
\end{equation}
where MSA denotes eight-head self-attention and LN denotes layer normalization~\cite{ba2016layer}. All modalities share these attention and normalization parameters. Each modality has separate feed-forward networks (FFNs) with hidden width 1,536~\cite{bao2022vlmo}. Input projections or weight networks are modality-specific, as are the queries and attention projections used for pooling and read-out. EEG, MEG, MUA, LFP and spikes share the MLP following the input projection and the linear projection following pooling.

\textbf{Neural read-out and projection.}
For EEG, MEG, MUA, LFP and spikes, four learned queries attend to the $K$ tokens at each temporal patch $p$. Concatenating their outputs gives $\mathbf{r}_p\in\mathbb{R}^{4d}$. We set $M_p=1$ if any sample in patch $p$ is valid and $M_p=0$ otherwise. A projection head shared across modalities uses eight learned latency functions $\omega_j$ to aggregate patches,
\begin{equation}
\mathbf{z}=\mathbf{W}_z
\left[
\frac{1}{\sqrt{P}}\sum_{p=1}^{P}
M_p\,\omega_j(t_p)\,\mathrm{LN}(\mathbf{r}_p)
\right]_{j=1}^{8},
\label{eq:readout}
\end{equation}
where brackets denote concatenation over $j$, $\mathbf{W}_z$ is a linear projection to $\mathbb{R}^{D}$ and $P$ includes masked patches. The cross-modal attention layers and attention probe described in Supplementary Sec.~\ref{sec:si_mech} also process the transformer output of single recordings, and we add their output to $\mathbf{z}$.

For fMRI and calcium responses to static images, 40 learned queries attend to the spatial tokens. We concatenate their outputs in $G=10$ groups of four. For fMRI, Eq.~(\ref{eq:readout}) sums over groups $g$ with normalization $1/\sqrt{G}$ and learned coefficients $\omega^{\mathrm{fMRI}}_{g,j}$ in place of $M_p\omega_j(t_p)$. For training participants outside THINGS-fMRI, an individual-specific linear map projects voxel responses to 1,024 dimensions. A shared linear projection then maps them to $40d$ dimensions for addition to the query outputs before aggregation. We omit this pathway with probability 0.3 during training and always omit it for held-out participants.

For calcium imaging, we treat the ten groups as ten 100-ms patches with $M_p=1$ in Eq.~(\ref{eq:readout}). A direct linear read-in assigns the measured response to each bin whose centre falls within the response window (five bins for Sens22 and one for Du25). Within each such bin, we sum neuronal responses with signed 512-dimensional weights, divide by the square root of the neuron count and project to $4d$ dimensions before adding the result to the corresponding query group. For each neuron seen during training, the weight vector combines a prediction from $\mathbf{e}_c$ with a learned neuron-specific vector. Unseen neurons have zero read-in weights. We omit this pathway with probability 0.25 during training.

\textbf{Image encoder.}
The image encoder $g_\phi(y,a)=h_\phi(\mathrm{ViT}(y),a)$ comprises a frozen OpenCLIP ViT-H vision transformer~\cite{cherti2023openclip} and a trainable projection head $h_\phi$. For each of layers 8, 11, 16 and 24, the head applies a linear projection, a residual block and attention pooling to the patch tokens. Source-specific pooling queries initially assign uniform weights. We concatenate the four pooled vectors and project them linearly to $\mathbb{R}^D$.

\textbf{Detokenizer.}
For each target patch $p=1,\ldots,P'$, the detokenizer generates $J=128$ latent sources $\mathbf{b}_{p,j}\in\mathbb{R}^{n_{m'}}$. Sensor-specific weights mix these sources to predict the response at each target site,
\begin{equation}
\begin{aligned}
\left[\mathbf{b}_{p,1},\ldots,\mathbf{b}_{p,J}\right]
&=\mathrm{Linear}_{m'}\bigl(\mathrm{MLP}(\mathbf{u},t'_p,\Delta'_p,m',\eta)\bigr),\\
\hat{\mathbf{x}}'_{c,p}
&=\frac{1}{\sqrt{J}}\sum_{j=1}^{J}
w'_{c,j}\,\mathbf{b}_{p,j}.
\end{aligned}
\label{eq:detok}
\end{equation}
The shared MLP comprises three residual blocks of width 512, modulated by embeddings of patch centre $t'_p$, duration $\Delta'_p$, target modality $m'$ and input type $\eta$. A modality-specific linear layer then produces all $J$ sources. A second shared MLP predicts the sensor weights $w'_{c,1},\ldots,w'_{c,J}$ from $\mathbf{e}'_c$. We concatenate patches in temporal order and truncate or zero-pad to $T'$ samples. We use $P'=10$ for EEG, MEG, MUA, LFP and spikes, with the same patch lengths as in the tokenizer. For fMRI, $P'=n_{m'}=1$. For calcium imaging, $P'=10$ and $n_{m'}=1$, with one sample per 100-ms bin. Only bins within the response window contribute to the loss.

The detokenizer predicts responses in six modalities during joint pretraining. For mouse spikes, we then initialize the output layer and modality embedding from their MUA counterparts, averaging output weights over the ten MUA samples per 10-ms bin. We update only these 131,840 parameters using the same MTSD mice and images as in joint pretraining. Over 4,000 steps with batches of 128 images, we minimize the Huber loss ($\delta=2$) over valid response samples. After 400 steps, we replace the image embedding with the mean neural embedding from other MTSD recordings of that image with probability 0.5 whenever available. We use AdamW with a peak learning rate of $10^{-3}$, 200 steps of linear warm-up and cosine decay. Every 500 steps, we predict responses to validation images from their visual embeddings. We select the checkpoint with the highest mean Pearson correlation across the 126 training recordings (0.045 for each of two seeds).

\sisection{Training}{sec:si_training}
\textbf{Training objectives.}
For a batch of $B$ image--response pairs from individual $i$ in source $a$, we compute the cosine similarity $S_{bb'}=\cos(\mathbf{z}_b,\mathbf{v}_{b'})$ between the neural embedding of trial $b$ and the visual embedding of image $b'$. The bidirectional contrastive loss~\cite{radford2021clip} is
\begin{equation}
\mathcal{L}_{\mathrm{con}}
=-\frac{1}{2B}\sum_{b=1}^{B}
\left[
\log\frac{\exp(S_{bb}/\tau)}{\sum_{b'\in\mathcal{N}_b}\exp(S_{bb'}/\tau)}
+\log\frac{\exp(S_{bb}/\tau)}{\sum_{b'\in\mathcal{N}_b}\exp(S_{b'b}/\tau)}
\right],
\label{eq:con}
\end{equation}
where $\mathcal{N}_b=\{b\}\cup\{b'\mid y_{b'}\neq y_b\}$ excludes other presentations of the same image. We initialize the temperature $\tau$ to 0.07 and learn it separately for each modality. For $\mathcal{L}_{\mathrm{aug}}$, we apply the same loss to augmented recordings paired with the original images. For all modalities except fMRI, we randomly subsample sensors with probability 0.5. For EEG, MEG, MUA, LFP and spikes, we also truncate recordings with probability 0.5, retaining the first 30--100\% of temporal patches. For fMRI, $\mathcal{L}_{\mathrm{aug}}=0$.

For each source--individual pair $(a,i)$, we fix $\sigma_{a,i}$ at the root mean square of valid target samples in that pair's first generation batch, with a lower bound of $10^{-6}$. We scale and clip each target as $\tilde{x}_{b,c,t}=\operatorname{clip}(x_{b,c,t}/\sigma_{a,i},-6,6)$. For predictions $\hat{\mathbf{X}}_b=d_\psi(\mathbf{u}_b,\mathbf{s}_{1:C},m,\eta_b)$, the generation loss averages the Huber loss $\ell_\delta$ ($\delta=2$) over all valid combinations $(b,c,t)\in\mathcal{I}$ of trials, sensors and time samples,
\begin{equation}
\mathcal{L}_{\mathrm{gen}}
=\frac{1}{\max\{1,|\mathcal{I}|\}}
\sum_{(b,c,t)\in\mathcal{I}}
\ell_\delta\bigl(\hat{x}_{b,c,t}-\tilde{x}_{b,c,t}\bigr).
\label{eq:gen}
\end{equation}
Initially, $\mathbf{u}_b=\operatorname{sg}(\mathbf{v}_b)$, where $\operatorname{sg}$ stops gradient propagation. We store up to three detached neural embeddings per image. From step 1,000 of the main run, we retrieve stored embeddings of the same image from source--individual pairs other than $(a,i)$. When available, we normalize each to unit length and substitute their mean for $\mathbf{u}_b$ with probability 0.5.

An anchor loss aligns a learned linear projection $\mathbf{A}\mathbf{v}$ with the global image embedding $\mathbf{v}_{\mathrm{diff}}$ used to condition the diffusion model,
\begin{equation}
\mathcal{L}_{\mathrm{anc}}
=\frac{1}{B}\sum_{b=1}^{B}
\left[1-\cos(\mathbf{A}\mathbf{v}_b,\mathbf{v}_{\mathrm{diff},b})\right]
+\frac{\sum_{b=1}^{B}\lVert\mathbf{A}\mathbf{v}_b-\mathbf{v}_{\mathrm{diff},b}\rVert_2^2}
{\sum_{b=1}^{B}\lVert\mathbf{v}_{\mathrm{diff},b}\rVert_2^2}.
\label{eq:anc}
\end{equation}
Two paired batches per step each combine up to four recordings of every image. In each paired batch, we apply $\mathcal{L}_{\mathrm{con}}$ to the joint and visual embeddings, with the geometric mean of the paired modalities' temperatures and the image pooling queries of one paired source. We also mask all tokens of one randomly chosen recording per image and predict them from the tokens of the other recordings. Let $\mathcal{M}$ index the masked tokens $(b,n)$ that contain data, $\mathbf{g}_{b,n}\in\mathbb{R}^{d}$ the corresponding transformer outputs and $\hat{\mathbf{g}}_{b,n}$ their predictions. The latent prediction loss is
\begin{equation}
\mathcal{L}_{\mathrm{lat}}
=\frac{1}{d\,\max\{1,|\mathcal{M}|\}}\sum_{(b,n)\in\mathcal{M}}
\bigl\lVert\hat{\mathbf{g}}_{b,n}-\operatorname{sg}\bigl(\mathrm{LN}(\mathbf{g}_{b,n})\bigr)\bigr\rVert_2^2.
\label{eq:lat}
\end{equation}
To obtain $\hat{\mathbf{g}}_{b,n}$, we replace each masked token with a learned mask token plus an embedding of its modality and position. The two cross-modal attention layers (Supplementary Sec.~\ref{sec:si_mech}) process these tokens together with those of the other recordings, and a linear layer maps the outputs to $\hat{\mathbf{g}}_{b,n}$.

At each training step, the total loss over the set $\mathcal{A}$ of active sources and the set $\mathcal{P}$ of paired batches is
\begin{equation}
\mathcal{L}
=\sum_{a\in\mathcal{A}}\lambda_a
\left(
\mathcal{L}_{\mathrm{con}}^{(a)}
+\mathcal{L}_{\mathrm{aug}}^{(a)}
+0.5\,\mathcal{L}_{\mathrm{anc}}^{(a)}
+\mathcal{L}_{\mathrm{gen}}^{(a)}
\right)
+\sum_{q\in\mathcal{P}}
\left(
\mathcal{L}_{\mathrm{con}}^{(q)}
+0.5\,\mathcal{L}_{\mathrm{lat}}^{(q)}
\right).
\label{eq:total}
\end{equation}
The source weight $\lambda_a$ is 0.25 for BOLD5000, NOD-EEG, NOD-MEG and the three mouse datasets, 0.5 for NOD-fMRI and 1 otherwise. We omit $\mathcal{L}_{\mathrm{gen}}$ for MTSD during joint pretraining.

\textbf{Joint multimodal pretraining.}
We jointly pretrain the neural encoder $f_\theta$, image projection head $h_\phi$ and detokenizer $d_\psi$ from scratch, keeping the OpenCLIP backbone frozen. All seven modalities contribute at each of the 10,000 training steps. We draw one batch per source per step, except for THINGS-fMRI, CNeuroMod-THINGS, LAION-fMRI, BOLD5000, CSD and NOD-fMRI, which contribute every fifth step. We treat THINGS-EEG2 as two sources, drawing two batches per step from the same epochs. Each source batch pairs 128 images (256 for NSD) with one response per image from a randomly selected training individual. Two additional batches per step pair recordings across sources by stimulus image. The sensor dropout probability is 0.1. For fMRI, we use voxel dropout with probability 0.5 and add noise with standard deviation 0.5. NSD uses voxel dropout with probability 0.2 and no added noise.

Muon~\cite{jordan2024muon} updates the tokenizer and transformer weight matrices at a learning rate of $10^{-3}$. AdamW~\cite{loshchilov2019adamw} updates the remaining tokenizer parameters at $3\times10^{-4}$ and all other trainable parameters at $10^{-3}$. We scale these rates by the product of a cosine decay factor, which decreases from 1 to 0.05 over training, and a linear warm-up factor over the first 500 steps. We set weight decay to 0.05 and clip the gradient norm at 1. Every 1,000 steps, we evaluate top-1 retrieval accuracy on validation images from training individuals and retain the best checkpoint. The main run and, where reported, the second run use different random seeds. We train one model per cross-validation fold.

\textbf{Downstream fitting and adaptation.}
For human and macaque tasks, we freeze the pretrained parameters $(\theta^*,\phi^*,\psi^*)$ and use neural embeddings directly for retrieval. We train reconstruction heads and MLP conditioners by gradient descent and fit task-specific linear read-outs in closed form. In mice, the jointly pretrained decoder supports retrieval in MTSD, Sens22 and Du25 and provides the starting weights for adaptation to new mice and frame identification in Natural Movie~1. For Allen~VC natural scenes and Sens23 video segments, we fine-tune the entire pretrained encoder.

\sisection{Retrieval}{sec:si_retrieval}
We rank candidate images by the cosine similarity between their visual embeddings and the neural embedding. For repetition-averaged retrieval, we encode trials separately and average their embeddings across presentations of the same image before ranking. For single-trial retrieval, we rank candidates for each trial and average top-1 accuracy across trials. Chance accuracy is $1/N$ for $N$ candidates. The full candidate set comprises 200 images for THINGS-EEG2 and THINGS-MEG, 100 for TVSD and THINGS-fMRI, 881 for LAION-fMRI and 1,000 for the main NSD cohort. We evaluate NSD retrieval both among 300 candidates and over each participant's full test set. In the main cohort, we evaluate both neural-to-image and image-to-neural retrieval~\cite{scotti2023mindeye}, averaging accuracy in each direction over 30 random draws of 300 candidates from the 1,000 test pairs. Each draw includes the matching target.

\sisection{Comparison methods}{sec:si_baselines}
\textbf{Decoding baselines.}
We train or fine-tune each baseline separately by dataset using NeuroPlato's image splits and concept exclusions. For THINGS-EEG2, THINGS-MEG, TVSD-MUA and TVSD-LFP, we evaluate NICE~\cite{song2024nice}, ATM~\cite{li2024atm}, the UBP projector~\cite{wu2025ubp}, EEGNet~\cite{lawhern2018eegnet}, CBraMod~\cite{wang2025cbramod}, LaBraM~\cite{jiang2024labram} and UBM~\cite{banville2026universal}. For THINGS-EEG1 and Alljoined-1.6M, we use NICE and the UBP projector. For AVS, we use NICE, ATM and the UBP projector. For THINGS-fMRI, NSD-fMRI, LAION-fMRI, CSD, CNeuroMod and BOLD5000, we use the UBP projector and the residual MLP of the MindEye2 brain module~\cite{scotti2024mindeye2}. The UBP projector uses the projection encoder without the blur prior, with projection dropout of 0.7. THINGS-fMRI baselines use the same voxels as NeuroPlato. On LAION-fMRI, we train both baselines on all five participants and compare methods on the four included in NeuroPlato pretraining. To test the fifth, we retrain them on these four. For held-out fMRI participants, the UBP projector applies its shared projection and MindEye2 averages the input layers of the training participants.

The shared baseline protocol uses 4,000 steps, batches of 512, a learning rate of $3\times10^{-4}$ and contrastive targets from layer 11 of the image encoder. NeuroPlato uses four layers and 10,000 steps of joint pretraining. Validation retrieval accuracy determines the MindEye2 learning rate on THINGS-fMRI, NSD-fMRI and LAION-fMRI and the initialization of CBraMod and LaBraM. On THINGS-EEG2, we compare 4,000 and 12,000 steps for ATM and pretrained CBraMod, selecting 12,000 for both. For held-out THINGS-EEG2 participants, validation favours published weights for CBraMod and LaBraM and 4,000 steps for CBraMod.

\textbf{Adaptation across modalities.}
On THINGS-EEG2, all retrieval baselines except UBM with NeuralBench use the same epochs, trials and session-wise whitening as NeuroPlato. We train the Braindecode~\cite{schirrmeister2017deep} implementations of CBraMod and LaBraM from scratch and from published weights. For MEG, MUA and LFP, a jointly trained $1\times1$ convolution maps inputs to the 63-channel THINGS-EEG2 montage. We resample epochs to 200 samples and use one patch per channel. Pretrained variants retain all released weights and initialize the channel projections and output layers anew.

\textbf{Universal Brain Model.}
We compare two training protocols for UBM Base in individuals included in training. We use the shared protocol for Fig.~\ref{fig:decoding}b and for held-out THINGS-EEG2 participants. The native NeuralBench protocol~\cite{banville2026neuralbench} uses image targets obtained by averaging DINOv2-large hidden state 16 across tokens and standardizing each feature. We train an attentive probe with the encoder frozen throughout or unfrozen after three epochs. Both variants use contrastive loss, batches of 64 and up to 40 epochs with early stopping. Validation favours fine-tuning on all four benchmarks. Under the shared protocol, we fine-tune the same checkpoint for 4,000 steps with attention pooling over output tokens.

We adapt NeuralBench preprocessing to individual epochs, starting from baseline-corrected epochs extracted from raw THINGS-EEG2 recordings. We apply band-pass and notch filtering and resample in the frequency domain. The passband and sampling rate are 0.1--75~Hz and 200~Hz for EEG and MEG, and 0.1--200~Hz and 500~Hz for MUA and LFP. We estimate robust scaling parameters from training epochs per individual and channel. EEG and MEG use their respective tokenizers. MUA and LFP use the intracranial EEG tokenizer without electrode coordinates. For the macaque with 960 channels, we zero-pad to 1,024 and mask the 64 added channels. Under the shared protocol, we project MUA and LFP to 63 channels and use the EEG tokenizer. The UBM authors report pretraining on THINGS-EEG2 and THINGS-MEG with NeuralBench test data held out. The release documentation does not specify whether these exclusions cover all THINGS test trials used here.

\textbf{Evaluation.}
All retrained methods use the same candidate sets, cosine-similarity ranking and eight reconstruction metrics as NeuroPlato. The cross-validation cohorts comprise 10 THINGS-EEG2, 4 THINGS-MEG, 3 THINGS-fMRI and 4 NSD participants and 2 TVSD macaques. Baselines use NeuroPlato's folds. For reconstruction, we use the runs selected by validation retrieval accuracy and the same diffusion model as NeuroPlato. On NSD-fMRI, we train reconstruction heads of the same architecture for each frozen encoder. Fig.~\ref{fig:decoding}c also shows the published scores for refined MindEye2 reconstructions~\cite{scotti2024mindeye2} on the same four participants and 1,000 test images.

\sisection{Reconstruction}{sec:si_recon}
\textbf{Image generation and evaluation.}
We use a frozen Stable Diffusion XL (SDXL) base 1.0 model~\cite{podell2024sdxl} with IP-Adapter~\cite{ye2023ipadapter}. We generate one $768\times768$ reconstruction per image using 30 Euler steps, a guidance scale of 5 and an empty text prompt. We evaluate reconstructions using eight metrics~\cite{ozcelik2023braindiffuser,scotti2023mindeye,scotti2024mindeye2}. Higher scores indicate better reconstruction for pixel correlation, structural similarity (SSIM) and two-way identification using features from AlexNet's second and fifth convolutional layers, Inception-v3 and CLIP ViT-L/14 (chance, 50\%). Lower scores indicate better reconstruction for correlation distances in EfficientNet-B1 and SwAV ResNet-50 feature spaces.

\textbf{Human and macaque recordings.}
A neural conditioner predicts a global image embedding for IP-Adapter and a variational autoencoder (VAE) latent corresponding to a $256\times256$ image for image-to-image initialization. For each target, we compare individual-specific ridge regression, an MLP with two hidden layers of 2,048 units and the average of their standardized predictions. We train MLPs per individual or dataset and, for NeuroPlato, also across datasets. On THINGS-EEG2, THINGS-MEG, THINGS-fMRI, TVSD-MUA and TVSD-LFP, NeuroPlato averages standardized predictions from individual-specific kernel ridge regression and a cross-dataset MLP. Kernel ridge regression uses the neural read-out vector for both targets. The MLP predicts the image embedding from $\mathbf{z}$ and the latent from $\mathbf{z}$ concatenated with the read-out vector. During development, this combination gave the best validation score on five of six datasets for the embedding and the best mean score for the latent. On LAION-fMRI, all methods use individual-specific kernel ridge regression alone, with penalties selected on validation images.

\textbf{Shared reconstruction heads.}
For NSD-fMRI, NeuroPlato uses reconstruction heads shared across individuals and datasets. A two-layer MLP predicts the global image embedding from $\mathbf{z}$ using cosine and normalized squared-error losses. Two query decoders, each with two transformer decoder layers of width 768, attend to the neural transformer's output tokens and read-out vector. The first predicts 257 IP-Adapter-Plus tokens of dimension 1,280, one per query, combining squared-error and cosine losses with a batchwise contrastive loss weighted by 0.25. The second uses 64 queries to predict the $4\times32\times32$ SDXL VAE latent by minimizing squared error. We standardize targets using training-image statistics and compute token and latent losses on 128 examples per source batch. We freeze NeuroPlato and train the heads (43.9 million parameters) for 5,000 steps, weighting the NSD loss by 4.

We select the architecture of the shared heads from 13 candidates on validation data, first by the lowest sum of ranks across the eight metrics (five candidates) and then sequentially by improvement on at least five metrics on 64 NSD validation images (eight candidates). On NSD-fMRI, TVSD-MUA, THINGS-MEG and THINGS-fMRI, we apply the same five-metric criterion to compare the selected heads with the ridge, MLP or averaged conditioner chosen for each dataset, using the same validation images for both methods. NSD-fMRI and TVSD-MUA meet this criterion. We use the shared heads for NSD-fMRI, where every baseline has heads of the same architecture, and the averaged conditioner for all THINGS and TVSD recordings. Five of the 64 NSD validation images also appeared in the AVS, CSD or BOLD5000 training data. No NSD test image appeared in these training sets.

\textbf{Generation settings.}
For THINGS-EEG2, THINGS-MEG, THINGS-fMRI, TVSD-MUA and TVSD-LFP, NeuroPlato uses an image-to-image strength of 0.8, an image-conditioning weight of 1.0 and no VAE decode--encode cycles. With the shared heads, the global embedding and patch tokens condition the same denoising pass at strength 0.8 with weights of 1.0 each, fixed during model development. For LAION-fMRI, we tune strength and conditioning weight for all methods on 64 validation images from one participant, selecting 0.9 and 1.0 for NeuroPlato. Except on LAION-fMRI, we select each baseline's conditioner for each dataset and target on validation images. On NSD-fMRI, we freeze each baseline encoder and train reconstruction heads of the same architecture as NeuroPlato's. We tune baseline image-to-image strength (0.6--1.0), conditioning weight (0.7 or 1.0) and the number of VAE decode--encode cycles applied to the predicted latent (zero or three) on 64 validation images from one individual per dataset. We fix all settings before testing.

\textbf{Mouse image reconstruction.}
For each training, validation and test image in MTSD, Allen~VC, Sens22 and Du25, we pass repetition-averaged responses through the final retrieval decoder and extract the normalized embedding and read-out vector. For Allen~VC, six folds partition the 118 natural scenes into four test sets of 20 images and two of 19. Each fold reserves nine validation images, leaving 89 or 90 for training. We use the decoder fitted for that fold with 24 training and eight held-out sessions, without retraining it for reconstruction.
We fit ridge regressions to predict the CLIP ViT-H/14 image embedding, the native-resolution greyscale image and the leading principal components of the IP-Adapter-Plus patch tokens (257 vectors of dimension 1,280 from the penultimate ViT-H/14 layer). We fit principal components on training images from the training mice and retain 1,024 for Sens22, Du25 and MTSD and 64 for Allen~VC. For each training mouse, validation images determine the penalty (15 logarithmically spaced values), the inputs (embedding, read-out vector or both) and whether to fit the regression separately or pool training mice. We match the moments of validation predictions to those of the training targets. For held-out mice, we use the pooled regression and estimate feature statistics from each mouse's own unlabelled training trials.

\textbf{Mouse image generation.}
We place greyscale stimuli in a $256\times256$ square with mid-grey padding. Sens22, Du25, MTSD and Allen~VC images occupy $144\times256$, $64\times256$, $256\times256$ and $200\times256$ pixels, respectively. We generate images with SDXL using a fixed random seed and crop them to the stimulus aspect ratio. IP-Adapter and IP-Adapter-Plus condition a single denoising pass on the predicted global embedding and patch tokens at scales $w_{\mathrm{g}}$ and $w_{\mathrm{p}}$, respectively. We combine three initializations (noise or the predicted pixel image at strength $s=0.7$ or $0.5$) with three scale pairs $(w_{\mathrm{g}},w_{\mathrm{p}})=(0,1)$, $(1,0.5)$ and $(1,1)$.

We select one setting per dataset by averaging validation $z$-scores for the eight reconstruction metrics and two additional measures, pixel correlation and SSIM at native resolution. We standardize each metric across settings and reverse the signs of the two distances. For Sens22, Du25 and MTSD, we use the first 64 validation images of the first training mouse. We compare these nine settings with 26 additional settings that use only the global embedding at different strengths and scales. For Sens22 and Du25, we also evaluate nine settings using tokens predicted directly by a fine-tuned decoder, giving 44 candidates for each dataset and 35 for MTSD. For Allen~VC, we compare only the nine initial settings, averaging scores over nine validation images from the first training mouse in each fold. These 54 observations cover 41 distinct images. Because the test folds partition all 118 images, validation images used for this shared selection also occur in other folds' test sets. We fixed all settings during model development. All selected settings start from the predicted pixel image. We use $(s,w_{\mathrm{g}},w_{\mathrm{p}})=(0.5,1,1)$ for Sens22 and Allen~VC, $(0.7,0,1)$ for Du25 and $(0.7,1,1)$ for MTSD, unchanged across mice and test images.

\textbf{Pixel ridge.}
We predict greyscale images from square-root-transformed responses standardized using training statistics. We fit one ridge regression per mouse for Sens22 ($36\times64$ pixels) and Du25 ($16\times64$), per recording for MTSD ($64\times64$) and per session for Allen~VC ($50\times64$). We select the penalty maximizing validation pixel correlation among 15 logarithmically spaced values from $10^{-3}$ to $10^4$. We evaluate repetition-averaged test responses from mice included in training.

\textbf{Published mouse decoders.}
For each Sens22 mouse, we run the five decoders released with MEIcoder~\cite{sobotka2025meicoder} using a fixed random seed, NeuroPlato's image splits and repetition-averaged test responses. We evaluate the full $36\times64$ frame on the official test set, extending the original $22\times36$ central crop. MEIcoder, encoder inversion and energy-guided diffusion (EGG) use the Sensorium baseline encoder, a four-layer convolutional core with 64 channels and a Gaussian read-out. We train one encoder per mouse with Poisson loss for up to 100 epochs, stopping early based on validation responses. Two-way identification on validation images using AlexNet layer 5 features guides MEIcoder checkpoint selection, encoder inversion hyperparameter selection and early stopping for MonkeySee.

MEIcoder constructs the read-in layer of a generative adversarial network from each neuron's most exciting input, optimized for 1,000 steps. We weight log-SSIM and adversarial losses by 0.9 and 0.1 and train for 300 epochs with AdamW (learning rate $3\times10^{-5}$, weight decay 0.3). Encoder inversion~\cite{cobos2022metamers} matches predicted and measured responses by gradient descent with Gaussian smoothing of the image gradient. We evaluate the default configuration and all 64 combinations of step count (100, 200, 500 or 1,000), learning rate (5, 10, 20 or 50) and smoothing width ($\sigma=1$, 1.5, 2 or 2.5). EGG~\cite{pierzchlewicz2023egg} uses the encoder's response energy to guide sampling from an unconditional $256\times256$ diffusion model (750 steps, energy scale 1, norm constraint 60).

We train the convolutional autoencoder (CAE)~\cite{chen2024cae} end to end for 500 epochs with Adam (learning rate $10^{-3}$), minimizing pixel mean squared error and retaining the checkpoint with the lowest validation error. MonkeySee~\cite{le2024monkeysee} learns neuron-specific receptive-field maps from $z$-scored responses over 500 epochs. The response-weighted maps feed a generator trained for up to 300 epochs at a learning rate of $5\times10^{-5}$, with weights of 0.01, 0.9 and 0.09 for adversarial, VGG perceptual and pixel losses, respectively.

For Du25, we run MEIcoder and encoder inversion on all six sessions and average scores over the five training mice. We use $32\times128$ images for encoder training, most exciting inputs and inversion, and $16\times64$ images for the MEIcoder generator. For MTSD, we compare MEIcoder, CAE and encoder inversion with NeuroPlato and pixel ridge on nine prespecified recordings, one from the earliest VISp session of each training mouse (MTSD (VISp) in Supplementary Table~\ref{tab:s_recon}). For these published decoders, we exclude held-out THINGS concepts from training and count spikes over 0--250~ms after image onset. We use $128\times128$ images for the encoder and $64\times64$ images for the MEIcoder generator. In the absence of cortical coordinates, the encoder learns each neuron's receptive-field position. Using the same 0--250~ms window, we also train a separate CAE for each of the 126 MTSD recordings and each of the 24 training sessions per Allen~VC fold. We resize baseline reconstructions by bicubic interpolation and use the same reference images and evaluation procedure as for NeuroPlato.

\textbf{Evaluation of mouse reconstructions.}
We compute scores on the test images and average over four Sens22 mice, five Du25 mice, 126 MTSD recordings or 24 Allen~VC sessions per fold. For Allen~VC, we then average across the six folds. We report the eight reconstruction metrics and additionally compute pixel correlation and SSIM at native resolution. Fig.~\ref{fig:mouse}d averages eight metrics for images or 13 for videos. For each dataset, we divide each score by the highest score across methods or, for distances, divide the lowest distance by each method's distance. For the bars beneath the Du25 examples in Fig.~\ref{fig:mouse}b, we smooth stimuli and reconstructions with a Gaussian kernel ($\sigma=3$ pixels), compute pixelwise correlations across 500 test images and average over rows. Bars span columns where this mean exceeds half its maximum.

\sisection{Scaling analysis}{sec:si_scaling}
\textbf{Training data, duration and model size.}
We vary one factor at a time during joint training across all seven modalities. We use the base model (220.1 million parameters) when varying training set size or duration. Nested subsets contain the same fraction of training images from each source ($1/64$ to $1/2$). We count distinct image--individual pairs overall or within each modality. We use two seeds for the full corpus and one for each smaller fraction. For shorter runs (625, 1,250, 2,500 and 5,000 steps), we adjust the learning-rate schedule to the training duration. Widths of 128, 256, 384 and 512 with 6, 8, 12 and 16 blocks yield 14.5, 67.7, 220.1 and 515.0 million parameters, respectively, in the neural tokenizers and transformer. These counts exclude individual-specific fMRI linear maps and per-neuron calcium embeddings.

Using repetition-averaged embeddings, we compute top-1 test error on THINGS-EEG2, THINGS-MEG, TVSD-MUA, TVSD-LFP and THINGS-fMRI and take the unweighted mean across benchmarks. For each benchmark and the mean, we fit $e(X)\propto X^{-\alpha}$ by least squares in log--log space, where $X$ denotes data size or training steps. We use the three largest values of $X$ for which the error is at least 1\% and omit the fit if fewer than three qualify. Across 16 runs of 14 configurations, we regress single-trial top-1 accuracy on the logarithm of test loss for each benchmark except TVSD-LFP. Test loss is the bidirectional contrastive cross-entropy over test candidates, computed with repetition-averaged embeddings at each model's learned temperature. We also regress mean repetition-averaged accuracy across 15 held-out individuals from seven datasets on the logarithm of the mean loss across these four benchmarks.

\textbf{Training compute.}
We train each model size on the full corpus for 10,000 steps with two seeds but exclude one run each at 67.7 and 515.0 million parameters because the learning rate stopped decaying after an interruption. We record top-1 validation error every 100 steps, average across retained runs at each size and interpolate linearly in log--log space.

We profile neural encoder forward passes at the training batch sizes using PyTorch's FLOP counter. We estimate the cost of each human and macaque modality from its principal dataset, profile mouse datasets separately and estimate the mean cost of paired batches from 4,000 random draws. We sum forward-pass costs over all batches across all seven modalities and multiply by three to account for backpropagation. We exclude the image encoder and detokenizer and make no adjustment for inputs shortened by augmentation. The aggregate curve shows the unweighted mean validation error across 19 dataset--modality combinations from all 16 pretraining datasets, counting each modality of TVSD and NOD separately and THINGS-EEG2 once. The compute frontier gives the lowest validation error attained by any model within each budget. We fit a power law to the frontier by least squares in log--log space at 24 logarithmically spaced budgets.

\sisection{Visual encoding}{sec:si_encoding}
\textbf{Benchmark evaluation.}
We use the image splits and region definitions of the published encoding benchmark~\cite{gokce2026multimodal}. The NSD benchmark includes all eight participants, four of whom were excluded from joint pretraining. For THINGS-EEG1, we use the ten participants with the highest noise ceilings (11, 14, 20, 30, 34, 35, 38, 40, 43 and 45). For each individual and region, we fit a ridge read-out from image features to neural responses and select the penalty by leave-one-out cross-validation on training images. At each site $c$, we compute Pearson's $r_c$ between predicted and repetition-averaged responses across test images. Given the benchmark noise ceiling $\nu_c$, we retain sites with $\sqrt{\nu_c}>0.1$ and average $r_c/\sqrt{\nu_c}$ successively over sites, individuals and regions (Fig.~\ref{fig:encoding}b,d). For NeuroPlato, we average these scores and the time-resolved scores in Fig.~\ref{fig:encoding}e over two training seeds. Examples and cortical maps use the first seed.

For NeuroPlato, we use the source-specific outputs of the image projection head $h_\phi$. For OpenCLIP ViT-H~\cite{cherti2023openclip}, Qwen3-VL-2B~\cite{bai2025qwen3vl}, DINOv3 ViT-B~\cite{simeoni2025dinov3}, adversarially trained ResNet-152, ConvNeXt-XXL CLIP and V-JEPA~2 ViT-L~\cite{assran2025vjepa2}, we consider all available layers. For each model and region, we select the features with the highest mean cross-validated correlation across individuals. For the ViT-S linear read-out, we use the layer specified for each region and include only regions with available features. Using the benchmark code and data, we also fit a single cross-attention layer with 16 queries to ViT-S features, separately or jointly across individuals.

\textbf{Cortical maps.}
We apply the same read-out procedure and selected penalties to all cortical voxels and compute explained variance ($R^2$) across test images~\cite{wang2023better} (Fig.~\ref{fig:encoding}e). We average test responses over 12 presentations in THINGS-fMRI and up to three in NSD-fMRI. For LAION-fMRI, which falls outside the benchmark, we fit a read-out using participant sub-03's repetition-averaged responses to 4,957 training and validation images, including those removed from pretraining by classifier-based concept exclusion. We evaluate on 881 test images, using the first three of 12 presentations for both the responses and the noise ceiling. At each voxel, we test for a positive Pearson correlation using a one-sided $t$-test with $n-2$ degrees of freedom for $n$ test images. We control the false discovery rate at 0.05 across all mapped voxels within each participant. In Fig.~\ref{fig:encoding}e, correlations are significant at approximately half the vertices in the outlined THINGS-fMRI regions and in 99.9\% of 36,776 NSD benchmark voxels. For display, we average values over neighbouring surface vertices.

\textbf{Direct response prediction.}
The detokenizer predicts responses directly from image embeddings. We estimate split-half reliability from 10 random splits of repetitions (20 for temporal analyses) and apply the Spearman--Brown correction to obtain $R_c$. For each individual, we report the median $r_c/\sqrt{R_c}$ over sites with $R_c>0.1$. We use 20-ms bins for EEG and MEG and 10-ms bins for MUA and LFP (Fig.~\ref{fig:encoding}e). The reliability threshold retains, on average, 37\%, 57\%, 84\% and 90\% of sensor--time pairs, respectively. For the comparison of NSD participants included in pretraining, held out by cross-validation or excluded from all pretraining runs, we average unnormalized Pearson correlations across voxels without fitting an additional read-out.

\textbf{Response traces and cortical maps.}
In the encoding and conversion examples (Figs.~\ref{fig:encoding}a and~\ref{fig:conversion}a,b), we centre response maps across test images. EEG traces show responses after session-wise whitening and MEG traces show responses after session-wise channel scaling but before Euclidean alignment. For encoding, we also rescale EEG trials to a common amplitude before averaging. For time-resolved encoding, traces span the full response window and maps show the bin with the highest encoding score. The released THINGS-MEG epochs are $z$-scored relative to the pre-stimulus baseline.

To map EEG and MEG responses to the \textit{fsaverage} cortex, we reverse whitening or channel scaling and estimate signed source amplitudes with a minimum-norm inverse. For the EEG target in Fig.~\ref{fig:conversion}a, this reversal is approximate because we re-estimate the whitening matrices from raw recordings. If the noise standard deviation of an EEG channel in any training session exceeds five times the median across channels, we replace that channel by spherical-spline interpolation in both predictions and measurements before source estimation. This affects P7 and CP4 in participant 1, CP4 in participant 2 and PO7 and CP4 in participant 4. Paired maps share a colour scale, with sources below 20\% of the maximum shown in grey.

\textbf{Training data and adaptation to held-out individuals.}
We evaluate direct prediction on THINGS-EEG2, THINGS-MEG, TVSD-MUA, TVSD-LFP, THINGS-fMRI and NSD-fMRI, restricting NSD to the four participants in the pretraining cohort. We vary training set size or composition under the 10,000-step protocol and select checkpoints by validation retrieval accuracy. For Fig.~\ref{fig:encoding}c, we use 1.6, 3.1, 6.25, 12.5, 25, 50 and 100\% of the training images, with two runs at 100\% and one at each remaining fraction. For each run and dataset, we average unnormalized Pearson correlations with single-trial validation responses across training individuals. Across the 8 runs, we fit a power law relating the mean correlation to the number of distinct training image--individual pairs (24,165--1,470,995). Each image counts once per individual across all recordings and modalities. We fit by least squares in log--log space and report 95\% confidence intervals for the fitted line.

To assess the effects of training set size, pooling and adaptation, we average noise-normalized test scores across individuals using the first training run. For THINGS-EEG2, we score predictions against the released epochs~\cite{li2024atm}, whitened within each session using the mean shrinkage covariance across training epochs, without trial rescaling. We compare individual-specific, modality-specific and joint models. The fMRI model uses all seven fMRI datasets, the EEG model uses all four EEG datasets and the MEG model uses THINGS-MEG, AVS, NOD-MEG and NSD-fMRI. For THINGS-fMRI, we use the benchmark subsets of 6,036, 5,944 and 5,238 voxels. For each of the four datasets with at least three individuals, two-sided paired $t$-tests compare the full training set with the 1.6\% subset and joint training with individual-specific training. We apply Holm correction~\cite{holm1979simple} across all eight comparisons.

For each held-out individual, we evaluate the corresponding fold model before and after adaptation on 100, 1,000 or 6,000 training image--response pairs (4,992 in the largest set for THINGS-fMRI). We refit only the detokenizer's sensor weights by closed-form ridge regression, shrinking them towards the weights predicted from sensor embeddings. We select the penalty by fivefold cross-validation within each smaller set and on separate validation images for the largest set. For macaques, we use all electrodes and draw adaptation images from each animal's full training set. MUA and LFP use the same subsets of 100 and 1,000 images.

\sisection{Neural signal conversion}{sec:si_conversion}
\textbf{Conversion across individuals.}
We predict a held-out individual's responses from the stimulus image and other individuals' responses to the same image (Fig.~\ref{fig:conversion}a,c,d). Each individual serves once as the target in THINGS-EEG2 ($n=10$), THINGS-MEG ($n=4$), TVSD-MUA ($n=2$) and THINGS-fMRI ($n=3$). The corresponding training folds supply responses from eight EEG participants, three MEG participants, one macaque or two fMRI participants, respectively. All methods use the same nested adaptation sets, comprising 100, 200, 500, 1,000, 2,000, 5,000, 10,000 or all available training images. For THINGS-fMRI, the full set of 4,992 images follows the 2,000-image subset. Unlabelled target responses are available at every set size.

A target-specific ridge read-out combines image projection features, source responses and two detokenizer predictions, one from the image embedding and one from the source neural embeddings. The image-only control retains the two image-derived inputs. NeuroPlato (signal) retains the source responses and the detokenizer prediction from the source neural embeddings, and NeuroPlato retains this prediction alone (Fig.~\ref{fig:conversion}c,e,f). We standardize each input on the adaptation images and scale the image features and both sets of predictions to equal total variance. For sets of up to 2,000 images, fivefold cross-validation within the adaptation set determines the relative variance of the source responses ($1/16$ to 64) and the ridge penalty. For larger sets, we retain the first 1,024 principal components of the combined inputs and select the relative variance and a penalty per output on separate validation images.

\textbf{Cross-modal conversion.}
For image-assisted conversion in TVSD and THINGS, we fit the four-input read-out on all paired training images (Fig.~\ref{fig:conversion}b,e for TVSD, Fig.~\ref{fig:conversion}e,f for THINGS). In TVSD, the main model converts between MUA and LFP recorded at the same electrodes. We average unit-normalized source embeddings over the first 15 test repetitions and measured target responses over the remaining 15. For LFP-to-MUA conversion in a held-out macaque, we use the model pretrained without either signal from that animal. THINGS-MEG and THINGS-fMRI share 4,992 training, 540 validation and 100 test images. Using the main model trained on all seven participants, we predict each participant's responses from all participants in the other modality, with or without the image. For image-only predictions in Fig.~\ref{fig:conversion}f, we fit a ridge read-out to the detokenizer prediction from the image embedding.
In NOD~\cite{gong2023nod,zhang2025nod}, we match single trials by image within each of 19 participants and evaluate all six directions among EEG, MEG and fMRI. We use the source signal and image, omit the image projection features from the read-out and fit the detokenizer's sensor weights separately for each participant by closed-form ridge regression. We average generated responses over two training seeds and compare NeuroPlato (full) with Ridge and Ridge (OpenCLIP). Across the six directions, NeuroPlato scores 1.0--1.5 percentage points higher with the image alone than with both inputs.

\textbf{Conversion from neural recordings alone.}
For individuals included in pretraining, we use the main model for conversion across human modalities (Fig.~\ref{fig:conversion}b,e,f) and between species. Depending on the training fold and direction of conversion, sources comprise 36--40 THINGS-EEG1 participants, three or four THINGS-MEG participants, two or three THINGS-fMRI participants or both macaques. We normalize each neural embedding to unit length and average first across repetitions of the same image (responses for THINGS-EEG1) and then across source individuals. The detokenizer maps the mean embedding to responses at the target sites using their sensor descriptors. We evaluate conversion on 100 shared test images, except for EEG-to-MEG conversion, which uses all 200 THINGS-MEG test images.

\textbf{Cross-species conversion.}
For each held-out macaque, we predict MUA from human recordings using a model pretrained without that animal's MUA or LFP (Fig.~\ref{fig:conversion}d). Without adaptation, we use the detokenizer output directly. Each electrode descriptor includes its nominal position on an $8\times8$ array, cortical area, mean evoked response, response amplitude and relative standard deviation. We estimate response statistics from 1,000 unlabelled trials sampled with replacement from the target animal's training partition. For predictions after adaptation, we fit a ridge read-out to measured MUA from at most 1,024 principal components of the converted signals, estimated on each adaptation set. For EEG and MEG sources, nested sets contain paired responses to 100, 200, 500, 1,000, 2,000, 5,000, 10,000 or all 15,996 images. The corresponding intersections with THINGS-fMRI contain 38, 77, 157, 303, 637, 1,595, 3,125 and 4,992 images.

For each adaptation set, we select a ridge penalty per output using target responses to 1,788 validation images for EEG and MEG sources or 540 for fMRI. Direct ridge regression and image-only prediction use the same adaptation and validation images, penalty selection procedure and reliable target electrodes. For direct regression, we average EEG responses or concatenate MEG or fMRI responses across participants, then reduce the source data to at most 1,024 principal components. The image-only read-out uses MUA predicted by the detokenizer from the stimulus image.

\textbf{Cortical and temporal correspondence.}
We predict human fMRI responses without adaptation from MUA in one macaque area at a time (V1, V4 or IT), pooling both animals. We assign each reliable voxel to the area yielding the highest correlation. In the reverse direction, we use read-outs fitted during adaptation to predict MUA in each area from one fMRI region at a time across all three participants (Fig.~\ref{fig:conversion}g,h). For each held-out macaque, we average measured MUA and predictions from human fMRI without adaptation over 100 test images and electrodes within each area, then correlate the time courses across 10-ms bins (Fig.~\ref{fig:conversion}i). We also predict human fMRI and macaque MUA from successive 100-ms MEG windows. We summarize regional predictions by the median score across reliable voxels or electrodes within each individual.

\textbf{Evaluation and baselines.}
For each sensor and time bin, we divide Pearson's $r$ between predicted and measured responses across test images by the square root of the Spearman--Brown-corrected split-half reliability. We take the median across sensor--time pairs with corrected reliability above 0.1 and average across individuals without capping scores at 100\%. For NOD, we report unnormalized correlations because each image was shown once. In individuals included in pretraining, we also assess image identification from converted signals in seven directions using top-1 accuracy among 100 images (200 for EEG-to-MEG) and pairwise accuracy against one alternative. We compare direct ridge regression with the main model before and after adaptation. For adaptation, we fit a ridge read-out from the converted signals to measured responses using the same paired training images as direct ridge regression, without image features.
All methods use the same data splits. For THINGS-EEG2, all read-outs and baselines use the released preprocessed epochs~\cite{li2024atm} for source and target responses and for scoring. These epochs are whitened within each session using the mean shrinkage covariance across training epochs, without trial rescaling.

Baselines for conversion across individuals and modalities include ridge regression on source responses alone (Ridge) and on source responses combined with image features. Ridge (OpenCLIP) uses features from OpenCLIP ViT-H~\cite{cherti2023openclip}, Ridge (CLIP and DINOv2) uses features from both models~\cite{radford2021clip,oquab2024dinov2}, and Ridge (combined image features) uses features from all three. For conversion across individuals with all training images, we also evaluate hyperalignment~\cite{haxby2011hyperalignment}, the shared response model~\cite{chen2015srm}, an approximate implementation of the zippering transform~\cite{thobani2025interanimal}, the neural code converter~\cite{wang2024codeconversion} and ridge regression trained with synthetic responses~\cite{wasserman2024brain2brain} (Ridge (synthetic)). The top row of Fig.~\ref{fig:conversion}d shows the best score per dataset and adaptation set size among baselines evaluated at every size. Ridge (synthetic) is trained on response pairs in which one or both responses are synthetic, which requires an encoder of each source and target individual fitted to all of that individual's training images. We therefore evaluate it only with all training images. We report two versions of the encoder, both fitted by ridge regression. One uses image features and predicted responses from the NeuroPlato model of the fold in which the target is held out. The other, Ridge (synthetic, public features), uses only OpenCLIP ViT-H, CLIP and DINOv2 features. The first version is shown separately where it gives the highest baseline score (THINGS-EEG2 and THINGS-MEG).

\sisection{Encoding in mouse visual cortex}{sec:si_mouse_enc}
\textbf{Image encoders and read-outs.}
We adapt the first 11 blocks of OpenCLIP ViT-H/14~\cite{cherti2023openclip} using rank-16 adapters~\cite{hu2022lora} in the attention and feed-forward layers. We keep the backbone weights fixed and train the adapters, token normalization and projection layers and neuron-specific read-outs. We start from the pretrained NeuroPlato, use the branches of its image projection head $h_\phi$ corresponding to layers 8 and 11 and fine-tune them with the adapters. For Sens22 and Sens23, both the encoder and read-outs also receive pupil size, pupil position and running speed. Neuropixels models use no behavioural inputs. We train on training images from all recordings, including those of mice held out for decoding, and select configurations and checkpoints on validation data.

\textbf{Comparisons across visual areas.}
We fit session-specific linear read-outs to features from the adapted encoders and seven frozen feature sets. The frozen features comprise the final OpenCLIP ViT-H/14 embedding and the mean of its layer-16 patch tokens, AlexNet conv3~\cite{krizhevsky2012imagenet}, ResNet-50 layer 3 and average-pooling outputs, and CORnet-S V1 and IT outputs~\cite{kubilius2019brainlike}. We average-pool convolutional maps to $4\times4$, or $2\times2$ if the result would exceed 8,192 values. For Allen~VC (118 natural scenes), we transfer the MTSD encoder and refit only the read-outs. We evaluate predictions on held-out images and average scores across visual areas within each session.

Noise-normalized Pearson correlations reach 47.2--59.8\% across three MTSD areas, 64.4\% on Sens22 and 35.9--38.4\% across six Allen~VC areas. The strongest frozen features (AlexNet conv3 or CORnet-S V1) yield 38.3--50.3\%, 41.7\% and 27.1--29.2\%, respectively. The advantage over the strongest frozen features is significant across sessions in every area (two-sided paired $t$-tests, all Holm-adjusted $P\leq9.6\times10^{-6}$). Averaging MTSD scores by mouse gives adjusted $P=3.7\times10^{-4}$ in VISp ($n=10$), $0.007$ in VISl and $0.09$ in VISal ($n=5$ each). We assess temporal variation in 10-ms bins for MTSD and Allen~VC and spatial variation along MTSD probes by pooling units across sessions in $480\,\mu\mathrm{m}$ segments.

\textbf{Scaling with training set size.}
At each training set size, we initialize the encoder from NeuroPlato and jointly optimize it with the neuronal read-outs. We fit ridge read-outs to frozen features using the same images. For Sens22, we fix behavioural inputs at their training means during testing so that all methods predict from images alone. On MTSD, unnormalized correlation with trial-averaged responses rises from 10.4\% with 100 training images per session to 26.6\% with all images. CORnet-S V1 (13.7\%) and AlexNet conv3 (11.3\%) score higher at 100 images, whereas the adapted encoder leads from 300 images onwards. On Sens22, the adapted encoder leads from 300 images onwards, whereas CORnet-S V1 scores higher at 100 images (13.1\% versus 8.0\%, two-sided paired $t$-test, $P=1.5\times10^{-4}$).

\textbf{Comparisons with mouse encoding models.}
Score pairs give unnormalized correlations with trial-averaged and single-trial responses (Supplementary Table~\ref{tab:s_mouse_enc}b). On the public Sens22 test images, the adapted encoder scores 61.0\% and 40.8\% (five mice, three seeds), compared with published scores of 62.9\% and 42.6\% for a single V1T model~\cite{li2023v1t}, which also uses behavioural variables. On MTSD, scores are 26.3\% and 13.7\% (two seeds), compared with 24.2\% and 12.6\% for ridge regression on adapted OpenCLIP ViT-H/14 features. On Allen~VC (six image folds, two seeds), the corresponding scores are 24.3\% and 10.2\% for the adapted encoder and 27.0\% and 11.2\% for ridge regression. For both ridge baselines, we pass OpenCLIP activations through the image projection from a separate joint pretraining run, average-pool the output to $4\times4$ and train low-rank adapters in layers 5--8 jointly on MTSD and Sens22 training images. The adapters have rank 16 for MTSD. For Allen~VC, layers 5--8 run four times, with rank-8 adapters in the three repeated passes.

On the same Allen~VC split, a frozen OmniMouse encoder~\cite{willeke2026omnimouse} with refitted neuron embeddings achieves a trial-averaged correlation of 28.0\%. In a separate control, our frozen mouse-trained encoder with neuron-specific ridge read-outs scores 30.3\% and 12.5\% on Allen~VC. On Sens23 videos, the adapted encoder achieves a single-trial correlation of 26.1\%, compared with the published 31.3\% for a single OmniMouse model with a frozen 80-million-parameter encoder. We also fit ridge read-outs to NeuroPlato's frozen 1,024-dimensional image embeddings, using the MTSD pooling query for Allen~VC. Trial-averaged correlations are 20.5\%, 34.1\% and 18.7\% on MTSD, Sens22 and Allen~VC, respectively, compared with 20.7\%, 33.3\% and 22.9\% for CORnet-S V1.

For Du25 (Fig.~\ref{fig:overview}d), we fit the same session-specific linear read-outs as in the area comparisons and select one of three encoder configurations by validation performance in the training mice. Given the wide stimuli ($66\times264$ pixels), we extract the seven frozen feature sets from the full frame at its original aspect ratio, a letterboxed frame and a central crop. Validation correlation determines the feature set and view. Across six mice, mean noise-normalized correlation reaches 71.7\% for the adapted encoder and 43.8\% for the selected baseline, AlexNet conv3 on the full frame (two-sided paired $t$-test, $P=1.8\times10^{-6}$). The network developed by Du et al.~\cite{du2025minimodel} scores 80.3\% on the same split and outperforms the adapted encoder in all six mice. In controls with randomly initialized $h_\phi$ branches (two seeds), scores are 69.8\% on Du25, 54.4\% on MTSD, 37.1\% on Allen~VC and 64.3\% on Sens22, compared with 71.7\%, 54.3\%, 36.4\% and 64.3\% with NeuroPlato initialization (two seeds). Figure~\ref{fig:overview}d and the area comparisons use the first NeuroPlato-initialized seed (37.3\% on Allen~VC).

\sisection{Decoding from mouse recordings}{sec:si_mouse_dec}
\textbf{Data and splits.}
Within each dataset, we assign stimuli to disjoint training, validation and test sets, keeping the assignment fixed across recording sessions. Test sets contain 100 images each for MTSD and Sens22, 500 for Du25 and 19--20 per fold for Allen~VC (six folds). Each test image is presented repeatedly. For Du25 retrieval, all methods use $66\times66$ centre crops, which cover the estimated receptive fields of the held-out mouse more fully than those of the training mice. For Sens23, we match clips by content across trials and mice. Any clip assigned to a non-training tier of the competition enters the test set for all mice. We reserve 5\% of the remaining clips for validation and use the rest for training. Starting at frame 50 of each 10-s trial, we extract eight non-overlapping 1-s segments of 30 frames each, yielding 48--312 candidates per mouse. Each segment pairs ten 100-ms response bins with the frame 333~ms after segment onset, padded to a square at its original aspect ratio.

\textbf{Tokenization and unit descriptors.}
We pool spikes by attention and group calcium signals into spatial patches using a balanced $k$-d tree. We use 128 spatial patches for all calcium recordings. Within each patch, we divide the weighted sum of responses by the square root of the number of unmasked neurons. Empty patches yield zero. Calcium responses to static images form one temporal patch. Sens23 segments form ten temporal patches, one per 100-ms bin, with each neuron's weights shared across bins. To estimate tuning fingerprints, we fit ridge regressions ($\lambda=0.1$) from 64 whitened principal components of image embeddings to each unit's mean response to training images. Because fingerprints are inputs to pretraining, we obtain the embeddings from a separate encoder trained contrastively with THINGS-EEG2, THINGS-MEG and TVSD-MUA, excluding held-out test concepts. We augment the position descriptors with the unit-normalized regression coefficients, the fivefold cross-validated correlation and the number of these images divided by 1,000. For calcium imaging, the direct linear read-in combines weights predicted from unit descriptors with learned neuron-specific weights. Unseen neurons have zero direct read-in weights, so only the tokenizer contributes before adaptation.

\textbf{Training and model selection.}
For MTSD, Sens22 and Du25, we rank candidates by cosine similarity to NeuroPlato's 1,024-dimensional image embeddings, keeping the image encoder frozen during adaptation. For Allen~VC natural scenes and Sens23, we fine-tune the entire pretrained neural encoder towards the same image embeddings. Sens23 uses the image-pooling query learned for Sens22, and Allen~VC image features are averaged over space. We minimize the bidirectional contrastive loss using Muon for the tokenizer and transformer weight matrices and AdamW for the remaining trainable parameters. We train the Allen~VC decoder jointly with MTSD and select each fold's checkpoint by Allen~VC validation accuracy. We choose a shared training configuration by mean validation accuracy across folds, so validation images appear in other folds' test sets.

For Allen~VC, Sens23 and full fine-tuning in held-out mice, we use a 500-step linear warm-up followed by a constant learning rate between reductions. We evaluate repetition-averaged top-1 validation accuracy every 500 steps. Five consecutive checks without improvement define a plateau. We multiply the learning rate by 0.3 at each of the first two plateaus and stop at the third or after 60,000 steps (20,000 for held-out mice), whichever comes first. We retain the checkpoint with the highest validation accuracy, using the training mice for the original decoders and the new mouse for adaptation.

\textbf{Retrieval and ridge baseline.}
We average responses across repetitions before encoding and report top-1 accuracy among the $N$ test images or segments available for each recording (chance, $1/N$). Fig.~\ref{fig:mouse}d averages scores across four Sens22, five Du25 or eight Sens23 mice, 126 MTSD recordings from nine mice or 24 Allen~VC sessions across six image folds. For the jointly pretrained model, retrieval scores average two runs and reconstructions use the first. We fit ridge regression separately for each recording using the same training images, visual targets and retrieval procedure as the corresponding decoder. For static images, the input is one square-root-transformed value per unit, either the spike count 40--200~ms after onset or the released calcium response. For videos, we use all neurons in ten 100-ms bins. We standardize inputs using training statistics and select the penalty on validation data. For image features of vision models (Fig.~\ref{fig:mouse}g), we fit the same ridge regression to spatial feature maps of OpenCLIP ViT-H/14~\cite{cherti2023openclip}, DINOv2 ViT-L/14~\cite{oquab2024dinov2}, CORnet-S~\cite{kubilius2019brainlike} and AlexNet~\cite{krizhevsky2012imagenet}, and to the global embeddings of OpenCLIP and DINOv2. For NeuroPlato image features, we use the spatial output map or the image embedding. Spatial maps are pooled to $8\times8$ or $4\times4$ and reduced to 128 principal components when they have more channels. The $4\times4$ maps are also tested without reduction. We select one feature set per model and dataset by validation identification accuracy.

\textbf{Adaptation to held-out mice.}
We exclude mice 251231A05 (MTSD), m23964 (Sens22) and FX20 (Du25) from joint pretraining (Fig.~\ref{fig:mouse}e). MTSD scores average 16 recordings across two visual areas and eight days. A fixed hash rule selects nested subsets of each animal's training images at nominal fractions of 1, 5, 10, 25 and 100\%, yielding 25, 125, 255, 671 and 2,793 images in Sens22. At each fraction, we estimate tuning fingerprints from the available image--response pairs for all NeuroPlato variants, including the frozen decoder. We fit the ridge baseline on the same subsets with NeuroPlato image embeddings as targets.
Full fine-tuning updates the entire neural encoder. Input adaptation (Read-in only) updates the network that embeds unit descriptors. For calcium imaging, it also updates the networks that map descriptors to input weights and the free input weights of new neurons. All other parameters remain fixed. For input adaptation, we use the pretraining objective for 4,000 steps with a 200-step warm-up and cosine decay. We evaluate every 250 steps and retain the checkpoint with the highest validation accuracy. Frozen decoding leaves all weights unchanged. Training from scratch follows the full fine-tuning procedure with the same images and tuning fingerprints but initializes the neural encoder randomly. The image projection head remains frozen at its pretrained weights, and the temperatures start from their pretrained values. On Du25, from-scratch training with 1\% and 100\% of the images reached the 20,000-step limit with its highest validation accuracy at the final step. At full image coverage, frozen scores average two pretraining runs. All other NeuroPlato scores in Fig.~\ref{fig:mouse}e use the first run.

\textbf{Video reconstruction.}
For each 1-s Sens23 segment, ridge regressions map decoder features to ten greyscale $36\times64$ frames (every third frame) and, for frames 0, 10 and 20, to the image embedding and 1,024 principal components of the IP-Adapter-Plus patch tokens. For each mouse, validation performance determines the inputs (embedding, read-out vector or both) and whether to fit regressions separately or jointly across mice. For embedding ridge, we fit the same regressions to ridge-predicted embeddings obtained by fivefold cross-fitting on the training segments. We rescale predictions to match the training targets' mean and standard deviation. Starting from each predicted frame, we condition a frozen Stable Diffusion XL (SDXL) base 1.0 model~\cite{podell2024sdxl} on linearly interpolated image embeddings and patch tokens through IP-Adapter and IP-Adapter-Plus~\cite{ye2023ipadapter}. We use the generation settings selected for Sens22 images ($s=0.5$, $w_{\mathrm{g}}=w_{\mathrm{p}}=1$), one seed and no temporal smoothing.
We interpolate reconstructions to 30~Hz and evaluate frames 50--289 of each clip at $36\times64$ pixels using 13 metrics~\cite{chen2023mindvideo,gong2024neuroclips,bauer2025movie}. We compute Pearson's $r$ across all pixels and frames and the mean of framewise pixel correlations, both over the full frame and within the mask of Bauer25~\cite{bauer2025movie}. We also measure SSIM, peak signal-to-noise ratio, LPIPS~\cite{zhang2018lpips}, DreamSim~\cite{fu2023dreamsim} and CLIP similarity between adjacent frames. For 2- and 50-way identification, we use an ImageNet-trained ViT-B/16~\cite{dosovitskiy2021vit} for frames and a Kinetics-400-trained VideoMAE-B~\cite{tong2022videomae} for 16-frame sequences. Identification is correct if the top-ranked class for the original stimulus outranks $N-1$ randomly sampled alternatives for the reconstruction. We average over 100 draws per frame or sequence (chance, $1/N$).
Using the code of Bauer25 and our splits, we retrain seven model instances and their masks. We evaluate both methods on the same 60 clip--mouse pairs (six clips per mouse across ten mice) with repetition-averaged responses and an identical evaluation procedure. We report results for the 48 pairs from the eight training mice and compare frame and sequence identification by two-sided Wilcoxon signed-rank tests across mice. Additional controls use pixel ridge regression or supply ridge-predicted embeddings to NeuroPlato's generator.

\textbf{Frame identification in Natural Movie~1.}
We pool 2,104 VISp units across 32 Allen~VC Brain Observatory 1.1 sessions and bin spikes at 30~Hz. We use repetitions 1--8 for training, 9 for validation and 10 for testing. For each population size (10--1,000 units), all methods use the same five random subsets and 10-frame (330-ms) response windows centred on the target frame. The 891 frames with complete windows form the candidate set. We score identification within 1~s (30 frames) and exact matches (chance, 6.7\% and 0.11\%, respectively). Starting from NeuroPlato pretrained on all seven modalities, we fine-tune first on Allen~VC natural scenes and MTSD and then on the movie. The natural-scene and movie populations overlap partially. We use the validation-based stopping rule for natural scenes and rank frames by cosine similarity between the single-trial embedding and each frame's image embedding.

All baselines use the movie alone. CEBRA-Behaviour~\cite{schneider2023cebra} (version 0.7.0, offset-10 model) uses continuous spike counts as inputs and each frame's 768-dimensional DINO ViT-B/8 features~\cite{caron2021dino} as behavioural labels. We train for 10,000 iterations with cosine distance, temperature 1, learning rate $3\times10^{-4}$ and batch size 512. Validation accuracy determines the embedding dimension (32 or 128) and number of neighbours (1--100) for a cosine $k$-nearest-neighbour classifier. Three further baselines use spike counts directly. The $k$-nearest-neighbour classifier concatenates each unit's counts in 33-ms bins and uses cosine similarity ($k=1$--100, selected on validation). Ridge regression maps the same counts, $z$-scored, to each frame's DINO features, and we rank frames by cosine similarity. With 100 and 1,000 units, it identifies 76.0\% and 99.2\% of frames within 1~s and 6.8\% and 25.8\% exactly. With NeuroPlato's image embeddings as targets, the corresponding scores are 72.2\%, 98.9\%, 5.7\% and 18.4\%. A Gaussian naive Bayes classifier uses counts summed over each window.

\textbf{Consistency between recordings.}
For the 100 shared MTSD test images, we use repetition-averaged embeddings from the first pretraining run across all 142 recordings, grouped into 20 probes (mouse $\times$ area, Fig.~\ref{fig:mouse}h). For each pair of recordings, consistency is the mean cosine similarity between embeddings of matching images minus that for non-matching images. For pairs from different mice, a quadratic regression of consistency on the geometric mean of the two retrieval accuracies explains 89\% of the variance. We use residuals from this fit to compare recordings from the same and different areas, both within and across mice. We average residuals per mouse in each of the four conditions and use two-sided paired $t$-tests across ten mice with Holm correction (Fig.~\ref{fig:mouse}i). For the 18 probes with at least four recordings, we average consistency at each available lag of 1--7 days for display and fit one linear slope per probe to all pairs of recordings within this range (Fig.~\ref{fig:mouse}j). As a control, we apply the same procedure to pairs from different areas within each mouse and fit one slope per mouse. We test slopes against zero using Wilcoxon signed-rank tests.

\sisection{Mechanistic analyses}{sec:si_mech}
\textbf{Spatial and temporal attribution.}
We occlude each location in the $8\times8$ image feature map in turn and measure the decrease in neural--visual cosine similarity. For each image, we divide each decrease by the mean absolute change across all 64 locations. We average maps across test images per individual and summarize importance by distance from the image centre. We compare the central $2\times2$ locations with the 28 border locations using a two-sided Wilcoxon signed-rank test across 19 individuals (10 EEG, 4 MEG and 3 fMRI participants and 2 macaques with MUA). Occlusion reduces similarity more at the centre than at the border in 18 of 19 individuals ($P=8\times10^{-6}$).

We attribute neural--visual similarity to recording sites and time points using expected gradients~\cite{erion2021expected}, with single trials evoked by other images as references. Temporal profiles use 100-ms patches over 0--1,000~ms for EEG and MEG and 20-ms patches over 0--200~ms for MUA (Fig.~\ref{fig:mechanism}a). We normalize each individual's profile to its peak, average across individuals and rescale the mean to peak at 1. For THINGS-fMRI, we pool region labels across hemispheres and divide the mean absolute attribution in each region by the mean over voxels.

\textbf{Cortical source attribution.}
For EEG and MEG, we express trial differences and gradients in the original sensor coordinates, accounting for session-wise EEG whitening and MEG channel scaling, respectively. Before estimating EEG sources, we use spherical-spline interpolation for channels whose training noise standard deviation in any session exceeds five times the median across channels. By the chain rule, the source gradient is the transpose of the template lead field applied to the sensor gradient. We estimate the difference in source activity between each trial and its reference using a minimum-norm inverse. We multiply this difference by the source gradient, sum over three orientations and average over references, integration steps and trials of each image. We then average absolute attributions over time and test images and scale each cortical map to its maximum, displaying values below 10\% in grey.

We use the \textit{fsaverage} cortex (20,484 sources) with standard electrode positions, an Fz reference and a three-layer head model for EEG. For MEG, we use one participant's THINGS-MEG sensor array, estimate its position relative to the template and use a single-layer head model. The inverse uses a loose orientation constraint of 0.2, depth weighting of 0.8, $\lambda^2=1/9$ and no noise normalization. Summed attribution across sources amounts to 50--89\% of the sensor total for EEG and 65--77\% for MEG. In all 14 participants, attribution peaks in occipital cortex, where the mean is 2.7--4.3 times the cortical mean.

\textbf{Decoder transfer across recordings.}
We assign each image the scores of its THINGS concept on 66 object dimensions derived from human similarity judgements~\cite{hebart2023thingsdata} (Fig.~\ref{fig:mechanism}d). For each source recording (one individual, modality and dataset), we exclude concepts appearing in any test set and average the remaining training embeddings by concept. We fit a ridge decoder for all dimensions, selecting the penalty by mean correlation on the source recording's validation images. We apply it without refitting to test embeddings from the same recording, another individual in the same modality, another modality within the same species or another species. For each target and condition, we compute Pearson's $r$ across test images per dimension and average first across dimensions and then across sources. Two-sided Wilcoxon signed-rank tests compare NeuroPlato with each baseline across 18 targets (10 EEG, 4 MEG, 2 MUA and 2 LFP).

For transfer across modalities or species, NeuroPlato uses a single model. Each baseline uses separately fitted source and target models. Ridge (NeuroPlato) uses the individual-specific regressions onto NeuroPlato image embeddings described below for still images. Baseline runs use NeuroPlato's splits and are selected by validation retrieval accuracy. For this analysis, THINGS-EEG2 baseline runs use the released preprocessed epochs. We use UBM Base~\cite{banville2026universal} fine-tuned with NeuralBench and initialize LaBraM~\cite{jiang2024labram} and CBraMod~\cite{wang2025cbramod} randomly for EEG and from published weights for MEG, MUA and LFP. When we also initialize the EEG models from published weights, mean $r$ values for the four conditions (within recordings, across individuals, across modalities and across species) are 0.235, 0.228, 0.123 and 0.087 for LaBraM and 0.257, 0.225, 0.149 and 0.097 for CBraMod.

\textbf{Geometry of neural embeddings.}
For Allen~VC Natural Movie~1, we analyse five random draws of 1,000 VISp units using 330-ms response windows centred on each of 891 candidate frames. We use repetitions 1--8 for training, 9 for validation and 10 for testing. We fine-tune the jointly pretrained NeuroPlato model first on Allen~VC natural scenes and MTSD, then on the movie. For each draw, we refit CEBRA-Behaviour with the settings selected for frame identification. Spike counts are concatenated across units and 33-ms bins. To compare frames, we subtract the training mean and compute the cosine similarity between each test embedding and the mean embedding of each frame across training repetitions. To identify frames, a nearest-neighbour read-out assigns each test embedding the frame of the most similar single-trial training embedding. For NeuroPlato, this read-out and direct retrieval using image embeddings both identify the exact frame in 65.3\% of trials.

To assess temporal precision after dimensionality reduction, we project up to 256 principal components onto 3, 8, 16, 32, 64 or 128 dimensions and normalize each output to unit length. We train a separate linear projection for each output size using a contrastive loss on repetitions 1--8. Positive pairs come from different repetitions, with the second frame drawn from the 20 most similar to the first. NeuroPlato uses its own image embeddings to measure frame similarity. For CEBRA-Behaviour and spike counts, we use the DINO features that serve as training labels for CEBRA-Behaviour. On repetition 9, we select the stopping point by contrastive loss and the temperature (0.1, 0.3 or 1) by identification accuracy within 1~s. The selected CEBRA-Behaviour embeddings have 32 dimensions in two draws and 128 in three, so we evaluate reduced representations up to 32 dimensions for this method. The original CEBRA visualizations~\cite{schneider2023cebra} display the first latent dimensions directly. We apply the same nearest-neighbour read-out to reduced and full embeddings. With three output dimensions, restricting positive pairs to identical frames reduces identification accuracy within 1~s from 83\% to 75\% for spike counts, from 94\% to 81\% for CEBRA-Behaviour and from 87\% to 61\% for NeuroPlato.

For still images, we analyse 21 recordings from 19 individuals across THINGS-EEG2, THINGS-MEG, THINGS-fMRI, TVSD-MUA and TVSD-LFP. Baselines start from 1,024 principal components of each individual's single trials. The PCA baseline retains the first 32. Individual-specific ridge regression maps all 1,024 to NeuroPlato image embeddings, with penalties selected on 5\% of training images. We train CEBRA-Behaviour jointly across individuals for 10,000 iterations using the first 128 principal components of the same image embeddings as labels. Validation classification accuracy selects 32 dimensions and a temperature of 0.1 from four combinations of dimensionality (32 or 128) and temperature (0.1 or 1). We average embeddings across repetitions, subtract each dataset's training mean and fit linear discriminant axes for eight THINGS categories~\cite{hebart2019things} on 10\% of training images, excluding validation and test images. We display the first three axes for 541 image--dataset pairs from the test sets, averaged across individuals and scaled to unit length. For classification, we fit all seven discriminant axes on the other datasets, assign each image to the nearest class centre in this space and report balanced accuracy. We exclude both TVSD modalities when testing either one. For image identification, we centre neural and visual embeddings on their training means and rank candidates by cosine similarity. For PCA and CEBRA-Behaviour, we first fit ridge read-outs to predict image embeddings using the same 10\% sample.

\begin{figure}[p]
\centering
\includegraphics[width=\linewidth]{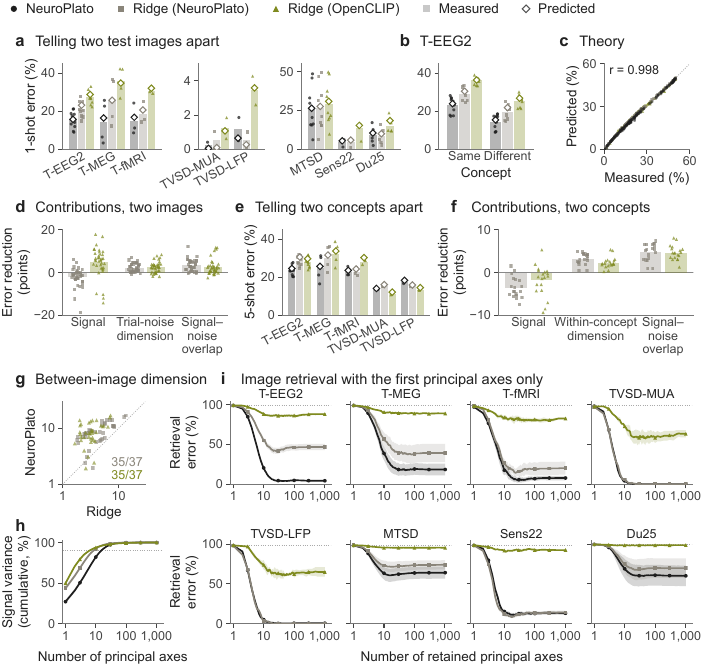}
\caption{\textbf{Geometry of image discrimination in neural embeddings.}
\textbf{a}, One-shot error in telling two test images apart from one example trial of each (chance, 50\%). Diamonds, error predicted from the geometry of single-trial embeddings~\cite{sorscher2022neural}.
\textbf{b}, As \textbf{a}, for two images of the same concept or of different concepts (T-EEG2; 1,720 further images of held-out test concepts).
\textbf{c}, Predicted against measured error in \textbf{a} for each recording and method ($n=468$; $r$, Pearson correlation).
\textbf{d}, Contributions of signal, dimension and signal--noise overlap~\cite{sorscher2022neural} to the difference in predicted error between ridge baselines and NeuroPlato in \textbf{a}. Positive values favour NeuroPlato.
\textbf{e}, Five-shot error in telling two held-out test concepts apart from five example images of each, one trial per image.
\textbf{f}, As \textbf{d}, for \textbf{e}.
\textbf{g}, Between-image dimension (participation ratio~\cite{litwinkumar2017optimal} of the stimulus-related covariance) of each individual. Numbers, individuals above the diagonal (both $P<10^{-9}$).
\textbf{h,i}, As Fig.~\ref{fig:mechanism}b,c, but with principal axes fitted to other images: cumulative signal variance (\textbf{h}, mean across 37 individuals; dotted line, 90\%) and image-retrieval error for all datasets (\textbf{i}; dotted lines, chance). Shading, s.e.m.\ across individuals.
NeuroPlato has lower error than Ridge (NeuroPlato) and Ridge (OpenCLIP) in 28 and 37 of 37 individuals in \textbf{a} ($P=2.0\times10^{-5}$ and $1.5\times10^{-11}$), in 10 of 10 participants in \textbf{b} (all $P=0.002$) and in 15 and 17 of 19 individuals in \textbf{e} ($P=1.6\times10^{-4}$ and $9.5\times10^{-5}$; two-sided Wilcoxon signed-rank tests).
Ridge baselines as in Fig.~\ref{fig:mechanism}b,c. Bars, means; dots, individuals (17 humans, 2 macaques and 18 mice; 19 individuals in \textbf{e,f}).}
\label{fig:s_geometry_levels}
\end{figure}

To analyse how neural embeddings separate images and concepts (Supplementary Fig.~\ref{fig:s_geometry_levels}), we use single-trial embeddings from the same 21 recordings and from MTSD, Sens22 and Du25 (126, 4 and 5 recordings from the 9, 4 and 5 mice included in pretraining). NeuroPlato embeddings come from the two pretraining runs without fine-tuning, and all values are averaged over the two runs. Ridge regression maps single trials to image embeddings from NeuroPlato's image encoder or from OpenCLIP ViT-H/14~\cite{cherti2023openclip}, using the 1,024 principal components described above for humans and macaques and the standardized unit responses of the mouse ridge baseline (Supplementary Sec.~\ref{sec:si_mouse_dec}) for mice, with penalties selected on 5\% of training images. For this figure, the ridge baselines for humans and macaques are fitted without any image of the 372 test concepts held out of pretraining. All embeddings are scaled to unit length. Following a prototype read-out for few-shot learning~\cite{sorscher2022neural}, a class is represented by the mean of its example embeddings and a test embedding is assigned to the nearer of two class means. At the image level, classes are test images with at least eight trials, and both examples and tests are single trials. We average the error over all pairs of images and all choices of one example trial per image. For THINGS-EEG2, we repeat this analysis with 1,720 images of 172 held-out test concepts that served neither as training nor as test images (four trials each), separately for pairs of images from the same concept and from different concepts. At the concept level, classes are held-out test concepts, each represented by 10 to 12 such images with one trial per image (172 concepts for THINGS-EEG2, 259 for THINGS-fMRI and 372 for THINGS-MEG and TVSD). Five images per concept serve as examples and the remaining images as tests, and we average over 100 random draws.

The error of this read-out can be predicted from the geometry of the classes~\cite{sorscher2022neural}. For each ordered pair of classes, the signal-to-noise ratio of the read-out depends on four properties defined by Sorscher et al.~\cite{sorscher2022neural}: the squared distance between the two class means relative to the squared radius of a class (signal), the difference between the squared radii of the two classes (bias), the participation ratio of the covariance within a class (dimension) and the alignment of the variation within a class with the direction between the two class means (signal--noise overlap, $\Delta^{\!\top}C\Delta/(\operatorname{tr}C)^2$ for a covariance $C$ within the class and a difference $\Delta$ between the class means). Variation within a class is trial noise at the image level (trial-noise dimension) and differences between images together with trial noise at the concept level (within-concept dimension). We estimate every term without bias from the embeddings of each class, convert the signal-to-noise ratio into an error with the Gaussian tail probability and average over pairs. To attribute the difference in predicted error between a ridge baseline and NeuroPlato, we recompute the prediction for all 16 combinations in which each property comes from one method or the other and report Shapley values. The term for the overlap between the variation of two classes is counted with the dimension. The bias accounts for less than 0.1 percentage points in every comparison and is not shown.

For each recording, the stimulus-related covariance $\Sigma_\mathrm{s}$ is the covariance across test images of trial-averaged embeddings without trial noise, and the between-image dimension is its participation ratio, $(\operatorname{tr}\Sigma_\mathrm{s})^2/\operatorname{tr}\Sigma_\mathrm{s}^2$~\cite{litwinkumar2017optimal}. We estimate both traces without bias from the image means of two disjoint halves of the trials, whose noise is independent, and average over 20 random splits. Each mouse is represented by the mean across its recordings, the two TVSD modalities of a macaque are averaged for tests across individuals, and mice held out from pretraining are excluded.

For Fig.~\ref{fig:mechanism}b,c, we use cross-validated principal component analysis (cvPCA)~\cite{stringer2019high}. We randomly divide the trials of each test image into two halves. Principal axes come from the trial-averaged embeddings of one half, separately for each individual and method. Cumulative signal variance is the covariance across images between the projections of the two halves, summed over the leading axes and divided by $\operatorname{tr}\Sigma_\mathrm{s}$. It measures variance shared between repeated presentations. We mark the number of axes that reach 90\% of this variance, analogous to shared dimensionality, the number of modes that explain 95\% of the shared variance in factor analysis~\cite{williamson2016scaling}. For retrieval, we project the trial-averaged embeddings of the other half and the image embeddings that each method predicts onto the leading axes and rank all test images of the dataset (100--500) by cosine similarity. We exchange the halves, average over ten random splits and average NeuroPlato over two pretraining runs. We test differences across 37 individuals (17 humans, 2 macaques and 18 mice), averaging the MUA and LFP recordings of each macaque. NeuroPlato has lower error than Ridge (NeuroPlato) with five, ten and twenty dimensions (all $P\leq1.4\times10^{-5}$).

For Supplementary Fig.~\ref{fig:s_geometry_levels}h,i, we instead fit the principal axes to trial-averaged embeddings of images other than the test images, so that the number of axes is not limited by the number of test images. These are the validation images (1,075--1,788 per recording), together with the images of held-out test concepts described above for THINGS-fMRI (3,648 images in total) and with training images for MTSD and Sens22 (about 2,000 and 3,100 images). Cumulative signal variance on the test images is computed from two halves of the trials as above. For retrieval, we average test embeddings over all trials and centre them on their mean across test images. With these axes, NeuroPlato has lower error than Ridge (NeuroPlato) with ten axes (37.8\% versus 52.7\%, $P=2.5\times10^{-8}$) and with all 1,024 axes (29.0\% versus 47.5\%, $P=2.4\times10^{-7}$).

\textbf{Object dimensions in recorded signals.}
We also decode the 66 dimensions directly from recorded responses (Fig.~\ref{fig:mechanism}e,f). At each time bin, we weight each site's response by its correlation with the dimension across training images. For THINGS-EEG2, each training response averages a random subset of presentations, ranging from one to all (typically four). We compute Pearson's $r$ between the weighted sum and the reference values across test images. For MTSD, we retain cortical units with split-half reliability above 0.1 and fit weights separately by probe and day. For each mouse and area with at least 150 eligible units, we average scores over 50 draws of 150 units.

To estimate peak latency directly from the recordings, we average squared training correlations across sites, subtract the first-bin value and smooth over three bins. We search for the maximum from 40~ms after image onset to 600~ms for EEG and MEG, 200~ms for MUA, 300~ms for LFP and 250~ms for mouse spiking activity. Requiring peaks above the first-bin value retains 59 dimensions for EEG, 61 for MEG, 66 each for MUA and LFP and 34 for mouse spikes. For each dimension, we average macaque area indices (V1, V4 and IT coded as 1, 2 and 3), weighted by squared MUA correlations. We use Spearman's $\rho$ across dimensions to relate this index to peak latency and to compare decoding accuracy between human fMRI and macaque MUA. Because stimulus durations differ, we compare latencies by rank across dimensions retained in both recordings. We fit least-squares lines to accuracy or log latency (Fig.~\ref{fig:mechanism}e,f) with 95\% confidence intervals from 2,000 bootstrap resamples of dimensions.

\begin{figure}[p]
\centering
\includegraphics[width=\linewidth]{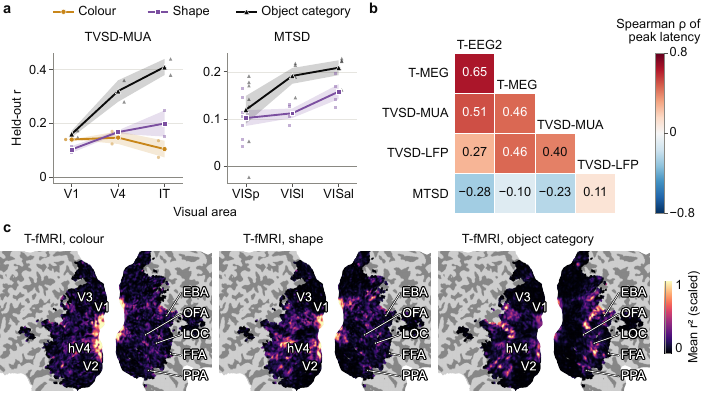}\\[1.5mm]
\includegraphics[width=\linewidth]{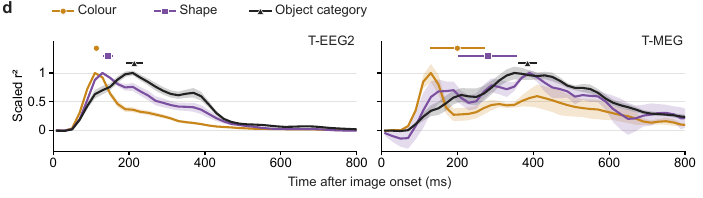}
\caption{\textbf{Colour, shape and object category in neural recordings.}
We group 19 of the 66 object dimensions~\cite{hebart2023thingsdata} by their published names into colour (8), shape (7) and object category (4).
\textbf{a}, Held-out correlations averaged across dimensions within each group. Shading shows the range across two macaques or s.e.m. across mice ($n=7$, 4 and 4 for VISp, VISl and VISal). Small markers show individuals. Colour is omitted for mice, which viewed greyscale images. Category decoding is more accurate in a higher visual area than in VISp in all five mice with paired recordings ($P=0.008$, two-sided paired $t$-test).
\textbf{b}, Each correlation uses all dimensions with peaks exceeding the first-bin value in both recordings. For MTSD and TVSD-MUA, $\rho=-0.23$ ($P=0.19$, $n=34$ dimensions).
\textbf{c}, Chance-corrected mean $r^2$ across dimensions within each group, estimated on training images in one T-fMRI participant and scaled to each map's 99th percentile.
\textbf{d}, Peak-normalized decoding over time (rescaled mean $\pm$ s.e.m.). Markers, mean peak latencies $\pm$ s.e.m.: 114, 144 and 214~ms for colour, shape and object category in T-EEG2 ($n=10$) and 200, 280 and 385~ms in T-MEG ($n=4$). Two-sided paired $t$-tests, T-EEG2, colour--shape $P=0.030$, shape--category $P=0.009$, and T-MEG, colour--category $P=0.033$.}
\label{fig:s_dim_classes}
\end{figure}

Using the published dimension names, we group 19 dimensions into colour (8), shape (7) and object category (4) to compare their time courses and cortical distributions (Supplementary Fig.~\ref{fig:s_dim_classes}c,d). For each group, we map the chance-corrected mean squared training correlation across dimensions at each voxel in one THINGS-fMRI participant. To compare decoding profiles across species, we match 100 test images by THINGS image ID across THINGS-EEG1, THINGS-MEG, THINGS-fMRI, TVSD and MTSD. We average decoding correlations across individuals and compute Spearman's $\rho$ between profiles across the 58 non-colour dimensions. We omit the eight colour dimensions from mouse comparisons because the mice viewed greyscale images.

\textbf{Combining recordings at inference.}
During joint pretraining, we pair recordings by stimulus image in two additional batches per step. For joint decoding, the multimodal transformer processes each recording separately. Two additional cross-modal attention layers with eight heads each then process the tokens of all recordings together. We add the output of an attention probe with four queries to the mean of the individual read-out embeddings. Late fusion encodes each recording separately and averages the unit-normalized embeddings. We evaluate all conditions on the same candidates, restricting the target gallery to test images shared by all inputs (at least 40). Candidate embeddings use the image pooling queries of the target dataset, so exchanging target and auxiliary inputs changes the gallery. We average responses across repetitions before encoding. Standard retrieval in humans and macaques instead encodes trials separately and averages their embeddings. We define gain as the difference in top-1 accuracy between joint decoding and the best single input, in percentage points.

Within a dataset, we pair each target with every other eligible individual. Across human modalities, we pair THINGS-EEG1 targets with THINGS-MEG, and THINGS-MEG and THINGS-fMRI targets with THINGS-EEG1. We combine Alljoined-1.6M and CNeuroMod-THINGS in both directions. In NOD, we match recordings across modalities within participants (19 EEG--MEG, 19 EEG--fMRI and 29 MEG--fMRI pairs). Cross-species comparisons pair THINGS targets with TVSD-LFP from both macaques or MTSD spikes from all ten mice. We also add THINGS-EEG1 to TVSD-LFP targets in a separate analysis. For each mouse, we select the two recordings sharing the most test images with TVSD, breaking ties by recording name. Pretraining includes 126 recordings from nine mice and excludes all 16 from the tenth. Combinations of three or four inputs add another human modality and macaque LFP, with or without mouse spikes. We average across the two recordings per mouse where applicable, then across auxiliary individuals and finally across targets.

The two-input analysis covers 360 combinations of a target recording and an auxiliary dataset (Fig.~\ref{fig:mechanism}g). The auxiliary data come from another individual in the same modality (66 combinations), another human modality (200), macaque LFP (47) or mouse spikes (47). We average gains and accuracy differences between single inputs (auxiliary minus target) across auxiliary individuals and two training seeds. We compute Spearman's correlation between gain and the absolute accuracy difference, resampling the 95 target participants 5,000 times ($\rho=-0.41$, 95\% confidence interval $-0.51$ to $-0.31$). Within human modality pairs, $\rho=-0.07$. The selected comparisons in Fig.~\ref{fig:mechanism}h use 100 or 200 shared test images.

A fifth group comprises 94 combinations of three or four inputs, bringing the total to 454. We average gains per target participant within each group and estimate 95\% confidence intervals from 5,000 bootstrap samples of participants. Mean gains are 5.8 percentage points for another individual ($n=66$), 4.2 for another human modality ($n=95$), $-5.0$ for macaque LFP ($n=47$), $-2.7$ for mouse spikes ($n=47$) and $-1.1$ for three or four inputs ($n=47$). We use two-sided one-sample $t$-tests for mean gain and sign tests for its direction, applying Holm correction across the five groups separately for each test. For mouse spikes, the adjusted $P$ values across target participants are $4.7\times10^{-4}$ and $0.003$, respectively. We also test gains across the ten mice using two-sided one-sample $t$-tests, separately for each human target dataset ($P=0.23$, $0.003$ and $0.55$ for THINGS-EEG1, THINGS-MEG and THINGS-fMRI) and after pooling human targets ($P=0.30$).

\textbf{Receptive fields.}
We decompose each site's linear encoding prediction by image layer (8, 11, 16 and 24) and spatial position. At each position, we sum the four layers' contributions to prediction variance across probe images and normalize across the 64 positions to obtain weights $w_j$ with $\sum_j w_j=1$. For map coordinates $\boldsymbol{\xi}_j$, the field centre is $\sum_j w_j\boldsymbol{\xi}_j$ and field size is the effective number of positions, $(\sum_j w_j^2)^{-1}$. We compare median field sizes across areas within individuals, retaining voxels with test $r>0.2$ and electrodes or units with test $r>0.3$. Broad fields shift estimated centres towards the image centre. We therefore compare predicted and measured population receptive-field centres~\cite{dumoulin2008prf} by Pearson correlation separately for horizontal and vertical coordinates. We use 465 V1--V3 voxels in the first THINGS-fMRI participant with test $r>0.2$, measured eccentricity below $6^\circ$ and population receptive-field $R^2$ above the V1--V3 median.

\textbf{Category selectivity and principal components.}
Using features from layers 8, 11, 16 and 24, we predict responses to 22,470 images from THINGS-EEG2, THINGS-MEG and TVSD and average predictions within each of 1,854 THINGS concepts~\cite{hebart2019things}. For each voxel, we compute the $t$-statistic comparing predicted responses to concepts in one category with those to all other concepts. We average these statistics over voxels with test $r>0.2$ in each region. We use the regions defined for three THINGS-fMRI participants, all eight NSD participants and the four LAION-fMRI participants included in pretraining. THINGS-fMRI labels OPA as the transverse occipital sulcus and LAION-fMRI labels RSC as the medial place area. We correlate participants' region-by-category matrices over the eight regions shared across datasets. Mean correlations are 0.90 within and 0.81 between datasets (two-sided permutation of dataset labels across participants, $P=1.5\times10^{-4}$). Between-dataset correlations exceed those obtained by shuffling regions ($P=0.001$, 1,000 permutations). Some images also contributed to fitting the THINGS-fMRI read-outs. Restricting the analysis to the 1,134 concepts absent from THINGS-fMRI yields similar correlations between dataset means (0.79--0.94). Across regions and categories, predicted and measured selectivity for the 100 THINGS-fMRI test images correlate at $r=0.89$, 0.90 and 0.77 in the three participants.

For Fig.~\ref{fig:mechanism}j--l, we predict the response of every site with test $r>0.2$ to every image. The analysis includes 174,087 voxels from eight NSD participants, 1,874 TVSD electrodes from two macaques and 5,771 MTSD units from ten mice. NSD and TVSD predictions cover the 22,470 images, and MTSD predictions cover the 22,348 greyscale images presented to the mice. MTSD read-outs are fitted separately for each training image block. Macaque and mouse predictions for training images use exact leave-one-out ridge estimates. We centre each site's predictions across images, scale each individual's matrix to equal total variance and apply principal component analysis to the concatenated image-by-site matrix. The first component is oriented towards higher edge energy. Images are ranked by component score, and the five highest- and five lowest-scoring images are shown. Edge energy is the mean luminance-gradient magnitude at $128\times128$ pixels, and we correlate it with component scores across 3,000 randomly sampled images per species. AUCs for the second component compare images from eight concepts depicting people with all other images. The first component computed separately for each individual correlates with the pooled one at $|r|\geq0.94$ in every NSD participant and $|r|\geq0.99$ in both macaques, but at 0.08--0.94 (median 0.83) across mice. For this component, AUCs separating food from people and other animals are 0.93--0.98 across NSD participants.

To compare object preferences across recordings, we standardize each site's predictions across concepts and average across electrodes in each macaque area or voxels in each region of the first NSD participant. We average macaque profiles across both animals. At each time point, we compute the root mean square across occipital and parieto-occipital EEG electrodes or occipital MEG sensors, standardize across concepts and average across participants (10 EEG and 4 MEG). We rank concepts by their mean response at 60--110~ms and compute Pearson correlations at each time point with the profiles of macaque V1 and IT. Photographs omit concepts depicting people.

\textbf{Denoising.}
For each test image, we draw $n$ trials from the first half of the repetitions and use the second half as a reference. We repeat the sampling 20 times for each $n$. The detokenizer reconstructs responses from the mean neural embedding without the stimulus image. Across test images, we correlate the reference mean with the recorded mean, the reconstruction and the image-only prediction. We take the median across sites and time bins with Spearman--Brown-corrected split-half reliability above 0.2 in the reference trials, then average over draws and individuals. For MEG, we compare recorded and reconstructed correlations at each $n$ using two-sided paired $t$-tests across participants. For each individual, we linearly interpolate the correlation curve for recorded trials to estimate how many trials must be averaged to match a single reconstructed trial. Median equivalents are eight trials for EEG (range 6--12, $n=10$), four for MEG (2 to more than 6, $n=4$) and six for fMRI (5 to more than 6, $n=3$). The two macaques require two and four MUA trials. In one MEG and one fMRI participant, the mean of all six available input trials falls short of the single-trial reconstruction.

\textbf{Stimulus optimization.}
We parameterize images in the Fourier domain~\cite{olah2017feature} and initialize them with random spectra. With model weights fixed, we optimize each image for 400 steps using four random views per step to maximize the response predicted by kernel ridge read-outs fitted to training images using layers 8, 11, 16 and 24. The nine targets comprise V1, V4 and IT across two macaques, V1, FFA and PPA in the first NSD participant and VISp, VISl and VISal in MTSD. For MTSD, we retain units with split-half reliability above 0.1 and optimize greyscale images, applying a Gaussian low-pass filter ($\sigma=16$ cycles per image) at each step. We divide each site's prediction by its standard deviation across the 1,854 concepts and average across sites within a region. For macaques and mice, we standardize regional means within each animal or training image block, respectively, before averaging across animals or blocks. We express predictions in standard deviations above the target's mean predicted response to the 22,470 natural images.

\sisection{Statistics}{sec:si_stats}
Group-level $t$-tests are two-sided and require at least three analysis units. Unless otherwise specified, the unit is the individual, or the recording session for mouse encoding. We use paired tests for comparisons within individuals or sessions and one-sample tests against chance or zero gain. The mouse category analysis uses five mice with paired observations. We use Wilcoxon signed-rank tests for spatial attribution across individuals, decoder transfer across 18 target recordings, trends in consistency across probes or mice, video identification across mice, image reconstruction and comparisons with ridge regression to image-model features across 18 mice (uncorrected), and comparisons of embedding geometry with ridge baselines across individuals (Fig.~\ref{fig:mechanism}c and Supplementary Fig.~\ref{fig:s_geometry_levels}, uncorrected). Sign tests assess the direction of joint-decoding gains. We apply Holm correction~\cite{holm1979simple} within each panel unless a different comparison family is specified. For cortical maps, we test for positive correlations using one-sided $t$-tests and control the false discovery rate at 0.05 across each participant's voxels using the Benjamini--Hochberg procedure~\cite{benjamini1995fdr}. Error bars indicate the s.e.m.\ across individuals unless stated otherwise. We average the main retrieval scores over two training seeds for individuals included in pretraining and for independent held-out cohorts. Unless otherwise specified, we use one run per cross-validation fold, one per dataset and candidate configuration for each baseline and one for other analyses.

\begin{figure}[p]
\centering
\includegraphics[width=0.93\linewidth]{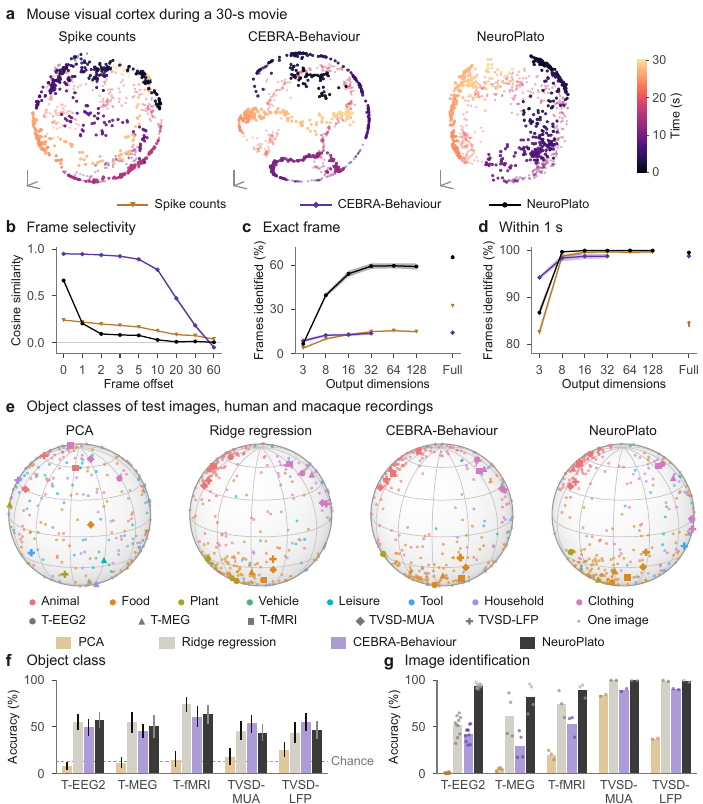}
\caption{\textbf{Geometry of neural embeddings for movies and still images.}
\textbf{a}, Three-dimensional output for mouse visual cortex (VISp, 1,000 units) during Natural Movie~1, for display. Dots, test frames (faded on the far side).
\textbf{b}, Cosine similarity between the neural embedding of each test frame and the mean training embedding of the frame at the given offset (one frame, 33~ms). A steep drop means neighbouring frames are distinguishable.
\textbf{c,d}, Frames identified exactly (\textbf{c}, chance 0.1\%) or within 1~s (\textbf{d}, chance 6.7\%) by nearest training response after linear reduction as in \textbf{a}. Full, no reduction. The CEBRA-Behaviour curve ends at its smallest embedding. Shading and error bars, s.e.m.\ across five draws (\textbf{b--d}).
\textbf{e}, Test images on three class axes fitted to training images, scaled to unit length and shown from the same side. Large markers, class means in one dataset. Vehicles, leisure objects, tools and household objects lie mainly on the far side.
\textbf{f}, Balanced accuracy for eight object classes with class axes from the other datasets (error bars, 95\% bootstrap intervals over images). Mean accuracy, 52.5\% (NeuroPlato) and 54.9\% (ridge regression).
\textbf{g}, Top-1 identification among 200 (T-EEG2, T-MEG) or 100 test images. Bars, means; dots, individuals. NeuroPlato exceeds ridge regression in all 17 humans (T-EEG2, Holm-adjusted $P=4.6\times10^{-7}$, two-sided paired $t$-test).
In \textbf{e--g}, PCA uses neural responses alone, ridge regression is fitted to features from NeuroPlato's image encoder, and CEBRA-Behaviour and NeuroPlato are trained contrastively with them. In \textbf{g}, PCA and CEBRA-Behaviour also use a ridge read-out to these features.}
\label{fig:s_geometry}
\end{figure}

For the $P$ values reported in Results, we compare NeuroPlato with the baseline that has the highest group mean, using paired $t$-tests with Holm correction across datasets. For retrieval, the family comprises THINGS-EEG2, THINGS-MEG and THINGS-fMRI, tested separately for repetition-averaged and single-trial responses (single trials, $P=5.1\times10^{-7}$, $0.087$ and $0.058$). The same datasets form the families for two-way CLIP identification ($P=1.4\times10^{-5}$, $0.013$ and $0.21$) and for conversion with 1,000 adaptation images ($P=1.1\times10^{-4}$, $0.078$ and $0.078$). Encoding comparisons cover five human benchmarks ($P=4.0\times10^{-4}$ for THINGS-EEG2, $0.037$ for THINGS-MEG, $3.0\times10^{-6}$ for NSD-fMRI and $0.25$ each for THINGS-EEG1 and THINGS-fMRI). Gains after adaptation with 1,000 images are tested across four datasets ($P=1.0\times10^{-4}$ for THINGS-EEG2, $2.2\times10^{-4}$ for NSD-fMRI, $0.066$ for THINGS-MEG and $0.079$ for THINGS-fMRI). Conversion from neural signals alone comprises four directions among THINGS-EEG1, THINGS-MEG and THINGS-fMRI. Comparisons with Ridge (OpenCLIP) in the same four directions use the image and source signal ($P=0.025$ for THINGS-MEG to THINGS-fMRI and $0.009$ for the reverse). With all training images, comparisons with Ridge (synthetic) cover THINGS-EEG2 and THINGS-MEG ($P=0.24$ and $0.043$). Comparisons of image identification with ridge regression (Supplementary Fig.~\ref{fig:s_geometry}g) cover THINGS-EEG2, THINGS-MEG and THINGS-fMRI ($P=4.6\times10^{-7}$, $0.056$ and $0.11$). For mouse retrieval, we average recordings within each mouse and correct across Sens23, MTSD and Du25. For two-way identification of mouse image reconstructions using AlexNet layer 5 features, the adjusted values are $P=1.6\times10^{-4}$ for MTSD (nine VISp recordings), $0.008$ for Du25 and $0.057$ for Sens22. Peak-latency tests are uncorrected (in THINGS-MEG, $P=0.28$ for colour versus shape, $0.22$ for shape versus category and $0.033$ for colour versus category). Comparisons of joint decoding with the best single input in Fig.~\ref{fig:mechanism}h are uncorrected ($P=1.7\times10^{-20}$ for pairs of THINGS-EEG1 participants, $0.078$ for THINGS-MEG with THINGS-EEG1, $0.054$ for THINGS-MEG with MTSD and $0.087$ for THINGS-fMRI with THINGS-EEG1), as are tests of correlations and linear fits.

\begin{figure}[p]
\centering
\includegraphics[width=\linewidth]{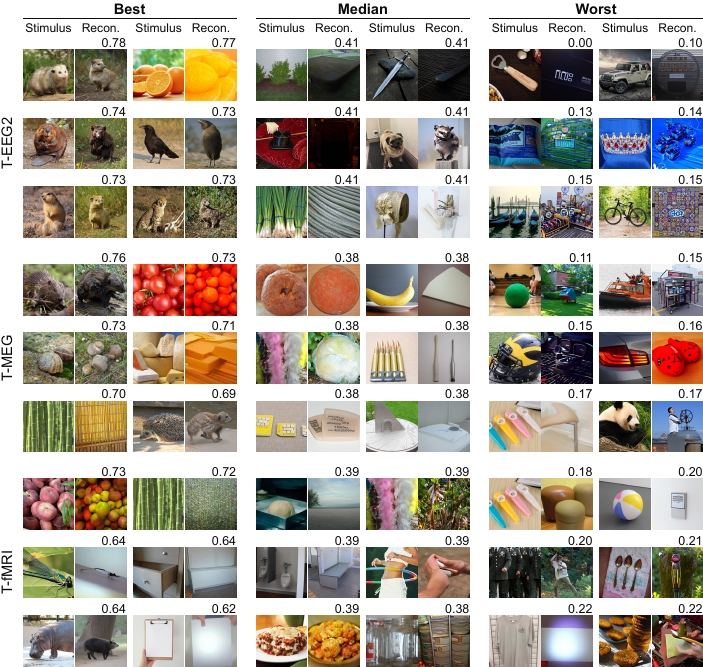}
\caption{\textbf{Best, median and worst reconstructions from human EEG, MEG and fMRI.}
Each pair shows the stimulus (left) and NeuroPlato's reconstruction (Recon., right). Within each dataset, we rank the test reconstructions of all individuals included in training by the cosine similarity between OpenCLIP ViT-H/14 embeddings of the reconstruction and stimulus (numbers). We show the six highest-scoring images, the six closest to the median and the six lowest-scoring images per dataset. Stimuli, THINGS~\cite{hebart2019things}.}
\label{fig:s_recon_human}
\end{figure}

\begin{figure}[p]
\centering
\includegraphics[width=\linewidth]{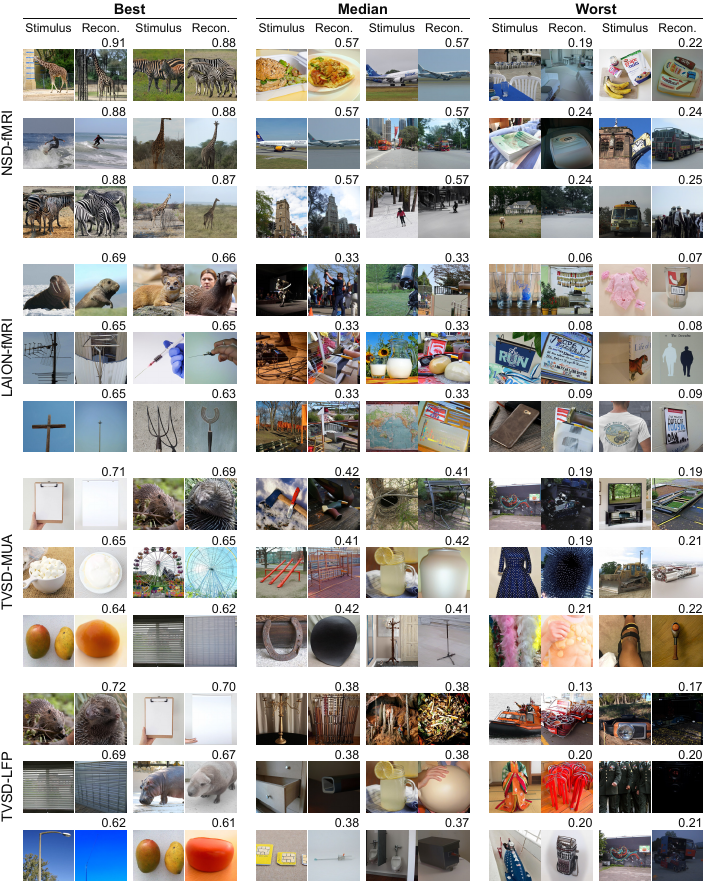}
\caption{\textbf{Best, median and worst reconstructions from fMRI of natural scenes and macaque recordings.}
Layout and ranking as in Supplementary Fig.~\ref{fig:s_recon_human}. Stimuli, NSD~\cite{allen2022nsd}, LAION-fMRI~\cite{zerbe2026laionfmri} and, for TVSD, THINGS~\cite{hebart2019things}.}
\label{fig:s_recon_scenes}
\end{figure}

\begin{figure}[p]
\centering
\includegraphics[width=\linewidth]{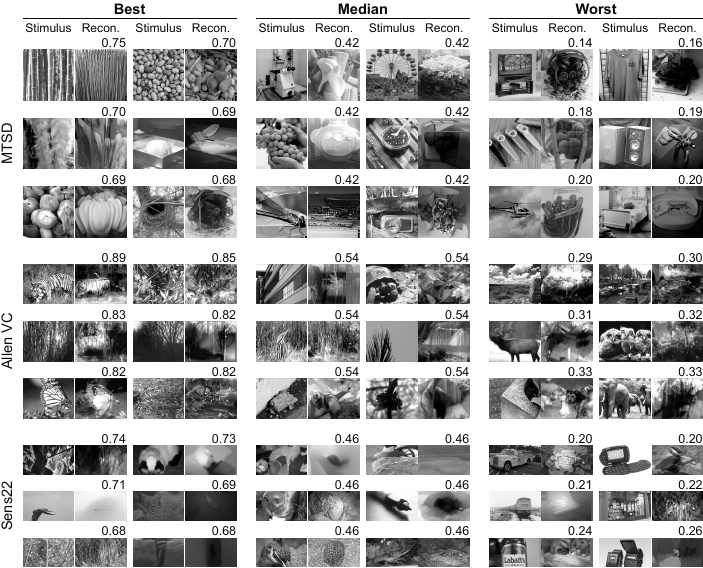}
\caption{\textbf{Best, median and worst reconstructions from mouse visual cortex.}
Layout and ranking as in Supplementary Fig.~\ref{fig:s_recon_human}. MTSD and Allen~VC, spiking activity. Sens22, calcium imaging. Stimuli, THINGS~\cite{hebart2019things} (MTSD), Allen~VC~\cite{siegle2021allen} and Sens22~\cite{willeke2022sensorium}.}
\label{fig:s_recon_mouse}
\end{figure}

\begin{figure}[p]
\centering
\includegraphics[width=\linewidth]{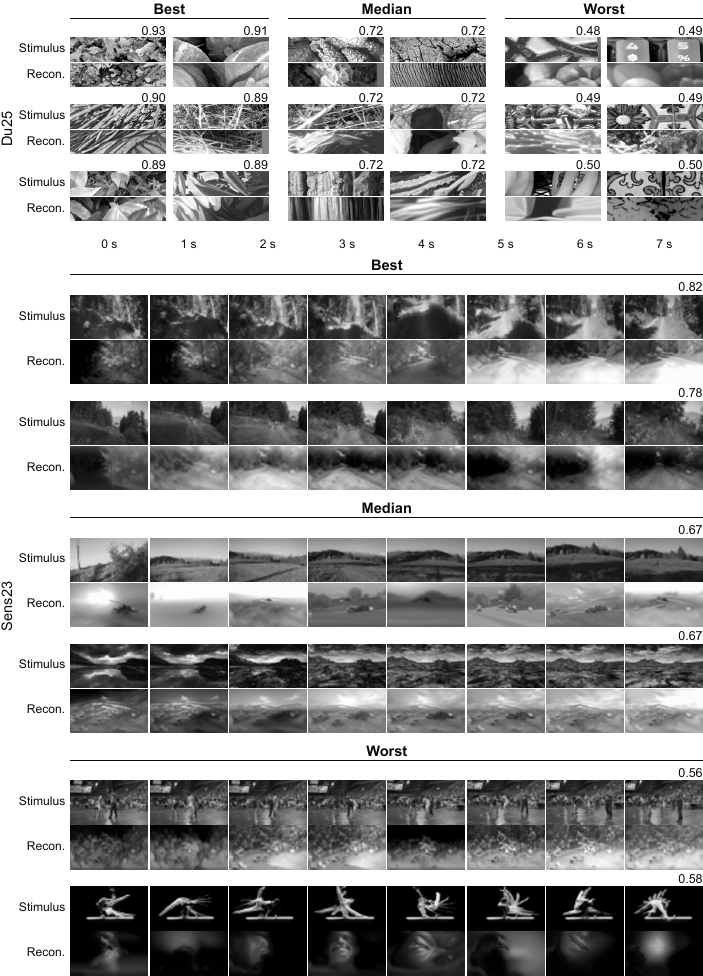}
\caption{\textbf{Best, median and worst reconstructions of wide images and videos.}
Reconstructions from calcium imaging in mouse visual cortex. Each pair shows the stimulus (top) and NeuroPlato's reconstruction (Recon., bottom). Ranking as in Supplementary Fig.~\ref{fig:s_recon_human}. Sens23, eight frames of each 8-s clip at 1-s intervals. Stimuli, Du25~\cite{du2025minimodel} and Sens23~\cite{turishcheva2023sensorium}.}
\label{fig:s_recon_mouse_wide}
\end{figure}

\sisection{Images shown in the figures}{sec:si_images}
Figs.~\ref{fig:decoding}a, \ref{fig:mouse}b and~\ref{fig:mechanism}j--l and Supplementary Figs.~\ref{fig:s_recon_human}, \ref{fig:s_recon_scenes} and~\ref{fig:s_recon_mouse} show the original THINGS images~\cite{hebart2019things}. Elsewhere, public-domain photographs from THINGSplus~\cite{stoinski2024thingsplus} illustrate THINGS object concepts. All reconstructions correspond to the original stimuli. We reproduce photographs from other datasets in accordance with their licences and credit their sources. We blurred two out-of-focus faces in the background of one candidate image.
We manually select examples of rank-1 retrieval (Fig.~\ref{fig:decoding}a) and image and video reconstruction (Fig.~\ref{fig:mouse}b,c). For the encoding examples (Fig.~\ref{fig:encoding}a), we select the participant with the highest median pattern correlation across test images in each of THINGS-EEG2 and THINGS-MEG. We use macaque F for TVSD and the first participant in each of THINGS-fMRI and NSD. For each individual, we show the test image with the highest correlation between predicted and measured responses across retained sites and, where applicable, time bins. For conversion (Fig.~\ref{fig:conversion}a,b), we select the best-predicted test image among concepts with available public-domain photographs. For THINGS-MEG, we show the image ranked 45th of 200, which has close agreement between predicted and measured cortical source estimates, and for MEG-to-fMRI conversion the third-ranked image.
For Supplementary Figs.~\ref{fig:s_recon_human}, \ref{fig:s_recon_scenes}, \ref{fig:s_recon_mouse} and~\ref{fig:s_recon_mouse_wide}, we rank all test reconstructions from individuals included in training (200--12,600 images per dataset) by the cosine similarity between OpenCLIP ViT-H/14 embeddings~\cite{cherti2023openclip} of the reconstruction and its stimulus. We pad mouse stimuli and reconstructions to a square with mid-grey. For Sens23, we rank 48 reconstructions of the clips in Supplementary Table~\ref{tab:s_video} by the mean similarity over 80 frames. We show the six images (or two clips) with the highest, median and lowest scores. Each image or video clip appears once per dataset. We pass over blank or nearly black frames and stimuli with recognizable faces.

\begin{figure}[p]
\centering
\includegraphics[width=\linewidth]{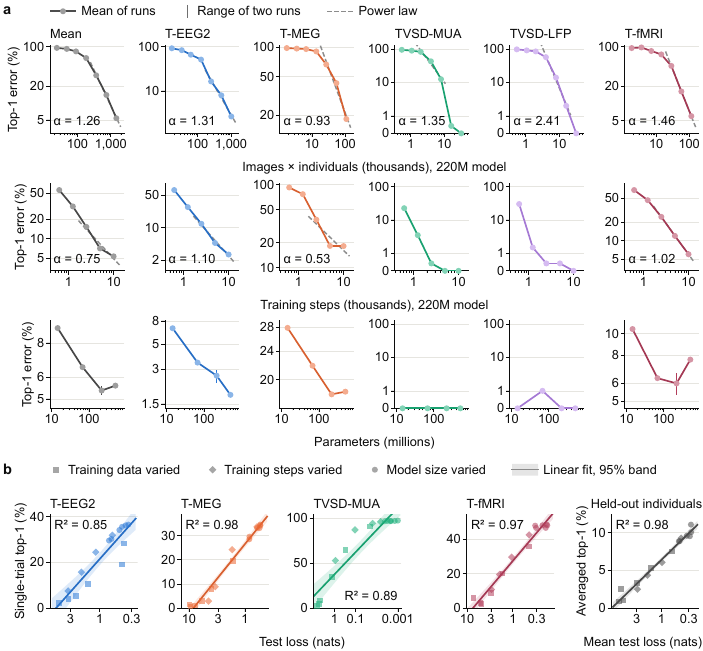}
\caption{\textbf{Scaling of visual retrieval with training data, duration and model size.}
\textbf{a}, Top-1 test error with repetition-averaged embeddings. We vary one factor at a time during joint training across all seven modalities. The mean weights all five benchmarks equally. The data and duration sweeps use the 220.1~M model. Model size increases transformer width and depth together. Parameter counts include the neural tokenizers and transformer, excluding individual-specific fMRI maps and per-neuron calcium embeddings. Vertical bars span two runs where available. Power-law fits ($\alpha$, exponent) for data and duration use the three largest settings with error $\geq1\%$ and are omitted if fewer qualify. Zero errors appear at the lower axis limit.
\textbf{b}, Across 16 training runs of 14 configurations, we regress accuracy on log-transformed test loss (two-sided tests of the slope, $P=3.5\times10^{-7}$, $8.9\times10^{-13}$, $5.4\times10^{-8}$, $5.0\times10^{-12}$ and $9.1\times10^{-13}$, from left to right). Loss is the bidirectional contrastive cross-entropy computed with repetition-averaged embeddings at each model's learned temperature. The rightmost plot relates mean loss across the four benchmarks to repetition-averaged accuracy across 15 held-out individuals from seven datasets.}
\label{fig:ed3}
\end{figure}

\begin{figure}[p]
\centering
\includegraphics[width=\linewidth]{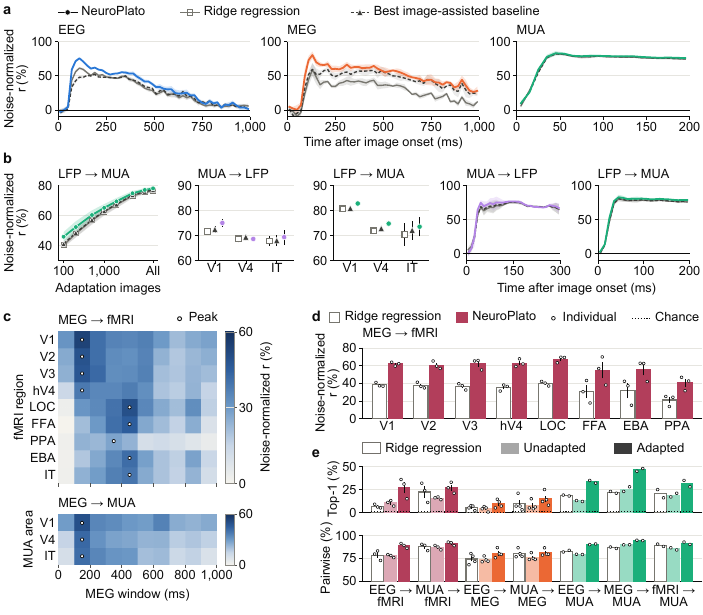}
\caption{\textbf{Neural signal conversion across time and visual cortical areas.}
\textbf{a}, Cross-individual conversion with all training images (mean $\pm$ s.e.m. across 10 EEG or 4 MEG participants, mean and range across 2 macaques). With 1,000 adaptation images (Fig.~\ref{fig:conversion}d), NeuroPlato (full) outperforms the best baseline in all 10 EEG and 4 MEG participants (two-sided paired $t$-tests, Holm-adjusted $P=1.1\times10^{-4}$ and $0.078$).
\textbf{b}, LFP-to-MUA conversion in held-out macaques (left) and bidirectional conversion within macaques (remaining plots). Source embeddings and target responses use the first and last 15 repetitions, respectively. Error bars and bands span both macaques. In \textbf{a,b}, NeuroPlato denotes NeuroPlato (full) in Fig.~\ref{fig:conversion}, and only ridge regression uses the source signal alone.
\textbf{c}, Conversion from successive 100-ms MEG windows. Dots mark peaks of regional scores averaged across three participants or two macaques. The 100--200-ms window best predicts V1--V3 in all three participants and human V4 (hV4) in two. The 400--500-ms window best predicts LOC and EBA in all three and FFA and IT in two.
\textbf{d}, MEG-to-fMRI conversion after adaptation. Scores in \textbf{c,d} are medians across reliable sites within each region and individual.
\textbf{e}, Image identification in individuals included in pretraining. Top-1 identification uses 100 candidates (200 for EEG-to-MEG). Ridge regression and adapted NeuroPlato use identical paired training images.
Panels \textbf{c--e} use neural signals alone at inference. In \textbf{d,e}, dots denote individuals and error bars show the s.e.m. for $n\geq3$.}
\label{fig:s_conv}
\end{figure}

\begin{figure}[p]
\centering
\includegraphics[width=\linewidth]{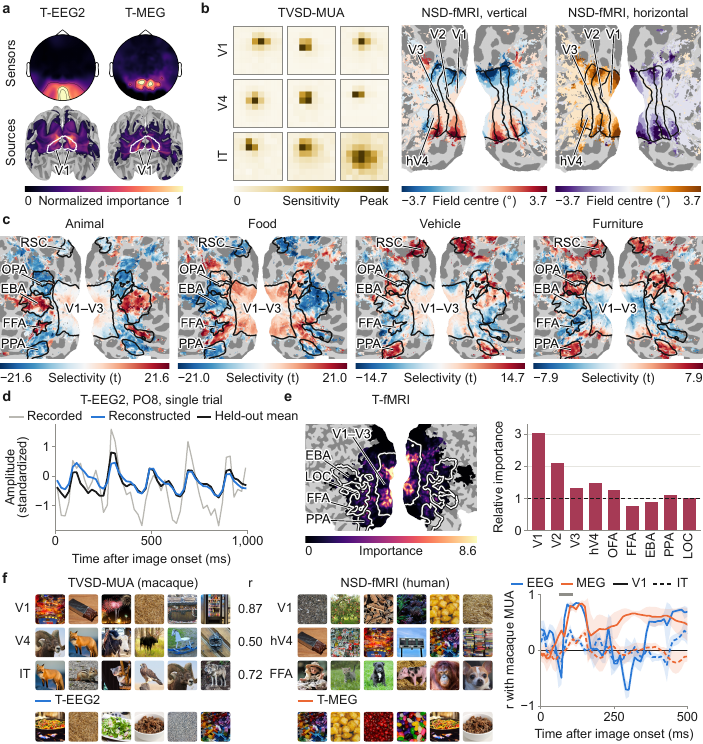}
\caption{\textbf{Sensor and cortical attribution, receptive fields and object preferences across recordings.}
\textbf{a}, Absolute attribution averaged over time and test images in one participant per modality. Cortical sources are estimated on a template brain. In all 10 EEG and 4 MEG participants, attribution peaks in occipital cortex, where the mean is 2.7--4.3 times the cortical mean. It exceeds all 20 estimates from randomly permuted sensor positions in 13 participants and 19 of 20 in the remaining EEG participant.
\textbf{b}, Peak-normalized receptive fields of nine electrodes in one macaque and model-derived field centres in one NSD participant (positive, upper and right visual field). In one T-fMRI participant, model-derived centres correlate with measured population receptive-field centres across 465 V1--V3 voxels (Pearson's $r=0.93$ horizontally and $0.95$ vertically).
\textbf{c}, In the NSD participant shown in \textbf{b}, $t$-statistics compare predicted responses to concepts in each category with those to all other concepts.
\textbf{d}, Single-trial reconstruction without the stimulus image, compared with the mean of held-out repetitions.
\textbf{e}, Mean regional attribution relative to the mean across all voxels in one T-fMRI participant.
\textbf{f}, Concepts eliciting the highest predicted responses (60--110~ms for EEG and MEG). Pearson's $r$ compares paired MUA and fMRI response profiles across concepts. Right, correlations of EEG and MEG profiles with macaque V1 and IT over time (grey bar, 60--110~ms, shading, jackknife standard errors across participants). OFA, occipital face area. Public-domain photographs from THINGSplus~\cite{stoinski2024thingsplus} illustrate the concepts.}
\label{fig:ed1}
\end{figure}

\begin{figure}[p]
\centering
\includegraphics[width=\linewidth]{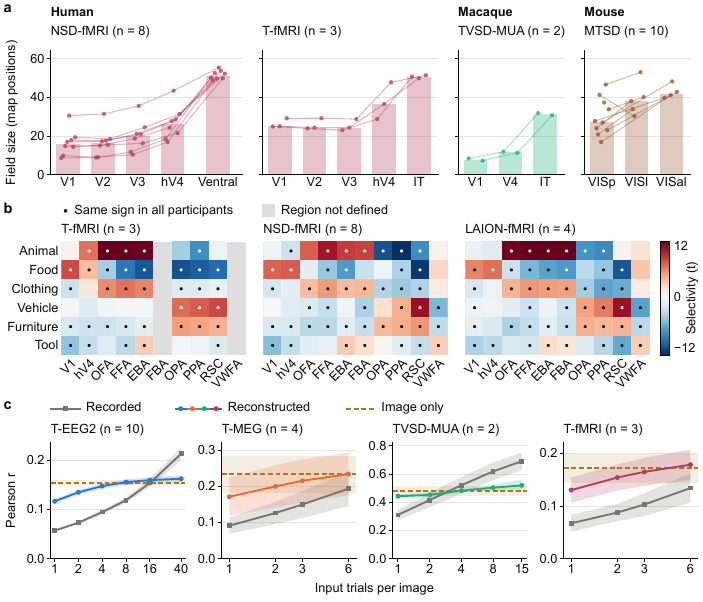}
\caption{\textbf{Receptive fields, category selectivity and neural denoising.}
\textbf{a}, Receptive-field size is the effective number of positions in the $8\times8$ feature map. Dots, individual medians across voxels (test $r>0.2$), electrodes or units (test $r>0.3$). Bars, group medians. Fields are larger in higher than in primary visual areas in all 11 humans, both macaques and 8 of 9 mice with paired recordings.
\textbf{b}, Regional $t$-statistics compare predicted responses to concepts in each category with those to all other concepts. Across 15 participants, the model predicts preferences for animals in face- and body-selective regions in 56 of 57 comparisons and for vehicles and furniture in place-selective regions in 89 of 90. Selectivity matrices correlate more strongly within than between datasets ($r=0.90$ versus $0.81$, two-sided permutation test, $P=1.5\times10^{-4}$). Between-dataset correlations exceed those with shuffled regions (permutation test, $P=0.001$). FBA, fusiform body area. VWFA, visual word form area. Ventral, ventral visual stream.
\textbf{c}, We correlate the mean of $n$ trials from the first half of repetitions (20 draws) with the second-half mean across images. Reconstructions do not use the stimulus image. Scores are median correlations across sites with split-half reliability above 0.2, averaged over draws and individuals (shading, s.e.m. or range for macaques). Dashed lines, prediction from the image alone. Matching one reconstructed trial requires a median of 8 recorded EEG, 4 MEG and 6 fMRI trials, and 2 and 4 MUA trials in the two macaques. In all four MEG participants, reconstructed responses score higher at every $n$ (two-sided paired $t$-tests, all $P>0.05$).}
\label{fig:s_mech_stats}
\end{figure}

\clearpage

\begingroup

\renewcommand{\tablecaptionfont}{\normalfont\fontsize{9}{11.2}\selectfont}
\setlength{\belowcaptionskip}{7pt}
\setlength{\heavyrulewidth}{0.75pt}
\setlength{\lightrulewidth}{0.4pt}
\setlength{\cmidrulewidth}{0.35pt}

\newcommand{\NPsd}[2]{%
  \makebox[2.05em][r]{#1}\,$\pm$\,\makebox[2.05em][l]{#2}}

\makeatletter
\setlength{\@fptop}{0pt plus 0.6fil}
\setlength{\@fpsep}{19pt plus 1fil}
\setlength{\@fpbot}{0pt plus 0.8fil}
\makeatother

\begin{table}[p]
\centering
\caption{\textbf{Datasets used for joint pretraining and evaluation.}
The upper panel follows the main training split and excludes four NSD participants (3, 4, 6 and 8) used only for evaluation. Training counts exclude validation images and, except for NSD and AVS, images from held-out concepts. Parentheses give the short names used in figures and tables, where Alljoined-1.6M and CNeuroMod-THINGS also appear as Alljoined and CNeuroMod. Sensor counts are maxima per individual, with both macaques listed for TVSD. MTSD sensor and image counts are per recording. THINGS-EEG2 contributes two batches per step from the same epochs. TVSD provides MUA and LFP from the same electrodes. The lower panel reports total unit counts per mouse dataset.}
\label{tab:s_datasets}

\fontsize{7.5}{9.2}\selectfont
\setlength{\tabcolsep}{0pt}
\renewcommand{\arraystretch}{1.0}

\begin{tabular}{@{}w{l}{32.5mm}w{r}{13mm}w{r}{15.5mm}w{r}{20mm}w{r}{20.5mm}w{r}{17.5mm}@{}}
\toprule
\textbf{Pretraining} & \multicolumn{2}{c}{\textbf{Individuals}} & & \multicolumn{2}{c@{}}{\textbf{Images per individual}} \\
\cmidrule(lr){2-3}
\cmidrule(l){5-6}
\textbf{Dataset} & \textbf{Training} & \textbf{Held out} & \textbf{Sensors} & \textbf{Training} & \textbf{Test} \\
\midrule
\multicolumn{6}{@{}l}{\textit{Human EEG}} \\
\hspace*{1.5mm}THINGS-EEG2 (T-EEG2) & 10 & -- & 63 & 13,330 & 200 \\
\hspace*{1.5mm}Alljoined-1.6M & 16 & 4 & 32 & 13,330 & 200 \\
\hspace*{1.5mm}THINGS-EEG1 (T-EEG1) & 40 & 6 & 64 & 15,760--15,789 & 200 \\
\addlinespace[2.5pt]
\multicolumn{6}{@{}l}{\textit{Human MEG}} \\
\hspace*{1.5mm}THINGS-MEG (T-MEG) & 4 & -- & 271 & 15,996 & 200 \\
\hspace*{1.5mm}AVS & 4 & 1 & 306 & 2,701--2,785 & 964--994 \\
\addlinespace[2.5pt]
\multicolumn{6}{@{}l}{\textit{Human fMRI}} \\
\hspace*{1.5mm}THINGS-fMRI (T-fMRI) & 3 & -- & 18,155 & 4,992 & 100 \\
\hspace*{1.5mm}NSD (NSD-fMRI) & 4 & -- & 15,724 & 8,700 & 1,000 \\
\hspace*{1.5mm}CNeuroMod-THINGS & 3 & 1 & 6,509 & 2,496 & 1,379--1,554 \\
\hspace*{1.5mm}LAION-fMRI & 4 & 1 & 15,000 & 3,216--3,239 & 881 \\
\hspace*{1.5mm}BOLD5000 & 3 & 1 & 15,000 & 2,099 & 96--103 \\
\hspace*{1.5mm}CSD & 5 & 1 & 11,512 & 1,003--1,050 & 543--549 \\
\addlinespace[2.5pt]
\multicolumn{6}{@{}l}{\textit{Human EEG, MEG and fMRI}} \\
\hspace*{1.5mm}NOD & 30 & -- & 62/273/8,718 & 618--2,472 & 103--412 \\
\addlinespace[2.5pt]
\multicolumn{6}{@{}l}{\textit{Macaque MUA and LFP}} \\
\hspace*{1.5mm}TVSD & 2 & -- & 1,024/960 & 15,996 & 100 \\
\addlinespace[2.5pt]
\multicolumn{6}{@{}l}{\textit{Mouse spikes}} \\
\hspace*{1.5mm}MTSD & 9 & 1 & 513 & 1,748--1,999 & 100 \\
\addlinespace[2.5pt]
\multicolumn{6}{@{}l}{\textit{Mouse calcium imaging}} \\
\hspace*{1.5mm}Sensorium 2022 (Sens22) & 4 & 1 & 8,372 & 2,671--2,822 & 100 \\
\hspace*{1.5mm}Du et al.\ (Du25) & 5 & 1 & 6,636 & 18,922--25,297 & 500 \\
\midrule
\textbf{Total} & \textbf{146} & \textbf{18} & & & \\
\bottomrule
\end{tabular}

\vspace{9pt}
\begin{tabular}{@{}w{l}{35.5mm}w{r}{13mm}w{r}{15mm}w{r}{15mm}w{r}{19.5mm}w{r}{21mm}@{}}
\toprule
\textbf{Mouse decoding} & \multicolumn{3}{c}{\textbf{Mice}} & & \\
\cmidrule(lr){2-4}
\textbf{Dataset} & \textbf{Total} & \textbf{Training} & \textbf{Held out} & \textbf{Units} & \textbf{Candidates} \\
\midrule
\multicolumn{6}{@{}l}{\textit{Spikes}} \\
\hspace*{1.5mm}MTSD & 10 & 9 & 1 & 14,998 & 100 \\
\hspace*{1.5mm}Allen Visual Coding (Allen~VC) & 32 & 24 & 8 & 10,651 & 19--20 \\
\addlinespace[2.5pt]
\multicolumn{6}{@{}l}{\textit{Calcium imaging}} \\
\hspace*{1.5mm}Sensorium 2022 (Sens22) & 5 & 4 & 1 & 39,255 & 100 \\
\hspace*{1.5mm}Du et al.\ (Du25) & 6 & 5 & 1 & 29,608 & 500 \\
\hspace*{1.5mm}Sensorium 2023 (Sens23) & 10 & 8 & 2 & 78,853 & 48--312 \\
\midrule
\textbf{Total} & \textbf{63} & \textbf{50} & \textbf{13} & \textbf{173,365} & \\
\bottomrule
\end{tabular}
\end{table}

\clearpage

\begin{table}[p]
\centering
\caption{\textbf{Training configurations for visual decoding baselines.}
All baselines use NeuroPlato's image splits and concept exclusions. The shared protocol uses 4,000 steps, batches of 512, a learning rate of $3\times10^{-4}$ and contrastive targets from layer 11 of the image encoder. Supplementary Table~\ref{tab:s_ubm} covers UBM. Validation retrieval determines CBraMod and LaBraM initialization and the MindEye2 learning rate. On T-EEG2, it favours 12,000 steps for ATM and pretrained CBraMod. The Runs row gives the maximum number of configurations tested per dataset, excluding cross-validation folds. MindEye2 and UBP denote the retrained brain module and projector, respectively.}
\label{tab:s_baselines}

\fontsize{8}{11}\selectfont
\setlength{\tabcolsep}{1.6pt}
\renewcommand{\arraystretch}{1.1}

\begin{tabular*}{\linewidth}{@{\extracolsep{\fill}}l*{7}{c}@{}}
\toprule
 & \shortstack{\textbf{NICE}\\\cite{song2024nice}} & \shortstack{\textbf{ATM}\\\cite{li2024atm}} & \shortstack{\textbf{UBP}\\\cite{wu2025ubp}} & \shortstack{\textbf{EEGNet}\\\cite{lawhern2018eegnet}} & \shortstack{\textbf{CBraMod}\\\cite{wang2025cbramod}} & \shortstack{\textbf{LaBraM}\\\cite{jiang2024labram}} & \shortstack{\textbf{MindEye2}\\\cite{scotti2024mindeye2}} \\
\midrule
Initialization & Random & Random & Random & Random & \shortstack{Random or\\pretrained} & \shortstack{Random or\\pretrained} & Random \\
Runs & 1 & 2 & 1 & 1 & 3 & 2 & 2 \\
\midrule
T-EEG2 & $\bullet$ & $\bullet$ & $\bullet$ & $\bullet$ & $\bullet$ & $\bullet$ &  \\
T-EEG1 & $\bullet$ &  & $\bullet$ &  &  &  &  \\
Alljoined & $\bullet$ &  & $\bullet$ &  &  &  &  \\
T-MEG & $\bullet$ & $\bullet$ & $\bullet$ & $\bullet$ & $\bullet$ & $\bullet$ &  \\
AVS & $\bullet$ & $\bullet$ & $\bullet$ &  &  &  &  \\
TVSD-MUA & $\bullet$ & $\bullet$ & $\bullet$ & $\bullet$ & $\bullet$ & $\bullet$ &  \\
TVSD-LFP & $\bullet$ & $\bullet$ & $\bullet$ & $\bullet$ & $\bullet$ & $\bullet$ &  \\
T-fMRI &  &  & $\bullet$ &  &  &  & $\bullet$ \\
NSD-fMRI &  &  & $\bullet$ &  &  &  & $\bullet$ \\
LAION-fMRI &  &  & $\bullet$ &  &  &  & $\bullet$ \\
CSD &  &  & $\bullet$ &  &  &  & $\bullet$ \\
CNeuroMod &  &  & $\bullet$ &  &  &  & $\bullet$ \\
BOLD5000 &  &  & $\bullet$ &  &  &  & $\bullet$ \\
\bottomrule
\end{tabular*}
\end{table}

\begin{table}[p]
\centering
\caption{\textbf{Universal Brain Model under two training protocols.}
Top-1 retrieval accuracy (\%) uses 200 candidates for T-EEG2 and T-MEG and 100 for TVSD. Avg.\ denotes repetition-averaged embeddings. Both protocols start from UBM Base~\cite{banville2026universal}. In NeuralBench, validation favours unfreezing the encoder after three epochs on all four benchmarks. The shared protocol (Fig.~\ref{fig:decoding}b) follows Supplementary Table~\ref{tab:s_baselines}. Bold marks the higher fine-tuned score.}
\label{tab:s_ubm}

\fontsize{8}{11}\selectfont
\setlength{\tabcolsep}{2.6pt}
\renewcommand{\arraystretch}{1.2}

\begin{tabular*}{\linewidth}{@{\extracolsep{\fill}}ll*{8}{c}@{}}
\toprule
 & & \multicolumn{2}{c}{\textbf{T-EEG2}}
 & \multicolumn{2}{c}{\textbf{T-MEG}}
 & \multicolumn{2}{c}{\textbf{TVSD-MUA}}
 & \multicolumn{2}{c@{}}{\textbf{TVSD-LFP}} \\
\cmidrule(lr){3-4}
\cmidrule(lr){5-6}
\cmidrule(lr){7-8}
\cmidrule(l){9-10}
\textbf{Protocol} & \textbf{Encoder}
& Avg. & 1 trial & Avg. & 1 trial
& Avg. & 1 trial & Avg. & 1 trial \\
\midrule
NeuralBench & Frozen
& 20.2 & 6.1 & 18.8 & 7.8
& 31.5 & 16.9 & 54.0 & 26.0 \\
NeuralBench & Fine-tuned
& 53.8 & \textbf{16.6} & 32.9 & 12.9
& 42.0 & 26.3 & 68.5 & 41.7 \\
Shared & Fine-tuned
& \textbf{76.4} & 13.8 & \textbf{54.1} & \textbf{19.0}
& \textbf{96.5} & \textbf{71.0} & \textbf{98.0} & \textbf{74.0} \\
\bottomrule
\end{tabular*}
\end{table}

\clearpage

\begin{table}[p]
\centering
\caption{\textbf{Image retrieval across visual decoding methods.}
Mean top-1 accuracy (\%) across individuals for the benchmarks in Fig.~\ref{fig:decoding}b and six further datasets (sample sizes and chance levels in Supplementary Table~\ref{tab:s_newind}). Avg.\ and New, repetition-averaged retrieval in training and held-out individuals, respectively. NSD-fMRI uses 300 candidates for neural-to-image (Image and New) and image-to-neural (Brain) retrieval. MindEye2 and UBP denote the retrained brain module and projector, respectively, and UBM the shared protocol. Two-sided paired $t$-tests compare single-trial accuracy between NeuroPlato and the strongest baseline on T-EEG2, T-MEG and T-fMRI (Holm-adjusted $P=5.1\times10^{-7}$, 0.087 and 0.058). Bold marks the best score.}
\label{tab:s_retr}

\fontsize{8}{10.5}\selectfont
\setlength{\tabcolsep}{0pt}
\renewcommand{\arraystretch}{1.12}

\begin{tabular}{@{}p{17mm}@{}w{c}{7.72mm}@{}w{c}{8.94mm}@{}w{c}{7.72mm}@{}@{\hspace{1.5mm}}w{c}{7.72mm}@{}w{c}{8.94mm}@{}w{c}{7.72mm}@{}@{\hspace{1.5mm}}w{c}{7.72mm}@{}w{c}{8.94mm}@{}w{c}{7.72mm}@{}@{\hspace{1.5mm}}w{c}{7.72mm}@{}w{c}{8.94mm}@{}w{c}{7.72mm}@{}}
\toprule
 & \multicolumn{3}{c@{\hspace{1.5mm}}}{\textbf{T-EEG2}} & \multicolumn{3}{c@{\hspace{1.5mm}}}{\textbf{T-MEG}} & \multicolumn{3}{c@{\hspace{1.5mm}}}{\textbf{TVSD-MUA}} & \multicolumn{3}{c@{}}{\textbf{TVSD-LFP}} \\
\cmidrule(lr){2-4}\cmidrule(lr){5-7}\cmidrule(lr){8-10}\cmidrule(lr){11-13}
\noalign{\vskip-3.5pt}
\textbf{Method} & Avg. & 1 trial & New & Avg. & 1 trial & New & Avg. & 1 trial & New & Avg. & 1 trial & New \\
\midrule
NeuroPlato & \textbf{97.4} & \textbf{35.8} & \textbf{26.2} & \textbf{81.8} & \textbf{34.3} & \textbf{9.5} & \textbf{100} & 97.1 & \textbf{10.5} & \textbf{100} & 90.6 & \textbf{4.5} \\
ATM & 80.8 & 18.9 & 22.8 & 61.4 & 23.8 & 4.5 & \textbf{100} & \textbf{97.5} & 1.0 & 99.0 & 93.1 & 1.5 \\
UBP & 71.2 & 8.4 & 22.9 & 35.9 & 7.5 & 4.5 & \textbf{100} & 86.0 & 2.0 & \textbf{100} & \textbf{94.3} & 2.5 \\
NICE & 46.5 & 7.9 & 20.8 & 37.0 & 10.4 & 5.3 & 99.5 & 94.4 & 2.5 & 99.5 & 86.2 & 3.5 \\
EEGNet & 29.7 & 4.8 & 15.4 & 16.0 & 5.1 & 4.3 & 99.0 & 79.8 & 2.0 & 80.5 & 52.2 & 0.0 \\
CBraMod & 57.3 & 12.1 & 18.1 & 42.6 & 10.8 & 4.5 & \textbf{100} & 95.3 & 2.0 & \textbf{100} & 93.8 & 0.5 \\
LaBraM & 61.0 & 8.4 & 10.9 & 40.9 & 11.2 & 4.9 & 92.5 & 67.5 & 1.0 & 97.0 & 72.7 & 2.5 \\
UBM & 76.4 & 13.8 & 16.8 & 54.1 & 19.0 & 4.3 & 96.5 & 71.0 & 1.0 & 98.0 & 74.0 & 0.5 \\
\bottomrule
\end{tabular}

\vspace{4.5mm}

\begin{tabular}{@{}p{17mm}@{}w{c}{10.2mm}@{}w{c}{12.6mm}@{}w{c}{10.2mm}@{}@{\hspace{1.5mm}}w{c}{10.2mm}@{}w{c}{12.6mm}@{}w{c}{10.2mm}@{}@{\hspace{1.5mm}}w{c}{10.2mm}@{}w{c}{12.6mm}@{}w{c}{10.2mm}@{}}
\toprule
 & \multicolumn{3}{c@{\hspace{1.5mm}}}{\textbf{T-EEG1}} & \multicolumn{3}{c@{\hspace{1.5mm}}}{\textbf{Alljoined}} & \multicolumn{3}{c@{}}{\textbf{AVS}} \\
\cmidrule(lr){2-4}\cmidrule(lr){5-7}\cmidrule(lr){8-10}
\noalign{\vskip-3.5pt}
\textbf{Method} & Avg. & 1 trial & New & Avg. & 1 trial & New & Avg. & 1 trial & New \\
\midrule
NeuroPlato & \textbf{28.1} & \textbf{8.1} & \textbf{9.5} & \textbf{25.5} & \textbf{3.0} & 6.4 & \textbf{2.7} & \textbf{0.8} & \textbf{0.4} \\
ATM & -- & -- & -- & -- & -- & -- & 0.9 & 0.3 & 0.2 \\
UBP & 10.3 & 2.8 & 6.9 & 13.6 & 1.7 & \textbf{7.6} & 0.4 & 0.2 & 0.0 \\
NICE & 9.7 & 2.6 & 6.3 & 13.2 & 2.0 & \textbf{7.6} & 0.6 & 0.2 & 0.3 \\
\bottomrule
\end{tabular}

\vspace{4.5mm}

\begin{tabular}{@{}p{17mm}@{}w{c}{10.45mm}@{}w{c}{12.10mm}@{}w{c}{10.45mm}@{}@{\hspace{1.5mm}}w{c}{11.00mm}@{}w{c}{11.00mm}@{}w{c}{11.00mm}@{}@{\hspace{1.5mm}}w{c}{10.45mm}@{}w{c}{12.10mm}@{}w{c}{10.45mm}@{}}
\toprule
 & \multicolumn{3}{c@{\hspace{1.5mm}}}{\textbf{T-fMRI}} & \multicolumn{3}{c@{\hspace{1.5mm}}}{\textbf{NSD-fMRI}} & \multicolumn{3}{c@{}}{\textbf{LAION-fMRI}} \\
\cmidrule(lr){2-4}\cmidrule(lr){5-7}\cmidrule(lr){8-10}
\noalign{\vskip-3.5pt}
\textbf{Method} & Avg. & 1 trial & New & Image & Brain & New & Avg. & 1 trial & New \\
\midrule
NeuroPlato & \textbf{94.0} & \textbf{48.2} & \textbf{39.7} & 97.4 & \textbf{98.2} & \textbf{35.8} & 93.1 & \textbf{48.5} & \textbf{45.5} \\
UBP & 43.0 & 11.1 & 0.3 & 98.3 & 97.8 & 0.4 & 96.0 & 45.2 & 0.3 \\
MindEye2 & 34.0 & 7.5 & 1.7 & \textbf{98.4} & 98.1 & 0.5 & \textbf{96.5} & 47.9 & 0.2 \\
\bottomrule
\end{tabular}

\vspace{4.5mm}

\begin{tabular}{@{}p{17mm}@{}w{c}{10.45mm}@{}w{c}{12.10mm}@{}w{c}{10.45mm}@{}@{\hspace{1.5mm}}w{c}{10.45mm}@{}w{c}{12.10mm}@{}w{c}{10.45mm}@{}@{\hspace{1.5mm}}w{c}{10.45mm}@{}w{c}{12.10mm}@{}w{c}{10.45mm}@{}}
\toprule
 & \multicolumn{3}{c@{\hspace{1.5mm}}}{\textbf{CSD}} & \multicolumn{3}{c@{\hspace{1.5mm}}}{\textbf{CNeuroMod}} & \multicolumn{3}{c@{}}{\textbf{BOLD5000}} \\
\cmidrule(lr){2-4}\cmidrule(lr){5-7}\cmidrule(lr){8-10}
\noalign{\vskip-3.5pt}
\textbf{Method} & Avg. & 1 trial & New & Avg. & 1 trial & New & Avg. & 1 trial & New \\
\midrule
NeuroPlato & \textbf{2.7} & \textbf{1.7} & \textbf{1.7} & \textbf{38.5} & \textbf{18.9} & \textbf{3.0} & \textbf{43.4} & \textbf{21.0} & \textbf{21.4} \\
UBP & 1.1 & 0.9 & 0.2 & 12.1 & 5.1 & 0.4 & 16.5 & 8.1 & 2.1 \\
MindEye2 & 0.8 & 0.5 & 0.2 & 7.0 & 2.5 & 0.1 & 12.6 & 5.1 & 0.0 \\
\bottomrule
\end{tabular}
\end{table}

\clearpage

\begin{table}[p]
\centering
\caption{\textbf{Image retrieval in training and held-out individuals.}
Neural-to-image retrieval averages across repetitions and uses all test images (300 candidates for NSD-fMRI). The first six rows use fivefold cross-validation and the remaining rows compare distinct cohorts (NOD, training only). Values are means $\pm$ s.d. for $n\geq3$, means with individual scores in parentheses for $n=2$ and individual scores for $n=1$. Chance is the mean of $1/N$ across both cohorts, where $N$ is each individual's candidate count. Two-sided one-sample $t$-tests compare held-out accuracy with chance, with Holm correction across the six datasets with at least three held-out individuals (Supplementary Fig.~\ref{fig:ed_decoding}a,b).}
\label{tab:s_newind}

\fontsize{8}{10}\selectfont
\setlength{\tabcolsep}{2pt}
\renewcommand{\arraystretch}{1.0}

\begin{tabular*}{\linewidth}{@{\extracolsep{\fill}}lcccccc@{}}
\toprule
 & \multicolumn{2}{c}{\textbf{In training}}
 & \multicolumn{2}{c}{\textbf{Held out}}
 & & \\
\cmidrule(lr){2-3}
\cmidrule(lr){4-5}
\textbf{Dataset} & $n$ & \textbf{\shortstack{Top-1\\accuracy (\%)}}
& $n$ & \textbf{\shortstack{Top-1\\accuracy (\%)}}
& \textbf{\shortstack{Chance\\(\%)}} & \textbf{Adjusted} $P$ \\
\midrule
T-EEG2 & 10 & \NPsd{97.4}{1.5} & 10 & \NPsd{26.2}{9.2}
& 0.50 & $<0.001$ \\
T-MEG & 4 & \NPsd{81.8}{14.7} & 4 & \NPsd{9.5}{5.7}
& 0.50 & $>0.05$ \\
TVSD-MUA & 2 & 100.0 (100.0, 100.0) & 2 & 10.5 (12.0, 9.0)
& 1.00 & -- \\
TVSD-LFP & 2 & 100.0 (100.0, 100.0) & 2 & 4.5 (5.0, 4.0)
& 1.00 & -- \\
T-fMRI & 3 & \NPsd{94.0}{6.1} & 3 & \NPsd{39.7}{12.4}
& 1.00 & $>0.05$ \\
NSD-fMRI & 4 & \NPsd{97.4}{1.9} & 4 & \NPsd{35.8}{18.0}
& 0.33 & $>0.05$ \\
\addlinespace[4pt]
LAION-fMRI & 4 & \NPsd{93.1}{4.8} & 1 & 45.5
& 0.11 & -- \\
T-EEG1 & 40 & \NPsd{28.1}{11.6} & 6 & \NPsd{9.5}{6.8}
& 0.50 & $>0.05$ \\
Alljoined & 16 & \NPsd{25.5}{17.3} & 4 & \NPsd{6.4}{7.1}
& 0.50 & $>0.05$ \\
AVS & 4 & \NPsd{2.7}{1.1} & 1 & 0.4
& 0.10 & -- \\
CSD & 5 & \NPsd{2.7}{1.1} & 1 & 1.7
& 0.18 & -- \\
CNeuroMod & 3 & \NPsd{38.5}{22.9} & 1 & 3.0
& 0.066 & -- \\
BOLD5000 & 3 & \NPsd{43.4}{4.9} & 1 & 21.4
& 0.99 & -- \\
NOD-EEG & 19 & \NPsd{5.1}{3.1} & -- & --
& 0.37 & -- \\
NOD-MEG & 30 & \NPsd{5.4}{3.4} & -- & --
& 0.76 & -- \\
NOD-fMRI & 29 & \NPsd{10.5}{5.3} & -- & --
& 0.75 & -- \\
\bottomrule
\end{tabular*}
\end{table}

\clearpage

\begin{table}[p]
\centering
\caption{\textbf{Image reconstruction from human, macaque and mouse recordings.}
Scores are averaged over test images and then across the training cohort. All methods use the same image splits and evaluation procedure within each dataset. Bold marks the best score per metric, including ties. Eff and SwAV denote correlation distances in EfficientNet-B1 and SwAV ResNet-50 feature spaces. Human and macaque baselines use validation-selected conditioners, except that all methods share the same reconstruction heads on NSD-fMRI and use kernel ridge regression on LAION-fMRI. NeuroPlato uses a fixed conditioner on the remaining human and macaque datasets. CLIP identification on T-MEG is higher for NeuroPlato than for ATM ($P=0.013$, $n=4$, two-sided paired $t$-test, Holm-adjusted). Alex5 identification exceeds that of the strongest baseline in all 18 mice (9 MTSD, 4 Sens22, 5 Du25, $P=7.6\times10^{-6}$, two-sided Wilcoxon signed-rank test). MindEye2 and UBP denote the retrained brain module and projector, respectively (published MindEye2 scores in Fig.~\ref{fig:decoding}c). CAE, convolutional autoencoder. Inversion, encoder inversion.}
\label{tab:s_recon}

\fontsize{8}{9.5}\selectfont
\setlength{\tabcolsep}{1.2pt}
\renewcommand{\arraystretch}{0.96}

\begin{tabular*}{\linewidth}{@{\extracolsep{\fill}}l>{\raggedright\arraybackslash}p{55pt}*{8}{c}@{}}
\toprule
 & & \multicolumn{2}{c}{\textbf{Similarity} $\uparrow$}
   & \multicolumn{4}{c}{\shortstack{\textbf{Two-way}\\\textbf{identification (\%)} $\uparrow$}}
   & \multicolumn{2}{c@{}}{\textbf{Distance} $\downarrow$} \\
\cmidrule(lr){3-4}
\cmidrule(lr){5-8}
\cmidrule(l){9-10}
\textbf{Dataset} & \textbf{Method} & \textbf{PixCorr} & \textbf{SSIM}
& \textbf{Alex2} & \textbf{Alex5} & \textbf{Incep} & \textbf{CLIP}
& \textbf{Eff} & \textbf{SwAV} \\
\midrule
T-EEG2 & NeuroPlato & \textbf{0.280} & \textbf{0.430} & \textbf{89.6} & \textbf{93.5} & \textbf{81.6} & \textbf{82.8} & \textbf{0.838} & \textbf{0.517} \\
 & NICE & 0.235 & 0.402 & 83.5 & 89.3 & 76.3 & 76.3 & 0.883 & 0.561 \\
 & ATM & 0.250 & 0.423 & 87.9 & 91.3 & 78.2 & 79.7 & 0.855 & 0.532 \\
 & UBP & 0.137 & 0.376 & 84.7 & 89.7 & 77.1 & 79.7 & 0.871 & 0.552 \\
 & EEGNet & 0.159 & 0.411 & 76.4 & 82.7 & 69.4 & 71.0 & 0.911 & 0.582 \\
 & LaBraM & 0.167 & 0.404 & 82.5 & 87.1 & 72.6 & 74.1 & 0.894 & 0.563 \\
 & CBraMod & 0.221 & 0.393 & 85.1 & 88.2 & 75.2 & 76.0 & 0.881 & 0.559 \\
\addlinespace[2pt]
T-MEG & NeuroPlato & \textbf{0.218} & 0.414 & \textbf{85.6} & \textbf{91.5} & \textbf{80.3} & \textbf{81.6} & \textbf{0.858} & \textbf{0.534} \\
 & NICE & 0.156 & 0.399 & 78.3 & 84.7 & 73.0 & 73.6 & 0.908 & 0.574 \\
 & ATM & 0.185 & \textbf{0.417} & 81.0 & 87.2 & 74.4 & 74.7 & 0.898 & 0.570 \\
 & UBP & 0.161 & 0.391 & 80.2 & 85.3 & 72.5 & 74.2 & 0.906 & 0.571 \\
 & EEGNet & 0.095 & 0.379 & 71.4 & 78.7 & 68.3 & 69.9 & 0.923 & 0.596 \\
 & LaBraM & 0.160 & 0.410 & 79.3 & 84.1 & 72.7 & 72.5 & 0.907 & 0.571 \\
 & CBraMod & 0.197 & 0.413 & 79.8 & 84.6 & 73.0 & 72.3 & 0.913 & 0.588 \\
\addlinespace[2pt]
TVSD-MUA & NeuroPlato & 0.284 & \textbf{0.437} & 89.9 & 95.0 & 81.5 & 81.3 & 0.848 & 0.525 \\
 & NICE & 0.262 & 0.431 & 90.8 & 95.5 & 83.4 & 82.7 & 0.832 & 0.518 \\
 & ATM & 0.286 & 0.435 & 92.7 & 95.9 & 82.2 & 84.2 & 0.825 & 0.510 \\
 & UBP & \textbf{0.308} & 0.435 & 92.9 & \textbf{97.1} & \textbf{84.9} & \textbf{85.3} & \textbf{0.788} & \textbf{0.477} \\
 & EEGNet & 0.225 & 0.411 & 87.2 & 92.6 & 78.9 & 76.7 & 0.861 & 0.546 \\
 & LaBraM & 0.224 & 0.423 & 85.9 & 89.3 & 72.0 & 74.8 & 0.885 & 0.565 \\
 & CBraMod & 0.296 & 0.428 & \textbf{93.1} & \textbf{97.1} & 84.0 & 83.5 & 0.808 & 0.496 \\
\addlinespace[2pt]
TVSD-LFP & NeuroPlato & 0.322 & 0.429 & 91.2 & 95.0 & 79.3 & 79.1 & 0.857 & 0.530 \\
 & NICE & 0.275 & 0.432 & 92.0 & 95.3 & 81.0 & 80.3 & 0.837 & 0.515 \\
 & ATM & 0.304 & 0.428 & 92.7 & \textbf{96.5} & 80.3 & \textbf{82.8} & 0.835 & \textbf{0.504} \\
 & UBP & 0.350 & 0.447 & 92.2 & 95.5 & 81.1 & 82.2 & \textbf{0.831} & 0.521 \\
 & EEGNet & 0.214 & 0.385 & 83.3 & 89.3 & 72.5 & 75.4 & 0.885 & 0.569 \\
 & LaBraM & 0.279 & 0.433 & 88.8 & 93.0 & 76.4 & 75.6 & 0.868 & 0.545 \\
 & CBraMod & \textbf{0.377} & \textbf{0.448} & \textbf{93.1} & 95.6 & \textbf{81.7} & 81.0 & 0.837 & 0.515 \\
\addlinespace[2pt]
T-fMRI & NeuroPlato & \textbf{0.172} & \textbf{0.418} & \textbf{85.1} & \textbf{89.7} & \textbf{78.8} & \textbf{81.9} & \textbf{0.862} & \textbf{0.543} \\
 & UBP & 0.114 & 0.414 & 78.6 & 85.4 & 76.3 & 77.0 & 0.897 & 0.572 \\
 & MindEye2 & 0.135 & 0.403 & 80.4 & 86.8 & 78.6 & 79.4 & 0.875 & 0.559 \\
\addlinespace[2pt]
NSD-fMRI & NeuroPlato & \textbf{0.298} & \textbf{0.422} & \textbf{95.2} & \textbf{98.0} & 95.2 & 93.4 & 0.644 & 0.357 \\
 & UBP & 0.277 & \textbf{0.422} & 94.0 & 97.7 & 95.3 & 93.5 & 0.633 & 0.357 \\
 & MindEye2 & 0.286 & 0.419 & 94.6 & 97.9 & \textbf{95.5} & \textbf{93.6} & \textbf{0.628} & \textbf{0.349} \\
\bottomrule
\end{tabular*}
\end{table}

\begin{table}[p]
\centering
\textbf{\tablename~\ref*{tab:s_recon} (continued)\hspace{2mm}Image reconstruction from human, macaque and mouse recordings.}\par\smallskip
\fontsize{8}{9.5}\selectfont
\setlength{\tabcolsep}{1.0pt}
\renewcommand{\arraystretch}{1.0}

\begin{tabular*}{\linewidth}{@{\extracolsep{\fill}}l>{\raggedright\arraybackslash}p{57pt}*{8}{c}@{}}
\toprule
 & & \multicolumn{2}{c}{\textbf{Similarity} $\uparrow$}
   & \multicolumn{4}{c}{\shortstack{\textbf{Two-way}\\\textbf{identification (\%)} $\uparrow$}}
   & \multicolumn{2}{c@{}}{\textbf{Distance} $\downarrow$} \\
\cmidrule(lr){3-4}
\cmidrule(lr){5-8}
\cmidrule(l){9-10}
\textbf{Dataset} & \textbf{Method} & \textbf{PixCorr} & \textbf{SSIM}
& \textbf{Alex2} & \textbf{Alex5} & \textbf{Incep} & \textbf{CLIP}
& \textbf{Eff} & \textbf{SwAV} \\
\midrule
LAION-fMRI & NeuroPlato
& 0.112 & 0.362 & 84.6 & 91.4 & 84.8 & 75.3 & 0.825 & 0.495 \\
 & UBP
& 0.126 & \textbf{0.372} & 85.6 & 92.1 & 85.3 & 76.1 & 0.821 & 0.493 \\
 & MindEye2
& \textbf{0.137} & 0.369 & \textbf{86.6} & \textbf{93.3}
& \textbf{88.3} & \textbf{78.6} & \textbf{0.800} & \textbf{0.476} \\
\addlinespace[3pt]
\multicolumn{10}{@{}l}{\textit{Mouse, repetition-averaged responses}} \\
\addlinespace[1pt]
Sens22 & NeuroPlato & 0.285 & 0.430 & \textbf{78.4} & \textbf{76.7} & \textbf{66.0} & \textbf{55.9} & \textbf{0.924} & \textbf{0.579} \\
 & Pixel ridge & \textbf{0.428} & 0.538 & 60.4 & 55.3 & 52.6 & 50.3 & 0.955 & 0.649 \\
 & MEIcoder~\cite{sobotka2025meicoder} & 0.310 & 0.364 & \textbf{78.4} & 72.0 & 56.5 & 51.3 & 0.954 & 0.701 \\
 & Inversion~\cite{cobos2022metamers} & 0.267 & 0.494 & 69.4 & 61.0 & 51.6 & 50.2 & 0.978 & 0.736 \\
 & MonkeySee\,\cite{le2024monkeysee} & 0.307 & 0.521 & 66.2 & 64.1 & 54.1 & 50.6 & 0.948 & 0.648 \\
 & CAE~\cite{chen2024cae} & 0.368 & \textbf{0.541} & 58.6 & 54.7 & 52.8 & 50.5 & 0.984 & 0.688 \\
 & EGG~\cite{pierzchlewicz2023egg} & 0.153 & 0.463 & 61.1 & 61.3 & 55.9 & 51.1 & 0.957 & 0.671 \\
\addlinespace[3pt]
Du25 & NeuroPlato & 0.228 & 0.305 & 83.4 & \textbf{85.4} & \textbf{79.6} & \textbf{65.3} & \textbf{0.590} & \textbf{0.425} \\
 & Pixel ridge & \textbf{0.391} & \textbf{0.425} & 60.9 & 55.8 & 51.5 & 50.1 & 0.787 & 0.647 \\
 & MEIcoder~\cite{sobotka2025meicoder} & 0.258 & 0.377 & 68.3 & 69.9 & 64.7 & 54.2 & 0.674 & 0.633 \\
 & Inversion~\cite{cobos2022metamers} & 0.327 & 0.409 & \textbf{85.6} & 73.5 & 60.3 & 52.8 & 0.859 & 0.584 \\
\addlinespace[3pt]
MTSD & NeuroPlato & 0.304 & 0.363 & \textbf{75.4} & \textbf{76.1} & \textbf{61.8} & \textbf{59.0} & \textbf{0.928} & \textbf{0.606} \\
 & Pixel ridge & \textbf{0.324} & 0.513 & 53.5 & 51.4 & 50.0 & 50.1 & 0.964 & 0.652 \\
 & CAE~\cite{chen2024cae} & 0.301 & \textbf{0.515} & 54.3 & 52.1 & 50.3 & 50.4 & 0.973 & 0.685 \\
\addlinespace[3pt]
MTSD (VISp) & NeuroPlato & 0.275 & 0.355 & \textbf{73.4} & \textbf{74.4} & \textbf{60.6} & \textbf{58.2} & \textbf{0.931} & \textbf{0.609} \\
 & Pixel ridge & \textbf{0.292} & 0.513 & 53.4 & 51.3 & 50.4 & 50.1 & 0.965 & 0.656 \\
 & MEIcoder~\cite{sobotka2025meicoder} & 0.205 & 0.466 & 60.3 & 53.3 & 49.3 & 50.3 & 0.988 & 0.706 \\
 & Inversion~\cite{cobos2022metamers} & 0.059 & 0.495 & 53.3 & 52.6 & 49.4 & 49.9 & 0.993 & 0.712 \\
 & CAE~\cite{chen2024cae} & 0.271 & \textbf{0.514} & 53.6 & 51.5 & 50.3 & 50.1 & 0.972 & 0.682 \\
\addlinespace[3pt]
Allen VC & NeuroPlato & 0.247 & 0.237 & \textbf{63.5} & \textbf{69.5} & \textbf{59.8} & \textbf{60.8} & \textbf{0.870} & \textbf{0.566} \\
 & Pixel ridge & \textbf{0.278} & 0.349 & 53.9 & 53.6 & 51.2 & 50.1 & 0.904 & 0.651 \\
 & CAE~\cite{chen2024cae} & 0.272 & \textbf{0.358} & 59.0 & 53.9 & 52.1 & 50.6 & 0.951 & 0.694 \\
\bottomrule
\end{tabular*}
\end{table}

\clearpage

\begin{table}[p]
\centering
\caption{\textbf{Visual encoding across image models and read-outs.}
Noise-normalized Pearson correlations (\%) are averaged over recording sites, individuals and regions, in that order, and over two seeds for NeuroPlato. Ridge read-outs are fitted per individual and region. Attention read-outs are fitted separately (SS) or jointly (MS) across individuals~\cite{gokce2026multimodal}. Bold marks the best score across read-outs. NeuroPlato outperforms OpenCLIP ViT-H on all five human benchmarks (two-sided paired $t$-tests across individuals, all Holm-adjusted $P\leq0.031$). Adv., adversarial training.}
\label{tab:s_enc_scores}

\fontsize{9}{11.5}\selectfont
\setlength{\tabcolsep}{2.4pt}
\renewcommand{\arraystretch}{1.12}

\resizebox{\linewidth}{!}{%
\begin{tabular*}{162mm}{@{\extracolsep{\fill}}ll*{6}{c}@{}}
\toprule
\textbf{Image model} & \textbf{Read-out}
& \textbf{T-EEG2} & \textbf{T-EEG1} & \textbf{T-MEG}
& \textbf{TVSD-MUA} & \textbf{T-fMRI} & \textbf{NSD-fMRI} \\
 & & $n=10$ & $n=10$ & $n=4$ & $n=2$ & $n=3$ & $n=8$ \\
\midrule
NeuroPlato & Linear
& \textbf{52.6} & \textbf{33.1} & \textbf{51.6}
& 80.2 & \textbf{51.8} & \textbf{74.1} \\
OpenCLIP ViT-H & Linear
& 45.0 & 26.8 & 45.2 & 79.5 & 45.9 & 70.1 \\
Qwen3-VL-2B & Linear
& 46.4 & 28.4 & 46.2 & 79.6 & 49.3 & 71.8 \\
DINOv3 ViT-B & Linear
& 43.8 & 20.4 & 44.0 & 79.5 & 49.1 & 70.0 \\
Adv. ResNet-152 & Linear
& 45.3 & 28.0 & 43.5 & 80.2 & 45.9 & 68.7 \\
ConvNeXt-XXL CLIP & Linear
& 44.5 & 28.5 & 43.9 & 77.1 & 47.9 & 69.6 \\
V-JEPA 2 ViT-L & Linear
& 42.1 & 28.9 & 42.6 & 79.1 & 44.5 & 69.6 \\
ViT-S & Linear
& 44.3 & 24.2 & 43.5 & 79.7 & 45.7 & 68.9 \\
\midrule
ViT-S & Attention (SS)
& 38.8 & 25.7 & 39.3 & 84.4 & 46.0 & 67.1 \\
ViT-S & Attention (MS)
& 43.0 & 26.6 & 39.7 & \textbf{84.6} & 48.8 & 71.9 \\
\bottomrule
\end{tabular*}%
}
\end{table}

\begin{table}[p]
\centering
\caption{\textbf{Visual encoding by training set size, pooling and adaptation.}
Noise-normalized Pearson correlations (\%) with repetition-averaged test responses are summarized by the median across recording sites and the mean across individuals (first training run). The 100\% and All modalities rows use the same model. The modality-specific T-MEG model also uses NSD-fMRI. Using all training images improves scores over the 1.6\% subset on T-EEG2, T-MEG, T-fMRI and NSD-fMRI (two-sided paired $t$-tests across individuals, all $P\leq0.002$ after Holm correction across eight comparisons). In the same family, training on all modalities outperforms individual-specific models on T-fMRI ($P=0.016$). Adaptation fits only the detokenizer's sensor weights for held-out individuals.}
\label{tab:s_enc_cond}

\fontsize{9}{11.5}\selectfont
\setlength{\tabcolsep}{2.4pt}
\renewcommand{\arraystretch}{1.12}

\resizebox{\linewidth}{!}{%
\begin{tabular*}{162mm}{@{\extracolsep{\fill}}ll*{6}{c}@{}}
\toprule
\textbf{Comparison} & \textbf{Setting}
& \textbf{T-EEG2} & \textbf{T-MEG}
& \textbf{TVSD-MUA} & \textbf{TVSD-LFP}
& \textbf{T-fMRI} & \textbf{NSD-fMRI} \\
 & & $n=10$ & $n=4$ & $n=2$ & $n=2$ & $n=3$ & $n=4$ \\
\midrule
Training images & 1.6\%
& 5.0 & 15.7 & 31.2 & 11.7 & 11.8 & 45.6 \\
 & 6.25\%
& 10.8 & 14.8 & 42.8 & 28.3 & 28.6 & 58.5 \\
 & 25\%
& 24.2 & 40.3 & 59.9 & 35.0 & 40.6 & 67.5 \\
 & 100\%
& 32.7 & 54.2 & 68.3 & 58.3 & 63.5 & 78.5 \\
\midrule
Pooling & Per individual
& 35.1 & 45.4 & 68.0 & 48.0 & 32.4 & 72.0 \\
 & Per modality
& 38.8 & 53.1 & 71.9 & 60.0 & 44.3 & 78.7 \\
 & All modalities
& 32.7 & 54.2 & 68.3 & 58.3 & 63.5 & 78.5 \\
\midrule
Adaptation pairs & 0
& 20.2 & 23.6 & 45.9 & 26.0 & 44.0 & 58.3 \\
 & 100
& 19.1 & 25.5 & 53.9 & 30.7 & 44.0 & 60.4 \\
 & 1,000
& 25.6 & 33.7 & 61.7 & 46.5 & 52.8 & 70.3 \\
 & Up to 6,000
& 29.3 & 44.9 & 65.5 & 50.9 & 61.3 & 77.0 \\
\bottomrule
\end{tabular*}%
}
\end{table}

\clearpage

\begin{table}[p]
\centering
\caption{\textbf{Neural signal conversion to held-out individuals with all training images.}
Noise-normalized Pearson correlations (\%) are averaged across held-out individuals (10 EEG, 4 MEG and 3 fMRI participants and 2 macaques). Method names follow Fig.~\ref{fig:conversion}. Ridge uses source responses alone, and parentheses name the image features added to them. Combined image features come from OpenCLIP ViT-H, CLIP and DINOv2. Ridge (synthetic) is trained with synthetic responses from NeuroPlato, and Ridge (synthetic, public features) with synthetic responses from OpenCLIP ViT-H, CLIP and DINOv2 features. Bold marks the best score per benchmark. On T-MEG, NeuroPlato (full) outperforms Ridge (synthetic) in all four participants (two-sided paired $t$-test, Holm-adjusted $P=0.043$). Baseline comparisons in Figs.~\ref{fig:overview}d and~\ref{fig:conversion}d include Ridge (combined image features).}
\label{tab:s_conv_all}

\fontsize{8}{9.6}\selectfont
\setlength{\tabcolsep}{2.6pt}
\renewcommand{\arraystretch}{1.1}

\begin{tabular*}{\linewidth}{@{\extracolsep{\fill}}lcccc@{}}
\toprule
\textbf{Method} & \textbf{T-EEG2} & \textbf{T-MEG} & \shortstack{\textbf{TVSD-}\\\textbf{MUA}} & \textbf{T-fMRI} \\
\midrule
NeuroPlato (full)
& 44.3 & \textbf{55.6} & \textbf{77.7} & \textbf{61.1} \\
NeuroPlato (signal)
& 42.4 & 47.0 & 76.5 & -- \\
NeuroPlato
& 42.7 & 46.9 & 70.9 & -- \\
\midrule
Ridge
& 35.8 & 32.7 & 76.5 & 53.2 \\
Ridge (OpenCLIP)
& 34.2 & 46.7 & 76.5 & 53.3 \\
Ridge (CLIP and DINOv2)
& 33.2 & 44.7 & 76.9 & -- \\
Ridge (combined image features)
& 36.1 & 48.0 & 76.9 & -- \\
Ridge (synthetic)
& \textbf{45.1} & 48.4 & 75.0 & -- \\
Ridge (synthetic, public features)
& 40.5 & 43.5 & 65.9 & -- \\
\midrule
Hyperalignment
& 32.4 & 22.1 & 67.6 & -- \\
Shared response model
& 32.6 & 21.5 & 68.9 & -- \\
Zippering transform (approximation)
& 34.1 & 21.9 & 75.5 & -- \\
Neural code converter
& 35.9 & 30.3 & 69.4 & -- \\
\bottomrule
\end{tabular*}
\end{table}

\clearpage

\begin{table}[p]
\centering
\caption{\textbf{Image and video retrieval from mouse recordings.}
Mean top-1 accuracy (\%) for the recordings in Fig.~\ref{fig:mouse}d. Avg., repetition-averaged responses. Ridge regression predicts the image features named in parentheses, with one feature set per model and dataset selected on validation data (Fig.~\ref{fig:mouse}g). On Sens23, features are NeuroPlato image embeddings or activations of the third AlexNet convolutional layer. Bold marks the best score.}
\label{tab:s_mouse_retr}

\fontsize{8}{10.5}\selectfont
\setlength{\tabcolsep}{2pt}
\renewcommand{\arraystretch}{1.1}

\begin{tabular*}{\linewidth}{@{\extracolsep{\fill}}l*{10}{c}@{}}
\toprule
 & \multicolumn{2}{c}{\textbf{MTSD}} & \multicolumn{2}{c}{\textbf{Allen VC}} & \multicolumn{2}{c}{\textbf{Sens22}} & \multicolumn{2}{c}{\textbf{Du25}} & \multicolumn{2}{c@{}}{\textbf{Sens23 (videos)}} \\
\cmidrule(lr){2-3}\cmidrule(lr){4-5}\cmidrule(lr){6-7}\cmidrule(lr){8-9}\cmidrule(l){10-11}
\textbf{Method} & Avg. & 1 trial & Avg. & 1 trial & Avg. & 1 trial & Avg. & 1 trial & Avg. & 1 trial \\
\midrule
NeuroPlato & \textbf{43.3} & \textbf{18.7} & 52.9 & 27.7 & 86.9 & 60.0 & \textbf{38.5} & \textbf{21.0} & \textbf{41.7} & \textbf{34.2} \\
Ridge (NeuroPlato) & 30.5 & 15.0 & 68.5 & 39.9 & \textbf{87.9} & \textbf{63.8} & 30.6 & 18.7 & 30.1 & 27.0 \\
Ridge (DINOv2) & 17.1 & 8.9 & \textbf{74.1} & \textbf{41.3} & 66.2 & 44.2 & 12.8 & 8.3 & -- & -- \\
Ridge (OpenCLIP) & 16.1 & 9.0 & 62.0 & 34.9 & 65.5 & 41.5 & 11.4 & 7.3 & -- & -- \\
Ridge (AlexNet) & 16.0 & 9.2 & 63.4 & 35.9 & 68.5 & 48.3 & 11.2 & 7.1 & 16.6 & 14.1 \\
Ridge (CORnet-S) & 12.7 & 7.3 & 57.8 & 33.0 & 57.2 & 39.7 & 12.2 & 7.9 & -- & -- \\
\midrule
Mice (recordings) & \multicolumn{2}{c}{9 (126)} & \multicolumn{2}{c}{24 (24)} & \multicolumn{2}{c}{4 (4)} & \multicolumn{2}{c}{5 (5)} & \multicolumn{2}{c@{}}{8 (8)} \\
Candidates & \multicolumn{2}{c}{100} & \multicolumn{2}{c}{19--20} & \multicolumn{2}{c}{100} & \multicolumn{2}{c}{500} & \multicolumn{2}{c@{}}{48--312} \\
Chance (\%) & \multicolumn{2}{c}{1.0} & \multicolumn{2}{c}{5.1} & \multicolumn{2}{c}{1.0} & \multicolumn{2}{c}{0.2} & \multicolumn{2}{c@{}}{1.2} \\
\bottomrule
\end{tabular*}
\end{table}

\begin{table}[p]
\centering
\caption{\textbf{Video reconstruction from mouse calcium imaging.}
Values are means $\pm$ s.e.m. across eight Sens23 mice~\cite{turishcheva2023sensorium}, each with six test clips and repetition-averaged responses. The Mice column counts mice favouring NeuroPlato and Bauer25~\cite{bauer2025movie}, respectively. Masked scores use the evaluation mask of Bauer25. Embedding ridge supplies ridge-predicted embeddings to NeuroPlato's generator. Bold marks the best mean except for adjacent-frame CLIP similarity (original videos, 0.960). Comparisons with Bauer25 give $P=0.008$ for 50-way frame, $0.016$ for two-way sequence and $0.11$ for 50-way sequence identification (two-sided Wilcoxon signed-rank tests, uncorrected).}
\label{tab:s_video}

\fontsize{9}{11.5}\selectfont
\setlength{\tabcolsep}{2.4pt}
\renewcommand{\arraystretch}{1.1}

\resizebox{\linewidth}{!}{%
\begin{tabular*}{162mm}{@{\extracolsep{\fill}}l*{5}{c}@{}}
\toprule
\textbf{Metric} & \textbf{NeuroPlato} & \textbf{Bauer25} & \textbf{Mice} & \textbf{Pixel ridge} & \textbf{Embedding ridge} \\
\midrule
\multicolumn{6}{@{}l}{\textit{Pixel correlation}} \\
\addlinespace[1pt]
Clip, within mask & 0.584 $\pm$ 0.018 & \textbf{0.708} $\pm$ 0.009 & 0/8 & 0.683 $\pm$ 0.016 & 0.560 $\pm$ 0.019 \\
Frame, within mask & 0.440 $\pm$ 0.023 & \textbf{0.652} $\pm$ 0.017 & 0/8 & 0.586 $\pm$ 0.019 & 0.410 $\pm$ 0.020 \\
Clip, full frame & 0.402 $\pm$ 0.018 & 0.268 $\pm$ 0.009 & 8/0 & \textbf{0.440} $\pm$ 0.022 & 0.406 $\pm$ 0.021 \\
Frame, full frame & 0.349 $\pm$ 0.026 & 0.248 $\pm$ 0.012 & 7/1 & \textbf{0.391} $\pm$ 0.024 & 0.347 $\pm$ 0.024 \\
\addlinespace[3pt]
\multicolumn{6}{@{}l}{\textit{Image quality}} \\
\addlinespace[1pt]
SSIM & 0.236 $\pm$ 0.018 & 0.252 $\pm$ 0.012 & 1/7 & \textbf{0.286} $\pm$ 0.024 & 0.260 $\pm$ 0.023 \\
PSNR (dB) & 13.7 $\pm$ 0.5 & 11.2 $\pm$ 0.2 & 8/0 & \textbf{14.8} $\pm$ 0.8 & 14.5 $\pm$ 0.7 \\
LPIPS $\downarrow$ & 0.385 $\pm$ 0.009 & 0.593 $\pm$ 0.009 & 8/0 & 0.424 $\pm$ 0.025 & \textbf{0.378} $\pm$ 0.012 \\
DreamSim $\downarrow$ & 0.462 $\pm$ 0.024 & 0.664 $\pm$ 0.009 & 8/0 & 0.591 $\pm$ 0.022 & \textbf{0.459} $\pm$ 0.028 \\
\addlinespace[3pt]
\multicolumn{6}{@{}l}{\textit{Identification (\%)}} \\
\addlinespace[1pt]
Frame, 2-way & 85.8 $\pm$ 1.0 & 79.1 $\pm$ 1.3 & 8/0 & 76.0 $\pm$ 1.9 & \textbf{86.4} $\pm$ 1.6 \\
Frame, 50-way & 22.8 $\pm$ 2.9 & 9.6 $\pm$ 1.0 & 8/0 & 15.5 $\pm$ 0.6 & \textbf{24.8} $\pm$ 3.1 \\
Sequence, 2-way & \textbf{86.0} $\pm$ 1.8 & 76.9 $\pm$ 2.5 & 7/1 & 62.0 $\pm$ 1.1 & 85.8 $\pm$ 2.4 \\
Sequence, 50-way & 23.8 $\pm$ 4.1 & 16.3 $\pm$ 1.9 & 7/1 & 4.2 $\pm$ 0.8 & \textbf{24.6} $\pm$ 4.3 \\
\addlinespace[3pt]
\multicolumn{6}{@{}l}{\textit{Similarity between frames}} \\
\addlinespace[1pt]
Adjacent frames, CLIP & 0.954 $\pm$ 0.002 & 0.946 $\pm$ 0.002 & 6/2 & 0.975 $\pm$ 0.001 & 0.958 $\pm$ 0.001 \\
\bottomrule
\end{tabular*}%
}
\end{table}

\clearpage

\begin{table}[p]
\centering
\caption{\textbf{Encoding in mouse visual areas across image and mouse models.}
\textbf{a}, Noise-normalized Pearson correlations (\%) averaged across sessions for the comparisons in Supplementary Fig.~\ref{fig:ed_mouse_enc}b,f and for Du25. NeuroPlato uses image encoders adapted to mouse recordings. OmniMouse is a frozen encoder pretrained on data that include the Sens22 test images. The lower rows use frozen image features (OpenCLIP, ViT-H/14). All models except that of Du et al.\ use the same linear read-outs, and OmniMouse features are selected on validation data. \textbf{b}, Unnormalized correlations (\%) with trial-averaged (Avg.) and single-trial responses. OmniMouse uses linear read-outs on MTSD and refitted neuron embeddings on Allen~VC. V1T, Sensorium CNN (Sens22) and OmniMouse (Sens23) scores are published values. Bold marks the best score.}
\label{tab:s_mouse_enc}

\fontsize{7}{9.6}\selectfont
\setlength{\tabcolsep}{1.5pt}
\renewcommand{\arraystretch}{1.1}

\makebox[\linewidth][l]{\textbf{a}}\par\vspace{1pt}
\begin{tabular*}{\linewidth}{@{\extracolsep{\fill}}l*{11}{c}@{}}
\toprule
 & \multicolumn{3}{c}{\textbf{MTSD}} & \textbf{Sens22} & \textbf{Du25} & \multicolumn{6}{c@{}}{\textbf{Allen VC}} \\
\cmidrule(lr){2-4}\cmidrule(lr){5-5}\cmidrule(lr){6-6}\cmidrule(l){7-12}
\textbf{Model} & VISp & VISl & VISal & VISp & VISp & VISp & VISl & VISrl & VISal & VISpm & VISam \\
\midrule
NeuroPlato & \textbf{55.7} & \textbf{47.2} & \textbf{59.8} & \textbf{64.4} & 71.7 & \textbf{35.9} & \textbf{36.8} & \textbf{38.1} & \textbf{36.2} & \textbf{38.3} & \textbf{38.4} \\
OmniMouse & 50.4 & 41.8 & 55.5 & -- & -- & 30.6 & 31.2 & 28.7 & 29.3 & 31.5 & 28.9 \\
Du et al. & -- & -- & -- & -- & \textbf{80.3} & -- & -- & -- & -- & -- & -- \\
\midrule
OpenCLIP & 15.1 & 15.9 & 23.6 & 10.9 & 21.9 & 8.9 & 8.9 & 5.1 & 9.8 & 10.8 & 8.4 \\
OpenCLIP, layer 16 & 23.1 & 24.4 & 33.5 & 16.4 & 26.4 & 11.9 & 13.1 & 8.3 & 12.9 & 13.6 & 12.5 \\
AlexNet conv3 & 42.9 & 38.3 & 50.3 & 41.7 & 43.8 & 20.7 & 17.2 & 15.8 & 18.0 & 19.1 & 18.8 \\
ResNet-50 layer 3 & 33.0 & 32.7 & 44.9 & 28.4 & 34.3 & 18.4 & 21.1 & 17.3 & 20.9 & 21.4 & 20.9 \\
ResNet-50 avgpool & 18.7 & 19.8 & 27.8 & 13.4 & 24.5 & 11.7 & 10.9 & 7.4 & 12.3 & 11.7 & 12.3 \\
CORnet-S V1 & 44.1 & 38.3 & 48.7 & 40.6 & 41.4 & 28.9 & 27.1 & 28.0 & 28.7 & 29.2 & 28.1 \\
CORnet-S IT & 22.3 & 22.5 & 30.9 & 16.7 & 29.9 & 14.0 & 14.7 & 11.1 & 16.2 & 14.4 & 16.0 \\
\midrule
Sessions & 73 & 35 & 34 & 5 & 6 & 32 & 24 & 28 & 24 & 20 & 26 \\
\bottomrule
\end{tabular*}

\vspace{7pt}
\makebox[\linewidth][l]{\textbf{b}}\par\vspace{1pt}
\begin{tabular*}{\linewidth}{@{\extracolsep{\fill}}l*{9}{c}@{}}
\toprule
 & \multicolumn{2}{c}{\textbf{MTSD}} & \multicolumn{2}{c}{\textbf{Sens22}} & \multicolumn{2}{c}{\textbf{Du25}} & \multicolumn{2}{c}{\textbf{Allen VC}} & \textbf{Sens23 (videos)} \\
\cmidrule(lr){2-3}\cmidrule(lr){4-5}\cmidrule(lr){6-7}\cmidrule(lr){8-9}\cmidrule(l){10-10}
\textbf{Model} & Avg. & 1 trial & Avg. & 1 trial & Avg. & 1 trial & Avg. & 1 trial & 1 trial \\
\midrule
NeuroPlato & \textbf{26.3} & \textbf{13.7} & 61.0 & 40.8 & 53.4 & 27.4 & \textbf{30.3} & \textbf{12.5} & 26.1 \\
OmniMouse~\cite{willeke2026omnimouse} & 23.3 & 12.2 & -- & -- & -- & -- & 28.0 & 12.1 & \textbf{31.3} \\
V1T~\cite{li2023v1t} & -- & -- & \textbf{62.9} & \textbf{42.6} & -- & -- & -- & -- & -- \\
Du et al.~\cite{du2025minimodel} & -- & -- & -- & -- & \textbf{59.8} & \textbf{30.7} & -- & -- & -- \\
Sensorium CNN~\cite{willeke2022sensorium} & -- & -- & 57.8 & 37.8 & 57.8 & 29.7 & -- & -- & -- \\
\bottomrule
\end{tabular*}
\end{table}

\clearpage

\begin{table}[p]
\centering
\caption{\textbf{Joint decoding of multiple recordings.}
Mean top-1 accuracy (\%) across target individuals among $N$ candidates for the combinations in Supplementary Fig.~\ref{fig:s_xm_infer}a,b. Gain, joint decoding minus the better single input for each individual (percentage points). Improved, individuals with a positive gain. Joint decoding of T-EEG1 and MTSD outperforms T-EEG1 alone in all 40 participants (two-sided paired $t$-test, $P=4.7\times10^{-32}$). Bold marks the best score.}
\label{tab:s_joint}

\fontsize{7}{9.4}\selectfont
\setlength{\tabcolsep}{2pt}
\renewcommand{\arraystretch}{1.1}

\begin{tabular*}{\linewidth}{@{\extracolsep{\fill}}lccccccc@{}}
\toprule
 & & \multicolumn{2}{c}{\textbf{Single input}} & \multicolumn{2}{c}{\textbf{Combined}} & & \\
\cmidrule(lr){3-4}\cmidrule(lr){5-6}
\textbf{Auxiliary} & $N$ & Target & Auxiliary & \shortstack{Late\\fusion} & \shortstack{Joint\\decoding} & Gain & Improved \\
\midrule
\multicolumn{8}{@{}l}{\textit{Target: T-EEG1}} \\
\hspace*{1.5mm}T-EEG1 & 200 & 19.2 & 19.2 & 29.3 & \textbf{29.4} & $+$6.2 & 39/40 \\
\hspace*{1.5mm}T-MEG & 200 & 19.2 & 62.2 & 65.7 & \textbf{66.1} & $+$3.9 & 36/40 \\
\hspace*{1.5mm}TVSD-LFP & 100 & 26.2 & \textbf{98.5} & 91.0 & 92.8 & $-$5.7 & \phantom{0}0/40 \\
\hspace*{1.5mm}MTSD & 100 & 26.2 & 40.1 & \textbf{44.6} & 42.5 & $-$3.6 & \phantom{0}8/40 \\
\hspace*{1.5mm}T-MEG, TVSD-LFP & 100 & 26.2 & \textbf{98.5} & 95.4 & 96.7 & $-$1.8 & \phantom{0}0/40 \\
\hspace*{1.5mm}T-MEG, TVSD-LFP, MTSD & 100 & 26.2 & \textbf{98.5} & 96.7 & 97.9 & $-$0.6 & \phantom{0}0/40 \\
\addlinespace[4pt]
\multicolumn{8}{@{}l}{\textit{Target: T-MEG}} \\
\hspace*{1.5mm}T-MEG & 200 & 62.2 & 62.2 & 84.1 & \textbf{85.2} & $+$6.0 & 4/4 \\
\hspace*{1.5mm}T-EEG1 & 200 & 62.2 & 19.2 & 68.2 & \textbf{68.6} & $+$6.4 & 4/4 \\
\hspace*{1.5mm}TVSD-LFP & 100 & 69.8 & \textbf{98.5} & 94.6 & 95.6 & $-$2.9 & 1/4 \\
\hspace*{1.5mm}MTSD & 100 & 69.8 & 40.1 & 76.8 & \textbf{77.9} & $+$4.6 & 4/4 \\
\hspace*{1.5mm}T-EEG1, TVSD-LFP & 100 & 69.8 & \textbf{98.5} & 95.2 & 96.4 & $-$2.1 & 1/4 \\
\hspace*{1.5mm}T-EEG1, TVSD-LFP, MTSD & 100 & 69.8 & \textbf{98.5} & 96.8 & 97.7 & $-$0.8 & 2/4 \\
\addlinespace[4pt]
\multicolumn{8}{@{}l}{\textit{Target: T-fMRI}} \\
\hspace*{1.5mm}T-fMRI & 100 & 85.7 & 85.7 & 93.2 & \textbf{93.5} & $+$2.3 & 3/3 \\
\hspace*{1.5mm}T-EEG1 & 100 & 85.7 & 26.2 & \textbf{92.8} & 92.5 & $+$6.8 & 3/3 \\
\hspace*{1.5mm}TVSD-LFP & 100 & 85.7 & 98.5 & \textbf{99.9} & 99.4 & $+$0.9 & 3/3 \\
\hspace*{1.5mm}MTSD & 100 & 85.7 & 40.1 & \textbf{90.0} & 86.3 & $+$0.6 & 1/3 \\
\hspace*{1.5mm}T-EEG1, TVSD-LFP & 100 & 85.7 & 98.5 & \textbf{99.8} & \textbf{99.8} & $+$1.3 & 3/3 \\
\hspace*{1.5mm}T-EEG1, TVSD-LFP, MTSD & 100 & 85.7 & 98.5 & 99.8 & \textbf{99.9} & $+$1.4 & 3/3 \\
\addlinespace[4pt]
\multicolumn{8}{@{}l}{\textit{Target: NOD-EEG}} \\
\hspace*{1.5mm}NOD-fMRI & 103--412 & \phantom{0}7.4 & 10.4 & 17.2 & \textbf{17.3} & $+$5.6 & 17/19 \\
\hspace*{1.5mm}NOD-MEG & 103--412 & \phantom{0}7.6 & \phantom{0}4.9 & 11.0 & \textbf{11.3} & $+$3.1 & 18/19 \\
\addlinespace[4pt]
\multicolumn{8}{@{}l}{\textit{Target: NOD-MEG}} \\
\hspace*{1.5mm}NOD-EEG & 103--412 & \phantom{0}4.9 & \phantom{0}7.6 & 11.0 & \textbf{11.3} & $+$3.1 & 18/19 \\
\hspace*{1.5mm}NOD-fMRI & 103--412 & \phantom{0}5.3 & 10.8 & 14.9 & \textbf{15.0} & $+$3.8 & 26/29 \\
\addlinespace[4pt]
\multicolumn{8}{@{}l}{\textit{Target: NOD-fMRI}} \\
\hspace*{1.5mm}NOD-EEG & 103--412 & 10.4 & \phantom{0}7.4 & \textbf{17.3} & \textbf{17.3} & $+$5.6 & 19/19 \\
\hspace*{1.5mm}NOD-MEG & 103--412 & 10.8 & \phantom{0}5.3 & 15.0 & \textbf{15.3} & $+$4.2 & 25/29 \\
\addlinespace[4pt]
\multicolumn{8}{@{}l}{\textit{Target: Alljoined}} \\
\hspace*{1.5mm}Alljoined & 200 & 18.5 & 18.5 & 30.0 & \textbf{30.9} & $+$4.9 & 15/16 \\
\hspace*{1.5mm}CNeuroMod & 45 & 35.1 & 83.0 & 86.0 & \textbf{87.2} & $+$4.2 & 12/16 \\
\addlinespace[4pt]
\multicolumn{8}{@{}l}{\textit{Target: CNeuroMod}} \\
\hspace*{1.5mm}CNeuroMod & 500 & 52.2 & 52.2 & 72.7 & \textbf{73.3} & $+$8.1 & 3/3 \\
\hspace*{1.5mm}Alljoined & 45 & 83.0 & 35.1 & 87.9 & \textbf{88.4} & $+$5.4 & 3/3 \\
\bottomrule
\end{tabular*}
\end{table}

\clearpage
\endgroup

\end{document}